%% file: main_jmlr.tex
\documentclass[twoside,11pt]{article}

\usepackage{amsthm,amssymb,mathtools}
\usepackage{algorithm,algpseudocode}
\usepackage{bm}
\usepackage{xspace}
\usepackage{booktabs}
\usepackage{caption}
\usepackage{multirow}

\usepackage[preprint]{jmlr2e}
\usepackage{placeins}
\usepackage[capitalise,noabbrev]{cleveref}
\input{preamble}

\jmlrheading{}{2026}{}{}{}{}{Christopher Williams, Saifuddin Syed, Paul Tiede, and Arnaud Doucet}

\ShortHeadings{Corrector Diffusion Posterior Sampling}{Williams et al.}
\firstpageno{1}

\begin{document}

\title{Corrector-Based Diffusion Posterior Sampling}

\author{\name Christopher Williams \email williams@stats.ox.ac.uk \\
       \addr Department of Statistics, University of Oxford, Oxford, United Kingdom
       \AND
       \name Saifuddin Syed \email saif.syed@stat.ubc.ca \\
       \addr Department of Statistics, University of British Columbia, Vancouver, Canada
       \AND
       \name Paul Tiede \email paul.tiede@cfa.harvard.edu \\
       \addr 
       Center for Astrophysics $|$ Harvard \& Smithsonian, Cambridge, MA, USA
       \AND
       \name Arnaud Doucet \email doucet@stats.ox.ac.uk \\
       \addr Department of Statistics, University of Oxford, Oxford, United Kingdom}

\maketitle

\begin{abstract}
We propose a corrector-based framework for posterior sampling with diffusion priors that requires no interacting or weighted particle system.
Rather than treating plug-in $x_0$ guidance as an approximate posterior transport, we use the plug-in surrogate to form an endpoint-consistent annealing path and rely on stabilised Langevin correctors for equilibration. 
The key object is a conditional Langevin geometry on the surrogate path: infinitesimal perturbations of the corrected dynamics define a parametrisation-invariant length, whose associated energy yields the asymptotically energy-minimising annealing discretisation for a fixed path and Langevin step scale.
On multimodal and stiff inverse problems, DPS-score backward-SDE and probability-flow-ODE predictors exhibit branch averaging, dead zones, and off-manifold jumps that persist under finer discretisation.
In contrast, our sampler degrades gracefully when under-resolved and increasingly recovers the posterior geometry as computation grows. 
Applied to black hole imaging, specifically imaging M87*, it recovers the expected ring morphology without per-level tuning of the guidance and reveals a recurrent, well-fitting annular alternative concealed by the posterior mean.

\end{abstract}


\input{01_introduction}

\input{02_diffusion-prior}
\input{03_guidance-algorithms}
\input{04_tuning}
\input{05_experiments}

\newpage

\FloatBarrier
\vskip 0.2in
\bibliography{00_bibliography}

\newpage

\appendix
\crefalias{section}{appendix}
\crefalias{subsection}{appendix}
\input{appendix}

\end{document}

%% file: 01_introduction.tex
\section{Introduction}
\label{sec:intro}

Diffusion models provide expressive data-driven priors $p_0$ for high-dimensional inverse problems \citep{chung2023dps,boys2024tweedie,wu2024principled}. 
Because these problems are typically ill-posed, many objects may be consistent with the same observations, making it necessary to sample the posterior $p_0(x_0\mid y)\propto p_0(x_0)L_0(y\mid x_0)$ rather than produce a single reconstruction. 
Existing methods condition the reverse diffusion process through guidance, annealing, Markov chain Monte Carlo, or sequential Monte Carlo correction \citep{chung2023dps,wu2023practical,skreta2025feynman}. 
However, conditioning can destabilise the dynamics, amplify score errors, and distort the recovered posterior. 
Selecting stable guidance and annealing schedules without extensive problem-specific tuning therefore remains an important challenge.

This difficulty is apparent in diffusion posterior sampling (DPS) \citep{chung2023dps}. 
At noise level $t\in[0,1]$, the exact noised posterior satisfies $\nabla_{x_t}\log \pex_{t,1}(x_t\mid y)=\nabla_{x_t}\log p_t(x_t)+\nabla_{x_t}\log \Lex_{t,1}(y\mid x_t)$, where $\Lex_{t,1}(y\mid x_t)=\E[L_0(y\mid X_0)\mid X_t=x_t]$.\footnote{Throughout, $L=e^{\ell}$: the introduction speaks of likelihoods, and \Cref{sec:background} onwards of potentials $\ell=\log L$, with the same decorations (star for exact, hat for DPS).} Evaluating this term requires averaging over the full conditional distribution of clean endpoints and is generally intractable. DPS instead uses $\Ldps_{t,1}(y\mid x_t)=L_0(y\mid\xden(x_t))$, replacing this conditional distribution by a point mass at the prior denoiser $\xden(x_t)$. More generally, the exact family $\pex_{t,g}(x_t\mid y)\propto p_t(x_t)\Lex_{t,g}(y\mid x_t)$ is replaced by the surrogate family $\phat_{t,g}(x_t\mid y)\propto p_t(x_t)\Ldps_{t,g}(y\mid x_t)$. Finer integration can therefore track the surrogate dynamics more accurately without approaching the exact noised posterior path \citep{boys2024tweedie,wu2024principled}.

Recent methods reduce this mismatch using higher-order conditional approximations, sequential Monte Carlo, auxiliary-variable MCMC, or learned conditional transports \citep{boys2024tweedie,wu2023practical,phillips2024particle,wu2024principled,potaptchik2026meta}. These approaches demonstrate that plug-in guidance should not be interpreted as exact posterior transport, but require additional conditional information, particle populations, auxiliary sampling, or training. We instead ask whether the simplicity of DPS can be retained without relying on its guided dynamics to transport posterior samples.

Our answer is to change the role of the DPS approximation. Let $g:[0,1]\to[0,1]$ satisfy $g(1)=0$ and $g(0)=1$. We distinguish the exact path $\piex_t=\pex_{t,g(t)}$ from the tractable DPS path $\pdps_t=\phat_{t,g(t)}$, where $\pdps_t(x_t\mid y)\propto p_t(x_t)L_0(y\mid\xden(x_t))^{g(t)}$. Although their intermediate distributions may differ substantially, they share the required endpoints: $\pdps_1=p_1=\mathcal N(0,I)$ and, because $\xden[0](x_0)=x_0$, $\pdps_0=p_0(\cdot\mid y)$. Endpoint agreement identifies the limiting target under full equilibration of a $\pdps_t$-invariant corrector, while the intermediate path controls the difficulty of equilibration at finite computation. We therefore use $\pdps_t$ only as an endpoint-consistent annealing path and employ Langevin correctors as the sole mechanism for moving along it: the chain at each noise level is initialised from the previous level and no predictor step is taken, so the corrector alone is responsible for recovering the posterior geometry.

This perspective turns posterior sampling into a geometric annealing problem. Once the DPS family is used only as a surrogate path, the relevant question is how difficult that path is for the corrector dynamics to track. We quantify this difficulty through a conditional Langevin length functional derived from perturbations of the ideal local Langevin dynamics at fixed step scale. Consistency restricts guidance to levels where the DPS extension is reliable, stability bounds its contribution to the conditional score, and the induced energy determines how annealing levels should be allocated. The length functional is invariant to the parametrisation of the path, and its associated energy determines the asymptotically optimal placement of a fine grid of levels. Guidance, local stability, and discretisation are thus determined by the conditional dynamics rather than chosen as independent schedules.

The resulting sampler needs only a pretrained diffusion score and likelihood gradients, with no additional training. On low-dimensional problems, we show that DPS-score backward-SDE and probability-flow-ODE predictors develop branch averaging, multimodal dead zones, and off-manifold jumps that persist under finer discretisation, whereas the corrector increasingly recovers the posterior geometry as computation grows. On M87* imaging, our sampler recovers a coherent, data-consistent family of rings, and its samples include a recurrent, well-fitting annular morphology that does not appear in the posterior mean. These results show that posterior quality should be assessed through recovered geometry, data consistency, and physical plausibility, rather than pointwise density or the number of visual clusters alone.

Our main contributions are:
\begin{enumerate}
    \item We derive a conditional Langevin geometry whose parametrisation-invariant length measures the equilibration difficulty of a surrogate path and whose energy gives the asymptotically energy-minimising discretisation at fixed path and Langevin step scale.
    \item We introduce a training-free sampler requiring neither an interacting nor weighted particle system; it uses DPS only as an annealing path and correctors for equilibration.
    \item We derive stability-constrained guidance and bounded exploration rules that reduce problem-specific tuning.
    \item On M87*, the sampler recovers the expected ring structure and reveals a recurrent, data-consistent annular alternative that the posterior mean averages away.
\end{enumerate}

\paragraph{Related work on guided diffusion sampling.} DPS conditions an unconditional diffusion model by replacing the intractable noised likelihood $\Lex_{t,1}(y\mid x_t)$ with the plug-in approximation $\Ldps_{t,1}(y\mid x_t)=L_0(y\mid\xden(x_t))$ \citep{chung2023dps}. Subsequent methods retain higher conditional moments \citep{boys2024tweedie}, decouple consecutive noise levels \citep{zhang2025improving}, or correct approximate trajectories using particles and sequential Monte Carlo \citep{wu2023practical,phillips2024particle,skreta2025feynman,chen2025sequential}. Learned transports instead amortise maps between intermediate distributions \citep{albergo2025stochastic,boffi2025flow,potaptchik2026meta}. These methods improve posterior approximation but require additional approximation, training, particles, or problem-dependent schedules.

\paragraph{Related work on probabilistic imaging.} Bouman and collaborators developed a complementary line of posterior inference. DPI and $\alpha$-DPI fit flow-based variational posteriors, with importance reweighting used to improve coverage \citep{sun2021deep,sun2022alpha}. Score-based priors evaluate the diffusion-model density within variational inference, with an evidence-lower-bound surrogate reducing the cost of repeated probability-flow evaluations \citep{feng2023score,feng2024variational}. Plug-and-play Monte Carlo uses Langevin sampling and weighted annealing \citep{sun2024provable}, while PnP-DM alternates likelihood and diffusion-denoising updates within a split Gibbs sampler \citep{wu2024principled}. These are closest to ours, but require prescribed annealing or coupling schedules and inner-solver parameters; their task dependence is documented by \textsc{InverseBench} \citep{zheng2025inversebench}.

\paragraph{Relation to our method.} We use the DPS family only to define the endpoint-consistent path $\pdps_t$, with Langevin correctors providing equilibration rather than treating the guided predictor as posterior transport. Consistency-gated, stability-scaled guidance controls when and how strongly likelihood information is introduced, bounded updates stabilise local exploration, and the length functional places the annealing levels. Guidance and annealing schedules are thus derived from the sampling dynamics rather than tuned independently, without the training, auxiliary variables or particle reweighting that the methods above rely on.

%% file: 02_diffusion-prior.tex
\section{Background}
\label{sec:background}

We recall the diffusion prior, its denoising kernel, and the predictor--corrector decomposition of its reverse dynamics (\Cref{sec:bg-prior}); pose the guidance problem as the choice of an extension of the potential to noisy states and of a guidance schedule (\Cref{sec:bg-guidance} and \Cref{def:potential-extension}); and define the two extensions the paper is about, the exact one and the one used by diffusion posterior sampling (\Cref{sec:bg-dps}).

\subsection{Diffusion priors, denoising kernels and the predictor--corrector split}
\label{sec:bg-prior}

Score-based diffusion models specify a prior $p_0$ through a forward noising process and its time reversal \citep{anderson1982reverse,sohl2015deep,songICLR2021scorebasedSDE}.
The harpoon on a symbol marks the direction in which a process or kernel runs, forward (noising) or backward (denoising).
We index the process by a time $t\in[0,1]$ measuring the fraction of the forward noising completed, together with a \emph{noising schedule} $a:[0,1]\to[0,1]$, differentiable and non-increasing with $a(0)=1$ at the clean endpoint and $a(1)=0$ at the pure-noise endpoint, and we write $\sigma_t^2\coloneqq1-a(t)$ for the noise variance at level $t$ and $\dot a(t)=\rmd a/\rmd t\le0$. The forward process is the variance-preserving diffusion of DDPMs \citep{ho2020denoising,songICLR2021scorebasedSDE}, written in this time,
\begin{equation}\label{eq:forward}
    \rmd \fwdh{X}_t = \frac{\dot a(t)}{2a(t)}\,\fwdh{X}_t\,\rmd t + \sqrt{-\frac{\dot a(t)}{a(t)}}\,\rmd \fwdh{W}_t,
    \qquad \fwdh{X}_0\sim p_0 .
\end{equation}

We leave $a$ generic: the paper is written for any noising schedule, the discrete-time schedule of DDPMs \citep{ho2020denoising} being the instance used in our experiments. The choice of $a$ is a choice of how to traverse the signal-to-noise ratio $\mathrm{SNR}(t)\coloneqq a(t)/(1-a(t))$, which decreases from $\infty$ at $t=0$ to $0$ at $t=1$, and it can be learned \citep{williams2024scoreoptimal}. The standard deviation of the noise per unit of signal, $\sigma_t/\sqrt{a(t)}=\mathrm{SNR}(t)^{-1/2}$, is the \emph{kernel width}, the scale on which the denoising kernel of the next paragraph spreads; every rate below is stated in it.
The forward marginals are generated by the Gaussian noising kernel $\fwdh{K}_{t\mid 0}$,
\begin{equation}\label{eq:kernel}
    \fwdh{K}_{t\mid 0}(x_t\mid x_0) = \mathcal{N}\!\big(x_t;\ \sqrt{a(t)}\,x_0,\ (1-a(t))\,I\big),
    \qquad X_t = \sqrt{a(t)}\,X_0 + \sqrt{1-a(t)}\,\varepsilon,
\end{equation}
with $\varepsilon\sim\mathcal N(0,I)$, and we write $p_t=p_0\fwdh{K}_{t\mid 0}$, that is $p_t(x_t) = \int p_0(x_0)\,\fwdh{K}_{t\mid 0}(x_t\mid x_0)\,\rmd x_0$, for the marginal at level $t$, interpolating $p_0$ and the reference $p_1=\mathcal{N}(0,I)$. The prior is recovered by the reverse-time SDE \citep{anderson1982reverse}
\begin{equation}\label{eq:reverse}
\rmd \bwdh{X}_t = \left(\frac{\dot a(t)}{2a(t)}\bwdh{X}_t + \frac{\dot a(t)}{a(t)}\nabla_{x_t}\log p_t(\bwdh{X}_t)\right)\rmd t + \sqrt{-\frac{\dot a(t)}{a(t)}}\,\rmd \bwdh{W}_t,
\quad \bwdh{X}_1\sim\mathcal{N}(0,I),
\end{equation}
integrated backward from $t=1$ to $t=0$, where $\bwdh{W}_t$ is a Brownian motion in reversed time. Its only unknown is the score $\nabla_{x_t}\log p_t$, estimated by score matching. Throughout, the diffusion prior is available only through this score: we can evaluate $\nabla_{x_t}\log p_t(x_t)$ at any $(t,x_t)$ and hence generate samples from $p_t$, but $p_0$ and $p_t$ themselves are not available in closed form. Since $a(1)=0$, the coefficient $\dot a(t)/a(t)$ is singular at $t=1$, so in practice the reverse dynamics are integrated on an interval $[t_0,t_M]\subset(0,1)$, with $p_{t_M}$ approximated by $\mathcal N(0,I)$. A Langevin corrector needs only the score at its own level and can also be run at the endpoints.

\paragraph*{The denoising kernel.}
Reversing the noising kernel under the prior defines the \emph{denoising kernel} $\bwdh{K}_{0\mid t}$,
\begin{equation}\label{eq:denoising-kernel}
    p_t(x_t)\,\bwdh{K}_{0\mid t}(x_0\mid x_t)=p_0(x_0)\,\fwdh{K}_{t\mid 0}(x_t\mid x_0),
\end{equation}
the conditional law of the clean state given the noisy one: for $(X_0,X_t)\sim p_0\otimes\fwdh{K}_{t\mid 0}$, $X_0\mid X_t=x_t$ has law $\bwdh{K}_{0\mid t}(\cdot\mid x_t)$, and throughout a conditional expectation $\E[f(X_0)\mid X_t=x_t]$ means the integral of $f$ against it. It describes which clean states are compatible with $x_t$: a spike near one clean state at low noise, a broad law spread over every clean state the prior allows at high noise. Its mean and covariance,
\begin{equation}\label{eq:denoiser-cov}
    \xden(x_t)\coloneqq\E\bigl[X_0\mid X_t=x_t\bigr],
    \qquad
    \Sig(x_t)\coloneqq\operatorname{Cov}\bigl[X_0\mid X_t=x_t\bigr],
\end{equation}
are what the score gives us. Tweedie's formulas \citep{robbins1956empirical,efron2011tweedie} read
\begin{equation}\label{eq:tweedie-bg}
    \xden(x_t)=\frac{1}{\sqrt{a(t)}}\bigl(x_t+\sigma_t^2\,\nabla_{x_t}\log p_t(x_t)\bigr),
    \qquad
    \Sig(x_t)=\mathrm{SNR}(t)^{-1}\bigl(I+\sigma_t^2\,\nabla_{x_t}^2\log p_t(x_t)\bigr),
\end{equation}
so the \emph{denoiser} $\xden$ is computable from the score network and the covariance from its Jacobian, while the kernel itself is not; the covariance is the kernel width squared, up to the curvature correction. Differentiating the first formula and comparing with the second gives the covariance form of the denoiser Jacobian,
\begin{equation}\label{eq:tweedie-jacobian}
    \Jdps(x_t)\coloneqq\nabla_{x_t}\xden(x_t)=\frac{\sqrt{a(t)}}{\sigma_t^2}\,\Sig(x_t)=\frac{1}{\sqrt{a(t)}}\bigl(I+\sigma_t^2\,\nabla_{x_t}^2\log p_t(x_t)\bigr),
\end{equation}
which is symmetric positive semidefinite. All three are properties of the prior alone. Throughout, a hat marks a quantity built from the prior denoiser, a star a quantity of the exact extension of \Cref{sec:bg-dps}, and undecorated symbols a generic extension.

\paragraph*{Other parametrisations.}
The variance-exploding form of \citet{karras2022elucidating}, $x=x_0+\sigma\varepsilon$, is ours after the change of variables $x_t\mapsto x_t/\sqrt{a(t)}$, under which the $\sqrt a$ factors disappear and the kernel width $\mathrm{SNR}(t)^{-1/2}$ is the noise level $\sigma$; every statement below transfers, so the results apply to DDPM and EDM parametrisations alike. We keep the variance-preserving form because the Gaussian reference at $t=1$ is then exact.

\paragraph*{Predictor--corrector decomposition.}
The reverse SDE \eqref{eq:reverse} is simulated in practice by predictor--corrector (PC) schemes \citep{songICLR2021scorebasedSDE}. Split its drift as a probability-flow term plus a Langevin term \citep{songICLR2021scorebasedSDE,karras2022elucidating},
\begin{equation}\label{eq:pc-split}
\rmd \bwdh{X}_t =
\underbrace{\frac{\dot a(t)}{2a(t)}\bigl(\bwdh{X}_t+\nabla_{x_t}\log p_t(\bwdh{X}_t)\bigr)\,\rmd t}_{\text{predictor}}
+
\underbrace{\frac{\dot a(t)}{2a(t)}\nabla_{x_t}\log p_t(\bwdh{X}_t)\,\rmd t + \sqrt{-\frac{\dot a(t)}{a(t)}}\,\rmd \bwdh{W}_t}_{\text{corrector}} .
\end{equation}
The two pieces are the base objects of everything that follows. The \emph{predictor} is the probability-flow ODE
\begin{equation}\label{eq:pf-ode}
    \frac{\rmd x_t}{\rmd t}=\frac{\dot a(t)}{2a(t)}\bigl(x_t+\nabla_{x_t}\log p_t(x_t)\bigr),
\end{equation}
run from a level $t$ to a lower level $t'<t$; its flow carries $p_t$ to $p_{t'}$, because the marginals $p_t=p_0\fwdh{K}_{t\mid0}$ solve the continuity equation for this drift \citep{songICLR2021scorebasedSDE}. The \emph{corrector} is overdamped Langevin dynamics for $p_t$ at fixed $t$, in a virtual time $\tau$,
\begin{equation}\label{eq:langevin}
    \rmd X_\tau=\nabla_{x_t}\log p_t(X_\tau)\,\rmd\tau+\sqrt2\,\rmd W_\tau ,
    \qquad
    \rmd\tau=-\frac{\dot a(t)}{2a(t)}\,\rmd t ,
\end{equation}
which is the Langevin term of \eqref{eq:pc-split} with the virtual-time rate on the right; it leaves $p_t$ invariant and requires only the score. Both ingredients will be reused for guided families in \Cref{sec:predictor-corrector}, where the fact that the predictor transports $p_t$ turns out to be a property of Gaussian noisings and of nothing else.

\subsection{The guidance problem}
\label{sec:bg-guidance}

The target is the prior tilted by a \emph{potential} $\ell_0:\X\to\R$,
\begin{equation}\label{eq:posterior}
    p_{0,1}(x_0)\coloneqq\frac{p_0(x_0)\,e^{\ell_0(x_0)}}{Z},\qquad Z\coloneqq\E_{p_0}\bigl[e^{\ell_0(X_0)}\bigr]<\infty,
\end{equation}
which we can evaluate and differentiate in $x_0$. The main instance is Bayesian: an observation $y$ linked to the clean state through a likelihood, $\ell_0(x_0)=\log L_0(y\mid x_0)$, in which case $p_{0,1}$ is the posterior $p_0(\cdot\mid y)$ and $Z$ is the evidence; this is the setting of our experiments, and we keep the name \emph{posterior} for $p_{0,1}$ in general. Reward or constraint guidance, with $\ell_0$ a scaled reward or a soft constraint, is covered by the same statements. Since the potential lives on clean states while the prior is accessible only through noised scores, the problem is to connect the two. Throughout, $\X=\R^d$, $x_t$ denotes a point of $\X$ at noise level $t$ and $x_0$ a clean state.

\paragraph*{Tempering.}
Between the prior and the posterior sits the clean power posterior
\begin{equation}\label{eq:clean-power-posterior}
    p_{0,g}(x_0) \propto p_0(x_0)\,e^{g\,\ell_0(x_0)},
    \qquad g\in[0,1],
\end{equation}
which interpolates between the prior ($g=0$) and the posterior ($g=1$) \citep{gelman1998simulating,neal2001annealed,friel2008marginal}. The exponent $g$ plays the role of an inverse temperature in the sense of tempered posteriors; it is distinct from the extrapolation weight of classifier-free guidance, which need not lie in $[0,1]$. A guided sampler has two directions available to it: it can reduce the noise level $t$, and it can raise the guidance strength $g$. The objects below live on the $(t,g)$ plane.

\paragraph*{Extensions of the potential.}
A guided sampler adds a potential term to the prior score, and to do so it needs the potential at noisy states.
\begin{definition}[Potential extension]\label[definition]{def:potential-extension}
An \emph{extension} of $\ell_0$ is a family $\ell_{t,g}:\X\to\R$, indexed by $t\in[0,1]$ and $g\in[0,1]$, continuously differentiable in $x_t$ with $p_te^{\ell_{t,g}}$ integrable, continuous in $t$, agreeing with the tempered potential at the clean end, $\ell_{0,g}=g\,\ell_0$, and constant in $x_1$ at the noisy end.
\end{definition}
It defines the \emph{guided family}
\begin{equation}\label{eq:guided-family}
    p_{t,g}(x_t)\propto p_t(x_t)\,e^{\ell_{t,g}(x_t)},
    \qquad p_{0,g}\ \text{the power posterior \eqref{eq:clean-power-posterior}},
\end{equation}
whose score is the prior score plus the gradient of the extension,
\begin{equation}\label{eq:guided-score}
    \nabla_{x_t}\log p_{t,g}(x_t)=\nabla_{x_t}\log p_t(x_t)+\nabla_{x_t}\ell_{t,g}(x_t).
\end{equation}
For a \emph{guidance schedule} $t\mapsto g(t)$ with $g(1)=0$ and $g(0)=1$, the \emph{guided path with schedule $g$} is
\begin{equation}\label{eq:guided-path}
    \pi_t(x_t)\coloneqq p_{t,g(t)}(x_t),\qquad \pi_1=p_1,\quad \pi_0=p_{0,1}.
\end{equation}
It runs from the Gaussian reference to the posterior for every extension, since $p_{1,g}=p_1$ for every $g$ (the kernel $\fwdh{K}_{1\mid 0}$ does not depend on $x_0$) and $p_{0,1}$ is the posterior. In practice the path is sampled by running the reverse dynamics \eqref{eq:reverse} with the score of the path in place of the prior score,
\begin{equation}\label{eq:guided-sde}
    \rmd \bwdh{X}_t = \left(\frac{\dot a(t)}{2a(t)}\bwdh{X}_t + \frac{\dot a(t)}{a(t)}\nabla_{x_t}\log\pi_t(\bwdh{X}_t)\right)\rmd t + \sqrt{-\frac{\dot a(t)}{a(t)}}\,\rmd \bwdh{W}_t,
    \qquad \bwdh{X}_1\sim\mathcal N(0,I),
\end{equation}
integrated from $t=1$ to $t=0$; $g\equiv0$ recovers the prior dynamics, and a predictor and a corrector for the path are obtained from \eqref{eq:pc-split}--\eqref{eq:langevin} by the same substitution (\Cref{sec:predictor-corrector}). The guidance problem is the choice of the extension and of the schedule. 

\subsection{The exact extension and the DPS extension}
\label{sec:bg-dps}

Two extensions are compared throughout. Both start from the clean potential and the denoising kernel of \Cref{sec:bg-prior}, and they differ in whether the tilt $e^{g\ell_0}$ is averaged over the kernel or evaluated at its mean.

\paragraph*{The exact extension.}
Averaging the tempered tilt against the denoising kernel over all clean states compatible with $x_t$ gives
\begin{equation}\label{eq:exact-extension}
    \lex_{t,g}(x_t) \coloneqq \log\E\bigl[e^{g\,\ell_0(X_0)}\,\big|\,X_t=x_t\bigr],
    \qquad
    \pex_{t,g}(x_t) \propto p_t(x_t)\,e^{\lex_{t,g}(x_t)}.
\end{equation}
By the reversal identity \eqref{eq:denoising-kernel}, $\pex_{t,g}=p_{0,g}\fwdh{K}_{t\mid0}$ is the Gaussian noising of the power posterior, the \emph{noised power posterior}, so $\lex_{t,g}$ is an extension and $\pex_{t,g}$ inherits the whole structure of \Cref{sec:bg-prior} at every fixed $g$: a denoising kernel, a denoiser, and a predictor that transports it. We call it the \emph{exact} extension, and its guided path with schedule $g(t)$ is $\piex_t\coloneqq\pex_{t,g(t)}$, the exact path. The tempering power sits inside the expectation, so $\lex_{t,g}\neq g\,\lex_{t,1}$ for $0<t<1$. It is not computable: each evaluation is a conditional expectation under $\bwdh{K}_{0\mid t}$, which amounts to averaging over reverse-SDE paths started at $x_t$. Equivalently, $e^{\lex_{t,g}}$ is the Doob $h$-function of the reverse process \eqref{eq:reverse} for the terminal reward $e^{g\ell_0}$, so the guided dynamics \eqref{eq:guided-sde} with $\lex_{t,g}$ at fixed $g$ are the reverse process conditioned on that reward \citep{heng2021simulating,denker2024deft}.

\paragraph*{The DPS extension.}
Diffusion posterior sampling \citep{chung2023dps} replaces the denoising kernel by a point mass at its mean, the computable denoiser $\xden(x_t)$ of \eqref{eq:tweedie-bg}, with the tempering power outside the plug-in, which is the natural operation for a point-mass approximation:
\begin{equation}\label{eq:dps-extension}
    \ldps_{t,g}(x_t) \coloneqq g\,\ell_0\bigl(\xden(x_t)\bigr),
    \qquad
    \phat_{t,g}(x_t) \propto p_t(x_t)\,e^{\ldps_{t,g}(x_t)}.
\end{equation}
In this paper ``DPS'' refers to the extension \eqref{eq:dps-extension}; the baselines of \Cref{sec:experiments} labelled backward SDE and probability-flow ODE are the pure predictors of \Cref{sec:predictor-corrector} run with its score. The original algorithm pairs the extension with a data-dependent step size in place of the power $g$ \citep{chung2023dps}; we treat the guidance strength as a schedule to be chosen.
Differentiating gives the DPS score
\begin{equation}\label{eq:dps-score}
    \nabla_{x_t}\log\phat_{t,g}(x_t)
    =
    \nabla_{x_t}\log p_t(x_t)
    +
    g\,\Jdps(x_t)^{\!\top}\,
    \nabla\ell_0\bigl(\xden(x_t)\bigr),
\end{equation}
computable from the base diffusion alone, at the cost of one evaluation of the score network and one vector-Jacobian product through the denoiser.

The two extensions agree at both endpoints. At $t=0$ the kernel is a point mass, $\xden[0]=\mathrm{id}$, so $\phat_{0,g}=\pex_{0,g}=p_{0,g}$ for every $g$. At $t=1$ the kernel is the prior, $\xden(x_t)\to\E[X_0]$, so both extensions are constant in $x_1$ and $\phat_{1,g}=\pex_{1,g}=p_1$ for every $g$. The two approach that endpoint differently, however. The exact extension is a Gaussian noising of $p_{0,g}$ and is smoothed continuously as $t\to1$, while the DPS extension evaluates $\ell_0$ at the shrunk state $\xden(x_t)$, at full sharpness, and only becomes constant in the limit $a(t)\to0$; for a Gaussian prior, for instance, $\xden(x_t)=\sqrt{a(t)}\,x_t$ and $\ldps_{t,g}(x_t)=g\,\ell_0(\sqrt{a(t)}\,x_t)$ keeps every feature of the potential at $x_t=x_0/\sqrt{a(t)}$ until it runs off to infinity; \Cref{fig:path-heatmap} shows the two paths under a linear schedule. In the interior they differ in general, and the difference need not be small: \Cref{sec:dps-approximation} identifies what the point-mass approximation discards and gives an example in which the discrepancy is arbitrarily large. Both are extensions in the sense of \Cref{sec:bg-guidance}; they differ only in the law or point at which the clean potential is evaluated.

%% file: 03_guidance-algorithms.tex
\section{Correction along the DPS Path}
\label{sec:correction}

Guided sampling as described in \Cref{sec:bg-guidance} can fail in two independent ways. The step can be wrong: the reverse dynamics \eqref{eq:guided-sde} may not carry the guided family from one level to the next. And the extension can be wrong: the plug-in potential may guide towards the wrong clean states. \Cref{sec:predictor-corrector} shows that the DPS path requires correction and states the sampler. Endpoint agreement then identifies the posterior under full equilibration, while finite computation also requires a usable intermediate path. \Cref{sec:dps-approximation} develops two complementary requirements: denoiser consistency, which excludes misleading plug-in guidance, and conditional score-magnitude stability, which keeps the guided score within a controlled additive increase over the prior score under the DPS path. \Cref{sec:guidance-schedule} combines them into the guidance schedule; \Cref{sec:tuning} controls stiffness through the corrector update and step size.

\subsection{Why a corrector: predictor and corrector steps for a guided path}
\label{sec:predictor-corrector}

The predictor--corrector split of \Cref{sec:bg-prior} carries over to a guided path, but only the corrector keeps its meaning.
Replacing $p_t$ by the guided path $\pi_t$ in \eqref{eq:pf-ode} and \eqref{eq:langevin} gives the predictor and the corrector for the guided dynamics \eqref{eq:guided-sde}: the \emph{guided predictor}
\begin{equation}\label{eq:guided-pf-ode}
    \frac{\rmd x_t}{\rmd t}=\frac{\dot a(t)}{2a(t)}\bigl(x_t+\nabla_{x_t}\log\pi_t(x_t)\bigr),
\end{equation}
run from a level $t$ to a lower level $t'<t$, and the \emph{guided corrector}, Langevin dynamics for $\pi_t$ at a fixed level,
\begin{equation}\label{eq:guided-langevin}
    \rmd X_\tau=\nabla_{x_t}\log\pi_t(X_\tau)\,\rmd\tau+\sqrt2\,\rmd W_\tau .
\end{equation}
Both require only the score of the path, the prior score plus the gradient of the extension \eqref{eq:guided-score}. 
The corrector, in continuous time, leaves $\pi_t$ invariant whatever the extension is. 
Whether the predictor carries $\pi_t$ to $\pi_{t'}$ depends on the family, and the following proposition characterises when it does.

\begin{proposition}\label[proposition]{prop:predictor-transport}
Let $(\pi_t)_{t\in[t_0,1]}$ be positive $C^2$ densities with finite second moments, continuously differentiable in $t$. The guided predictor \eqref{eq:guided-pf-ode} transports the family, that is
\begin{equation}\label{eq:transport-continuity}
    \partial_t\pi_t+\nabla_{x_t}\!\cdot\Bigl(\pi_t\,\frac{\dot a(t)}{2a(t)}\bigl(x_t+\nabla_{x_t}\log\pi_t\bigr)\Bigr)=0\quad\text{on }[t_0,1),
\end{equation}
if and only if $\pi_t=\pi_{t_0}\fwdh{K}_{t\mid t_0}$ for all $t<1$, that is, the family is the Gaussian noising of its own clean endpoint. If $\pi_t$ is continuous at $t=1$, the identity extends there by continuity. The same equivalence holds for the reverse Fokker--Planck equation associated with \eqref{eq:guided-sde}, and hence for the reverse SDE whenever that equation is well posed and its solution is unique.
\end{proposition}

The proof is in \Cref{sec:app-proofs}. 
The proposition is the converse of the statement in \Cref{sec:bg-prior} that the probability-flow ODE has the marginals $p_t=p_0\fwdh{K}_{t\mid0}$. 
It has one consequence for each family of interest. 
For the exact extension at frozen $g$, the family $t\mapsto\pex_{t,g}$ is a noising, so its predictor is a transport in $t$. 
The exact path $\piex_t=\pex_{t,g(t)}$ is a noising only on stretches where $g$ is constant, and $g$ must rise from $0$ to $1$ somewhere, so even with the exact extension a pure predictor does not follow the path: \textit{tempering across $g$ is a change of target that only a corrector can equilibrate}. 
For the DPS extension the family $\phat_{t,g}$ is in general not a noising of any clean law, even at frozen $g$. 
Both failures are errors in the drift rather than its discretisation, and they persist as the step size shrinks.

\paragraph{The corrector sampler.}
A \emph{pure predictor} integrates \eqref{eq:guided-sde} or \eqref{eq:guided-pf-ode} from $t=1$ to $t=0$; with the DPS score, this gives the original DPS algorithm.
The Langevin corrector requires only the score of each target along the path, so we may use the computationally cheap DPS path
\begin{equation}\label{eq:dps-path}
    \pdps_t(x_t)\coloneqq\phat_{t,g(t)}(x_t),
    \qquad
    \pdps_1=p_1,
    \quad
    \pdps_0=p_{0,1},
\end{equation}
whose score is available from \eqref{eq:dps-score} using one prior-score evaluation and one vector--Jacobian product.
Let $1=t_M>\cdots>t_0\ge0$ be a decreasing grid and let $\Kcor_t$ be a Markov kernel that leaves the target $\pdps_t$ invariant, that is $\pdps_t\Kcor_t=\pdps_t$.
A \emph{pure corrector} applies these invariant transitions along the grid:
\[
    X\sim p_1;
    \qquad
    X\sim\Kcor_{t_j}^{\Nloc}(X,\cdot)
    \quad\text{for }j=M-1,\ldots,0;
    \qquad
    \text{return }X.
\]
In our implementation, $\Kcor_t$ is obtained from the Langevin corrector \eqref{eq:guided-langevin}, giving annealed Langevin dynamics \citep{song2019generative,neal2001annealed}, and $\Nloc$ is the number of corrector steps taken at each level.
Each level is initialised from the preceding one and then moved towards equilibrium under $\pdps_{t_j}$.
In the full-equilibration limit, the state at level $t_j$ is distributed according to $\pdps_{t_j}$. With $t_0=0$ the final state is therefore distributed according to $\pdps_0=p_{0,1}$, the exact posterior.

Under finite computation, the choice of annealing path is critical because the output at each level becomes the warm start for the next.
We therefore optimise the path and corrector so that each level provides an effective warm start for the following one, guided by two requirements.
\emph{Stability} has two parts: path stability keeps the likelihood contribution within a controlled increase over the prior score under the conditional DPS path, while corrector stability, developed in \Cref{sec:tuning}, controls the local curvature and discrete update.
\emph{Consistency} requires the intermediate likelihood extension to induce the same local likelihood preferences as the clean potential $\ell_0$, steering particles through prior-supported regions towards states favoured by the posterior.
This reduces excursions into low-prior-probability regions where the learned score is less reliable.
\Cref{sec:dps-approximation,sec:guidance-schedule} develop these path requirements, while \Cref{sec:tuning} constructs the corresponding corrector update, step size and grid.

\subsection{Consistency and stability of the DPS path}
\label{sec:dps-approximation}

A DPS likelihood extension defines a family of possible annealing paths, with each guidance schedule $g(t)$ selecting a particular path.
To make annealed Langevin sampling feasible along the selected path, we impose additional conditions that control pathological intermediate targets.
In this section, we formulate these conditions as consistency and stability and explain why both are needed for reliable Bayesian inference under finite computation.

\subsubsection{Prior and Likelihood assumptions}
\label{sec:assumptions}
To formulate consistency and stability, we require regularity of the clean potential and finite clean-state moments.

\begin{assumption}[Potential regularity]\label[assumption]{ass:likelihood}
For a random vector $Z$ and $m\ge1$ write $\|Z\|_m\coloneqq(\E\|Z\|^m)^{1/m}$, where $\|\cdot\|$ is the Euclidean norm. Let $X_0\sim p_0$ have a finite fourth moment, $\|X_0\|_4<\infty$, and let $\ell_0\in C^{1,1}(\R^d)$, with
\[
    L_\ell\coloneqq\operatorname{Lip}(\nabla\ell_0)<\infty,
    \qquad
    \Cl\coloneqq\|\nabla\ell_0(X_0)\|_2\in(0,\infty).
\]
\end{assumption}

For the predicted clean state $\hat X_{0\mid t}\coloneqq\xden(X_t)=\E[X_0\mid X_t]$, \Cref{ass:likelihood} and conditional Jensen give the uniform fourth-moment bound
\begin{equation}\label{eq:likelihood-fourth-moment}
    \bigl\|\nabla\ell_0(\hat X_{0\mid t})\bigr\|_4
    \le C_{\ell,4}
    \coloneqq \|\nabla\ell_0(0)\|+L_\ell\|X_0\|_4.
\end{equation}
The constant $\Cl$ is the mean-square size of the clean-end likelihood force, while $C_{\ell,4}$ controls its tails.
An absolute bound on the complete guided score additionally requires finite prior score energy. This is separate from the relative stability of the likelihood contribution.
\begin{assumption}[Prior score energy]\label[assumption]{ass:prior-score}
For $X_t\sim p_t$ and some $t_0\in[0,1)$,
\[
    C_{\mathrm{prior}}
    \coloneqq
    \sup_{t\in[t_0,1]}\|\nabla_{x_t}\log p_t(X_t)\|_2
    <\infty.
\]
\end{assumption}

The prior-weighted stability bound below transfers to the target distribution of the corrector under a one-sided overlap condition on the selected DPS path.
\begin{assumption}[Prior--likelihood overlap]\label[assumption]{ass:prior-likelihood-overlap}
There exists $C_{\mathrm{match}}\ge1$ such that, for every $t\in[0,1]$ and every Borel set $A\subseteq\mathbb R^d$,
\[
    \pdps_t(A)\le C_{\mathrm{match}}\,p_t(A).
\]
\end{assumption}
The likelihood may downweight prior mass arbitrarily; the assumption controls its amplification into regions that are rare under $p_t$.
The Gaussian likelihoods with polynomial observation maps used in our experiments have locally Lipschitz gradients of polynomial growth instead; the same arguments apply after localisation when the corresponding higher moments are finite, while their numerical step stability is governed by the interior condition of \Cref{sec:tuning}.
For $t_0>0$, Gaussian smoothing supplies finite prior score energy under mild moment conditions; taking $t_0=0$ additionally requires finite Fisher information of $p_0$. The curvature assumptions required for a stable discrete corrector step are stated separately in \Cref{sec:tuning}.

\subsubsection{Consistency of the denoiser}
\label{sec:denoiser-consistency}

The central approximation in DPS is to evaluate the clean potential at the conditional mean of $X_0$.
Consistency measures how faithfully this plug-in approximation reproduces the likelihood guidance induced by the ideal Doob $h$-transform.
For a forward pair $(X_0,X_t)\sim p_0\otimes\fwdh{K}_{t\mid0}$, DPS evaluates the potential at the predicted clean state $\hat X_{0\mid t}$. 
Write
\begin{equation}\label{eq:displacement}
    \Delta\hat X_{0\mid t}\coloneqq\hat X_{0\mid t}-X_0
\end{equation}
for the discrepancy between the predicted and actual clean states.
The quality of this substitution depends on how well $\hat X_{0\mid t}$ aligns with $X_0$ for the inverse problem. Here, consistency means that the predicted and actual clean states induce the same potential and the same local likelihood force. We measure these two forms of agreement by the zeroth- and first-order consistency errors
\begin{equation}\label{eq:plugin-errors}
    \eta_0(t)\coloneqq\bigl\|\ell_0(\hat X_{0\mid t})-\ell_0(X_0)\bigr\|_2,
    \qquad
    \eta_1(t)\coloneqq\frac{\bigl\|\nabla\ell_0(\hat X_{0\mid t})-\nabla\ell_0(X_0)\bigr\|_2}{\bigl\|\nabla\ell_0(X_0)\bigr\|_2}.
\end{equation}
The zeroth-order error $\eta_0$ measures agreement in potential value, and the first-order error $\eta_1$ measures agreement in the direction and magnitude of the likelihood force. Together they distinguish a denoiser that moves to a different likelihood level from one that changes the local likelihood geometry.
We combine them into the \emph{denoiser consistency error}
\begin{equation}\label{eq:plugin-error}
    \eta(t)\coloneqq\eta_1(t)\bigl(1+\eta_0(t)\bigr).
\end{equation}
The factor $\eta_1$ measures the error in the local linear approximation used by DPS, while $1+\eta_0$ accounts for its amplification when the predicted and actual clean states have substantially different potential values. For an affine potential $\eta_1=0$, and the tangent approximation is exact across the denoising kernel. At the clean endpoint $\hat X_{0\mid0}=X_0$, so $\eta_0(0)=\eta_1(0)=\eta(0)=0$.

\begin{proposition}[Denoiser consistency at low noise]\label[proposition]{prop:consistency}
Under \Cref{ass:likelihood}, for $0<t<1$,
\[
    \eta(t)\le C\,\mathrm{SNR}(t)^{-1/2},
\]
and $\eta(0)=0$.
\end{proposition}

\begin{figure}[t]
    \centering
    \includegraphics[width=\linewidth]{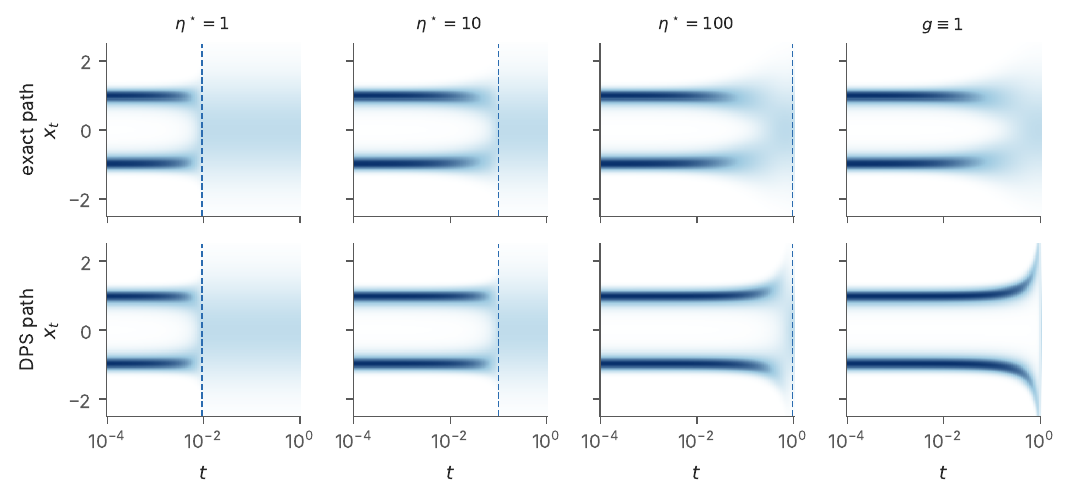}
    \caption{The effect of the tolerance. Exact guided path (top) and DPS guided path (bottom) under $g_{\eta^\star}$ for $\eta^\star=1$, $10$, $100$ and with guidance always on, on the example of \Cref{sec:example}; shading is the density at each level and the dashed line is where guidance switches on. At $\eta^\star=1$ the two paths agree; as the tolerance grows guidance switches on at wider kernels and the DPS path places mass where the exact path has none, until with guidance always on the two have nothing in common at high noise.}
    \label{fig:paths-eta-star}
\end{figure}

\paragraph{The consistency window.}\label{sec:window}
For a nonlinear potential $\eta$ may be nonmonotone in $t$, so we define the \emph{consistency threshold} as the largest level below which the denoiser consistency error stays within tolerance,
\begin{equation}\label{eq:t-eta}
    t_{\eta^\star}\coloneqq\sup\bigl\{t\in[0,1]:\ \eta(t')\le\eta^\star\ \text{for all } t'\le t\bigr\},
\end{equation}
and the \emph{consistency window} as $[0,t_{\eta^\star}]$. The threshold is positive by \Cref{prop:consistency}; we refine the unconditional grid near the clean end until its first positive level lies inside the window, then find the discrete threshold by an upward line search (\Cref{alg:estimate-consistency}). The tolerance $\eta^\star$ is the one tuning parameter of the schedule. We use $\eta$ as a computable proxy for the relative size of the gap between the DPS and exact denoisers (\Cref{sec:plugin-error}), so $\eta^\star=1$ marks the level at which this proxy reaches the scale of the DPS displacement itself. Its value within that order of magnitude is a convention, and we fix $\eta^\star=1$. \Cref{fig:paths-eta-star} shows the effect of varying it.

\subsubsection{Denoiser consistency controls guidance error}\label{sec:denoiser-displacement}\label{sec:plugin-error}
The consistency error $\eta$ compares the predicted and actual clean states, whereas the sampler uses the DPS score. We therefore connect this diagnostic to the error in the guidance used by the sampler.
Write $\Tw[\nu]$ for Tweedie's formula applied to a density $\nu$ on $\X$ at level $t$,
\begin{equation}\label{eq:tweedie-map}
    \Tw[\nu](x_t)\coloneqq\frac{1}{\sqrt{a(t)}}\bigl(x_t+\sigma_t^2\,\nabla_{x_t}\log\nu(x_t)\bigr),
\end{equation}
so that the prior denoiser is $\xden=\Tw[p_t]$. Applying $\Tw$ to the guided family \eqref{eq:guided-family} and using the score split \eqref{eq:guided-score}, the guidance of any extension is a displacement of the denoiser,
\begin{equation}\label{eq:guidance-displacement}
    \nabla_{x_t}\ell_{t,g}(x_t)=\frac{\sqrt{a(t)}}{\sigma_t^2}\Bigl(\Tw[p_{t,g}](x_t)-\Tw[p_t](x_t)\Bigr),
\end{equation}
so two extensions differ in their guidance exactly as their denoisers differ. The exact extension reweights the whole denoising kernel by $e^{g\ell_0}$, whereas DPS retains the first-order covariance shift obtained by linearising the potential at the kernel mean; this shift is exact when the kernel is Gaussian and the potential is affine. The exact and DPS denoisers, $\xpost\coloneqq\Tw[\pex_{t,g}]$ and $\xdpsg\coloneqq\Tw[\phat_{t,g}]$, are
\begin{align}
    \xpost(x_t)&=\frac{\E_{x_t}\bigl[X_0\,e^{g\ell_0(X_0)}\bigr]}{\E_{x_t}\bigl[e^{g\ell_0(X_0)}\bigr]},
    \qquad \E_{x_t}\ \text{the expectation under }\bwdh{K}_{0\mid t}(\cdot\mid x_t),\label{eq:post-denoiser}\\
    \xdpsg(x_t)&=\xden(x_t)+g\,\Sig(x_t)\,\nabla\ell_0\bigl(\xden(x_t)\bigr).\label{eq:dps-denoiser}
\end{align}
Thus DPS approximates the exact likelihood-reweighted mean by one gradient step from the prior denoiser, preconditioned by the kernel covariance. The first-order error $\eta_1$ measures the error of the tangent approximation, while the zeroth-order error $\eta_0$ measures its amplification under likelihood reweighting. We therefore use $\eta=\eta_1(1+\eta_0)$ as a computable proxy for the relative gap between the DPS and exact denoisers. By \eqref{eq:guidance-displacement}, this denoiser gap is exactly the guidance error,
\begin{equation}\label{eq:mismatch-gap}
    \nabla_{x_t}\log\phat_{t,g}(x_t)-\nabla_{x_t}\log\pex_{t,g}(x_t)
    =\frac{\sqrt{a(t)}}{\sigma_t^2}\bigl(\xdpsg(x_t)-\xpost(x_t)\bigr),
\end{equation}
which \Cref{thm:dps-optimal-gap} bounds in $L^2(\pdps_t)$ along the proposed schedule by $C_{\mathrm{match}}^{1/2}C\,\mathrm{SNR}(t)^{-1/2}$ at low noise. This comparison is not required for endpoint correctness under full equilibration; it justifies the consistency gate when computation at each level is finite.

\subsubsection{Stability of the DPS score}\label{sec:score-stability}
Here, path stability means that likelihood guidance adds a uniformly controlled force in $L^2(\pdps_t)$ to the prior score along the annealing path. We first establish the corresponding prior-weighted estimate in $L^2(p_t)$ and then transfer it to the conditional path using \Cref{ass:prior-likelihood-overlap}.
The bound below shows that the added force scales as $g(t)/\sqrt{a(t)}$, so schedules with $g\le\sqrt a$ keep it uniformly controlled.
From \eqref{eq:dps-score}, the added force for conditioning is
\[
    \nabla_{x_t}\log\pdps_t(x_t)-\nabla_{x_t}\log p_t(x_t)
    =g(t)\,\Jdps(x_t)^{\!\top}\nabla\ell_0\bigl(\xden(x_t)\bigr).
\]
The Jacobian $\Jdps=\nabla_{x_t}\xden$ appears because the likelihood is evaluated at the predicted clean state, while its contribution to the score is differentiated with respect to the noisy state. 
The covariance identity \eqref{eq:tweedie-jacobian} expresses this sensitivity in terms of the width of the denoising kernel:
\[
    \Jdps(X_t)=\frac{\sqrt{a(t)}}{\sigma_t^2}\Sig(X_t).
\]
In clean-state coordinates the Gaussian noise has scale $\mathrm{SNR}(t)^{-1/2}$, and the operator norm of the covariance is of order $\mathrm{SNR}(t)^{-1}$ in fourth moment. More precisely, the denoising error is the Gaussian residual minus its conditional mean, which implies
\[
    \left\|\|\Sig(X_t)\|_{\mathrm{op}}\right\|_4
    \le 4\|\varepsilon\|_8^2\,\mathrm{SNR}(t)^{-1}.
\]
Consequently,
\[
    \left\|\|\Jdps(X_t)\|_{\mathrm{op}}\right\|_4
    \le 4\|\varepsilon\|_8^2
    \frac{\sqrt{a(t)}}{\sigma_t^2}\mathrm{SNR}(t)^{-1}
    =\frac{4}{\sqrt{a(t)}}\|\varepsilon\|_8^2.
\]
This covariance bound cancels the factor $\sigma_t^{-2}$ in the pullback, leaving only the possible amplification $a(t)^{-1/2}$.
Combining this estimate with the likelihood-force bound \eqref{eq:likelihood-fourth-moment} and H\"older's inequality, under \Cref{ass:likelihood}, for every schedule $g$ and every $0<t<1$, with $X_t\sim p_t$ (\Cref{sec:app-proofs}),
\begin{align}\label{eq:main-bound}
    \bigl\|\nabla_{x_t}\log\pdps_t(X_t)-\nabla_{x_t}\log p_t(X_t)\bigr\|_2
    &\le 4\frac{g(t)}{\sqrt{a(t)}}\|\varepsilon\|_8^2 C_{\ell,4},\notag\\
    \bigl\|\nabla_{x_t}\log\pdps_t(X_t)\bigr\|_2
    &\le \bigl\|\nabla_{x_t}\log p_t(X_t)\bigr\|_2
    +4\frac{g(t)}{\sqrt{a(t)}}\|\varepsilon\|_8^2 C_{\ell,4} .
\end{align}
Thus the available bound on the added guidance scales as $g(t)/\sqrt{a(t)}$. 
Choosing 
\[
    g(t)=\sqrt{a(t)}\,q(t),
    \qquad 0\le q(t)\le1,
\]
cancels this remaining amplification. 
With $C_{\mathrm{stab}}\coloneqq4\|\varepsilon\|_8^2C_{\ell,4}$, the increase satisfies
\begin{equation}\label{eq:sqrt-a-cancellation}
    \bigl\|\nabla_{x_t}\log\pdps_t(X_t)-\nabla_{x_t}\log p_t(X_t)\bigr\|_2
    \le q(t)C_{\mathrm{stab}}
    \le C_{\mathrm{stab}}.
\end{equation}

\begin{theorem}[DPS-conditioned score stability]\label{thm:conditioned-score-stability}
Let \Cref{ass:likelihood,ass:prior-likelihood-overlap} hold and suppose $g(t)=\sqrt{a(t)}q(t)$ with $0\le q(t)\le1$.
Then, for every $0<t\le1$,
\begin{equation}\label{eq:conditioned-guidance-bound}
    \bigl\|\nabla_{x_t}\log\pdps_t
    -\nabla_{x_t}\log p_t\bigr\|_{L^2(\pdps_t)}
    \le C_{\mathrm{match}}^{1/2}q(t)C_{\mathrm{stab}}.
\end{equation}
If, in addition, \Cref{ass:prior-score} holds, then
\begin{equation}\label{eq:conditioned-score-bound}
    \sup_{t\in[t_0,1]}
    \bigl\|\nabla_{x_t}\log\pdps_t\bigr\|_{L^2(\pdps_t)}
    \le C_{\mathrm{match}}^{1/2}
    \bigl(C_{\mathrm{prior}}+C_{\mathrm{stab}}\bigr).
\end{equation}
\end{theorem}

For the proposed schedule, the factor $\sqrt a$ therefore permits full guidance at the clean endpoint, where $a(0)=q(0)=1$, while reducing it towards the noisy endpoint so that the likelihood contribution remains uniformly bounded in $L^2(p_t)$.
\Cref{thm:conditioned-score-stability} transfers this control to $L^2(\pdps_t)$, the ideal Langevin corrector's invariant law.

\subsubsection{Stability and consistency dichotomy}\label{sec:example}
The two requirements exclude different failures. The $\sqrt a$ scaling controls the magnitude of the guidance, while the consistency window restricts that bounded guidance to levels where the predicted clean state aligns with the actual clean state. The following many-to-one example exhibits both effects.

Take $X_0\sim\mathcal N(0,1)$ and $Y=h_k(X_0)+\noiseobs$ with $h_k(u)=u^{2k}$ and $\noiseobs\sim\mathcal N(0,\sigma_y^2)$. The map $h_k$ is many-to-one, so the observation $y=1$ has two clean explanations, $x_0=\pm1$, the two \emph{branches} of $h_k^{-1}(1)$; the potential is $\ell_0(x_0)=\log\varphi_{\sigma_y}(1-x_0^{2k})$ with $\varphi_\sigma$ the $\mathcal N(0,\sigma^2)$ density, and the posterior concentrates on the branches and suppresses the \emph{branch average} $x_0=0$, with $p_{0,1}(0)/p_{0,1}(1)=\exp(1/2-1/(2\sigma_y^2))$. 

\begin{figure}[t]
    \centering
    \includegraphics[width=\linewidth]{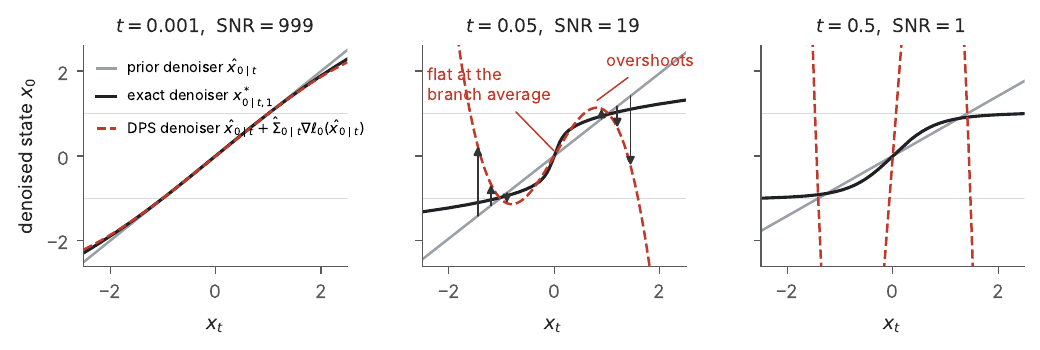}
    \caption{The prior, exact and DPS denoisers on the example of \Cref{sec:example} ($\sigma_y=0.3$, $g=1$) at three noise levels; arrows show the DPS step $\Sig\nabla\ell_0(\xden)$. The DPS and exact guidances are the gaps between the DPS, respectively exact, denoiser and the prior denoiser; the gap between the DPS and exact denoisers is the mismatch \eqref{eq:mismatch-gap}. At intermediate noise the DPS denoiser overshoots the branches and is flat at the branch average.}
    \label{fig:dps-denoisers}
\end{figure}

\begin{figure}[t]
    \centering
    \includegraphics[width=\linewidth]{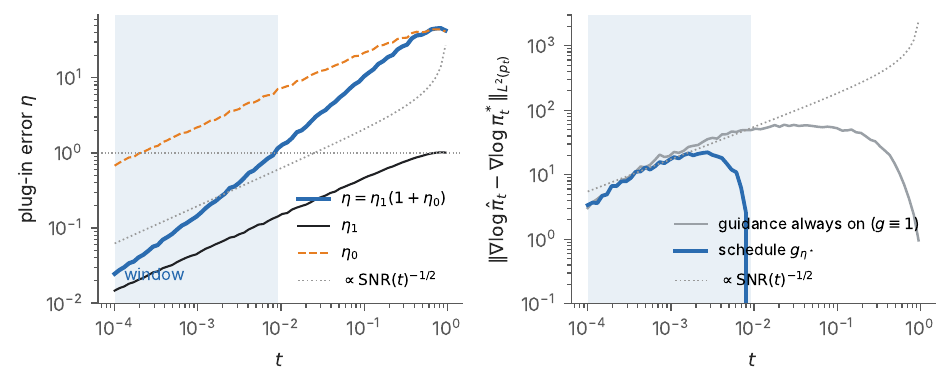}
    \caption{\emph{Left:} the denoiser consistency error $\eta=\eta_1(1+\eta_0)$ and its zeroth- and first-order components on the example, against diffusion time, with the kernel width $\mathrm{SNR}(t)^{-1/2}$ as reference, the tolerance $\eta^\star=1$ and the window shaded; the error follows the $\mathrm{SNR}^{-1/2}$ rate of \Cref{prop:consistency} at the clean end and leaves it where the kernel is wide. \emph{Right:} the prior-weighted diagnostic $\|\nabla\log\pdps_t-\nabla\log\piex_t\|_{L^2(p_t)}$ with guidance always on, against the same low-noise rate that enters \Cref{thm:dps-optimal-gap}; the diagnostic is informative inside the window only.}
    \label{fig:plugin-errors}
\end{figure}

For the Gaussian prior the denoiser is $\xden(x_t)=\sqrt{a(t)}\,x_t$ and the kernel is $\mathcal N(\xden(x_t),\sigma_t^2)$. 
Two things go wrong (\Cref{fig:example-branch} in \Cref{sec:app-branch-averaging}). 
Near the symmetry point $x_t=0$ the kernel straddles both branches while its mean sits at the branch average, where the likelihood is nearly zero: the exact extension integrates over both branches and retains them, DPS reads the potential at the branch average and sees nothing; writing $m\coloneqq\xden(x_t)$, \Cref{ex:DPS-failure} shows that the DPS guidance is $O(m^{2k-1})$ near $m=0$ while the exact guidance is $O(m)$ for every $k$, so the plug-in loses the branch-aware signal as $k$ grows. 
Away from the symmetry point the slope of $\ell_0$ near the branches is of order $\sigma_y^{-2}$, so at $\mathrm{SNR}(t)^{-1/2}=0.23$ the potential already changes by hundreds across the kernel and the DPS denoiser overshoots the branches (\Cref{fig:dps-denoisers}), although $\eta_1$ is only about $0.3$: the tilt amplifies a modest tangent error. 
\Cref{fig:plugin-errors} (left) shows $\eta_0$, $\eta_1$ and $\eta$ on this example; the window is $t\le t_{\eta^\star}\approx9\times10^{-3}$, and \Cref{fig:plugin-errors} (right) confirms that the measured mismatch between the DPS and exact guidances crosses one at the same level. 
That the window covers only the last percent of the noise range is a finding: for a potential this sharp the plug-in is trustworthy only near the clean end, which is the quantitative form of the claim that the DPS family is a surrogate to be corrected along, not a transport to be followed.

\subsection{A Stable and Consistent Guidance Schedule}
\label{sec:guidance-schedule}

We may define a schedule that attains the two requirements of stability and consistency set in \Cref{sec:dps-approximation}. 
Consistency gates guidance to the window $t\le t_{\eta^\star}$, and the factor $\sqrt a$ supplies conditional score-magnitude stability through the prior-weighted cancellation in \eqref{eq:sqrt-a-cancellation} and \Cref{ass:prior-likelihood-overlap}. Above the window we set $g(t)=0$. We take
\begin{equation}\label{eq:proposed-path}
    g_{\eta^\star}(t) = \sqrt{a(t)}\,\max\!\left\{0,\, 1-t/t_{\eta^\star}\right\},
\end{equation}
the $\sqrt a$ profile ramped linearly to zero at the threshold; the ramp is a choice of convenience. Inside the window its taper $q(t)=1-t/t_{\eta^\star}$ lies in $[0,1]$, and above the window $q(t)=0$. 
Thus \eqref{eq:sqrt-a-cancellation} keeps the guidance contribution below the uniform bound $C_{\mathrm{stab}}$ determined by the clean-state fourth-moment envelope $C_{\ell,4}$, while the consistency gate restricts that contribution to levels where the predicted clean state aligns with the actual one.
In the case we seek that $g$ is differentiable, we may also select $g_{\eta^\star}(t) = \sqrt{a(t)}\,\max\!\left\{0,\, (1-t/t_{\eta^\star})^2\right\}$, which obeys the endpoint conditions and lies within the stable and consistent region. 
We call this the quadratic consistent path. 

\subsubsection{Stability and DPS--exact consistency of the admitted path}\label{sec:main-theorem}
Terminal equilibration establishes endpoint correctness. The following result records the two roles of the schedule under the conditional DPS path: a score bound relative to prior sampling and convergence of the DPS guidance to the exact guidance at low noise.
The DPS--exact comparison additionally uses the following one-sided condition on the clean prior; it is not required for denoiser consistency or score-magnitude stability.
\begin{assumption}[Prior semiconcavity]\label[assumption]{ass:semiconcavity}
The prior has a positive density, $\log p_0\in W^{2,2}_{\mathrm{loc}}(\mathbb R^d)$, and there exists $C_{\mathrm{sc}}\in[0,\infty)$ such that
\[
    \nabla^2\log p_0(x)\preceq C_{\mathrm{sc}}I
\]
for almost every $x\in\mathbb R^d$, equivalently in the distributional sense.
\end{assumption}

\begin{theorem}[Stability and consistency of the proposed path]\label{thm:dps-optimal-gap}
Let \Cref{ass:likelihood,ass:prior-likelihood-overlap} hold, let $\pdps_t$ and $\piex_t$ be the DPS and exact paths with the schedule \eqref{eq:proposed-path}, and set $C_{\mathrm{stab}}\coloneqq4\|\varepsilon\|_8^2C_{\ell,4}$.
\begin{enumerate}
\item[(a)] \emph{Conditional score-magnitude stability.} The schedule has the form required by \Cref{thm:conditioned-score-stability}, with $q(t)=\max\{0,1-t/t_{\eta^\star}\}$. Hence, for every $t\in(0,1]$,
\begin{equation}\label{eq:path-bound}
    \bigl\|\nabla_{x_t}\log\pdps_t-\nabla_{x_t}\log p_t\bigr\|_{L^2(\pdps_t)}
    \le C_{\mathrm{match}}^{1/2}C_{\mathrm{stab}},
\end{equation}
and the full-score bound \eqref{eq:conditioned-score-bound} holds under \Cref{ass:prior-score}.
\item[(b)] \emph{DPS--exact consistency.} Suppose additionally that \Cref{ass:semiconcavity} holds. There are constants $\mathrm{SNR}_0$ and $C$, depending only on $d$, $C_{\mathrm{sc}}$, $L_\ell$ and $C_{\ell,4}$, such that $\pdps_t=\piex_t=p_t$ for $t\ge t_{\eta^\star}$, and for $0<t<t_{\eta^\star}$ with $\mathrm{SNR}(t)\ge\mathrm{SNR}_0$,
\begin{equation}\label{eq:consistency-bound}
    \bigl\|\nabla_{x_t}\log\pdps_t-\nabla_{x_t}\log\piex_t\bigr\|_{L^2(\pdps_t)}
    \le C_{\mathrm{match}}^{1/2}C\,\mathrm{SNR}(t)^{-1/2} .
\end{equation}
At $t=0$, the DPS and exact paths both equal $p_{0,1}$, so their endpoint scores coincide whenever the posterior score exists.
\end{enumerate}
\end{theorem}

The proof is in \Cref{sec:app-proofs}, where the theorem is restated with explicit constants. The diagnostic $\eta$ is estimated under the prior path, while \Cref{ass:prior-likelihood-overlap} transfers the resulting bounds to the conditional DPS path targeted by the corrector. For a Gaussian prior with an affine $\ell_0$ the two scores coincide.

\begin{figure}[t]
    \centering
    \includegraphics[width=\linewidth]{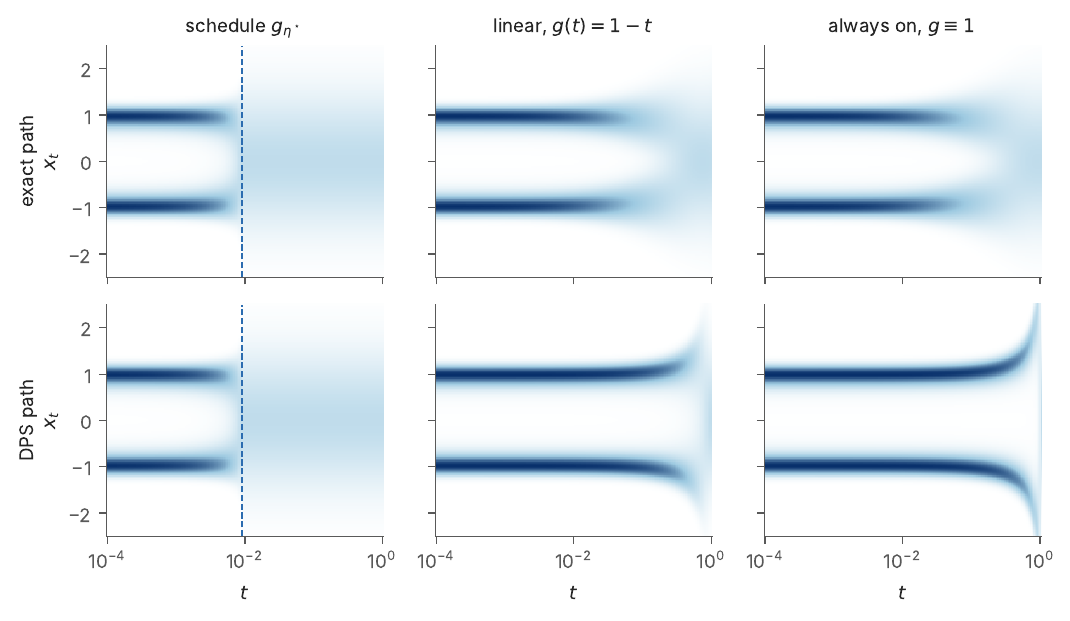}
    \caption{The effect of the schedule. Exact guided path (top) and DPS guided path (bottom) under $g_{\eta^\star}$, under the linear schedule $g(t)=1-t$ and with guidance always on, on the example of \Cref{fig:paths-eta-star}; shading is the density at each level. Under $g_{\eta^\star}$ the two paths coincide with the prior path above $t_{\eta^\star}$ and differ only inside the window, where \Cref{thm:dps-optimal-gap} applies. The linear schedule injects guidance at every level, and the DPS path holds the potential at full sharpness in the shrunk variable while the exact path smooths it away; always on, the mismatch is largest at high noise.}
    \label{fig:path-heatmap}
\end{figure}

The two conclusions cover different parts of the path. The conditional stability bound \eqref{eq:path-bound} holds at every positive noise level: above the window the path is the prior, and inside it the $\sqrt a$ factor bounds the increase over the prior score. The consistency bound \eqref{eq:consistency-bound} applies inside the admitted high-SNR region. Guidance outside the window permits uncontrolled mismatch and can send mass to clean states outside the posterior, as in the dead-zone mass of \Cref{tab:stiff-posterior-dead-zone}. \Cref{fig:path-heatmap} shows the exact and DPS guided paths under $g_{\eta^\star}$, under the linear schedule $g(t)=1-t$ and with guidance always on.

\paragraph{Implication for clipping.}
The conditional score bound also controls the $\pdps_t$-mass of the region where the bounded corrector of \Cref{sec:tuning-stepsize} clips its drift.
Under \Cref{ass:prior-score}, write
\[
    C_{\mathrm{cond}}
    \coloneqq C_{\mathrm{match}}^{1/2}
    \bigl(C_{\mathrm{prior}}+C_{\mathrm{stab}}\bigr),
\]
and, for a clipping threshold $\xi_t>0$, define the clipping probability under the desired target
$\alpha_t^{\mathrm{clip}}\coloneqq\pdps_t(\|\nabla_{x_t}\log\pdps_t\|>\xi_t)$.
Then Markov's inequality and $(r-1)_+\le r^2/4$ give
\begin{equation}\label{eq:clipping-rate-bound}
    \alpha_t^{\mathrm{clip}}
    \le\frac{C_{\mathrm{cond}}^2}{\xi_t^2},
    \qquad
    \E_{\pdps_t}\!\left[\left(\frac{\|\nabla_{x_t}\log\pdps_t\|}{\xi_t}-1\right)_+\right]
    \le\frac{C_{\mathrm{cond}}^2}{4\xi_t^2}.
\end{equation}
The second quantity bounds the distortion of the invariant law of the bounded corrector (\Cref{thm:clipped}). Thus the clipping region has small mass under the desired target, and the distortion is small, when $\xi_t$ is large relative to the conditional root-mean-square score $\|\nabla_{x_t}\log\pdps_t\|_{L^2(\pdps_t)}$.
In particular, $\xi_t\ge C_{\mathrm{cond}}/\sqrt\alpha$ guarantees $\alpha_t^{\mathrm{clip}}\le\alpha$ and $\mathrm{TV}(\tilde\pi_t,\pdps_t)\le\alpha/4$.

%% file: 04_tuning.tex
\section{Tuning Annealed Langevin along the DPS Path}
\label{sec:tuning}

\Cref{sec:correction} fixed the path, the DPS family with the schedule $g_{\eta^\star}$, and the sampler, corrector steps alone. Three choices remain: the corrector update itself, its step, and the levels at which it is run. This section makes them. The corrector is a Langevin step with a clipped drift, which keeps the chain stable where a plain Langevin step is not (\Cref{sec:tuning-stepsize}); its step is set by the curvature of the target (\Cref{sec:calibration}); the levels are placed by equalising the perturbation the chain sees from one level to the next (\Cref{sec:tuning-schedule}); and the algorithm is assembled (\Cref{sec:algorithms}). 

\subsection{A Bounded Langevin Corrector}
\label{sec:tuning-stepsize}

\begin{figure}[t]
    \centering
    \includegraphics[width=\linewidth]{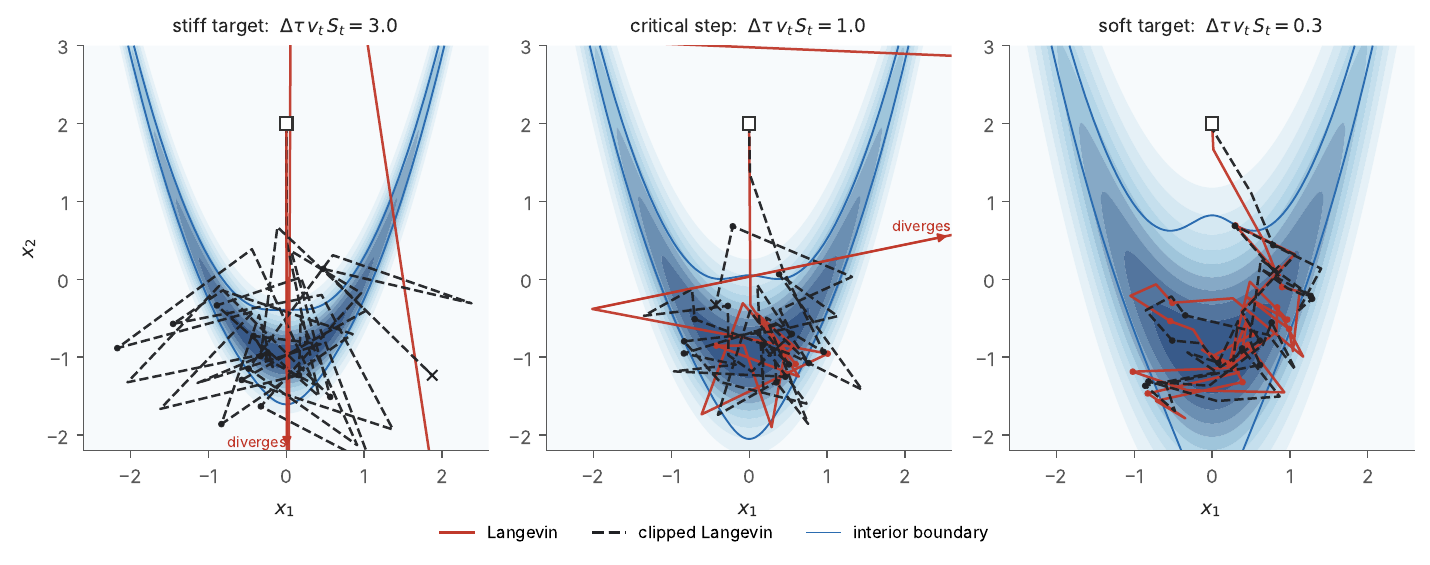}
    \caption{A Langevin chain (red) and a bounded-corrector chain (black, dashed) started from the same point in the tail, same step and same noise, on a banana target $x_2\mid x_1\sim\mathcal N(x_1^2-1,b^2)$ with $b=0.2$, $\sqrt{0.12}$ and $0.6$, so that $\Delta\tau v_t\stiff_t$ is $3$, $1$ and $0.3$ with $\stiff_t$ the stiffness at the mode; the interior, where the two updates coincide, is inside the blue contour. On the stiff target the Langevin chain diverges at once and the bounded-corrector chain reaches the mode but cannot settle in it. At the critical step the Langevin chain is stable at the mode only; the curvature of the ridge exceeds $\stiff_t$ away from it and the chain is thrown out after a few steps, while the bounded-corrector chain survives. On the soft target the two chains walk in from the tail together.}
    \label{fig:clipped-2d}
\end{figure}

At each level the corrector runs a few steps of a Langevin-type update for $\pdps_t$, and the plain Euler step of \eqref{eq:guided-langevin} fails in two ways (\Cref{fig:clipped-2d}). In a locally concave direction, avoiding an Euler overshoot requires the step times the local curvature to be at most one \citep{durmus2017nonasymptotic}. Outside the basins the score grows superlinearly for every polynomial observation map in this paper, so a particle that strays into the tail is launched further out at every step; the unadjusted Langevin chain is transient for such targets \citep{roberts1996exponential}. The remedy for the second failure is to bound the displacement per step, the taming of \citet{hutzenthaler2012strong} and \citet{brosse2019tamed}; for the first it is the step rule of \Cref{sec:calibration}.

\paragraph{The clipped step.}
The corrector is a Langevin step whose drift is capped in length. Fix a Langevin step scale $v_t>0$ and a threshold $\xi_t>0$, both set in \Cref{sec:calibration} and both depending on the level, and take
\begin{equation}\label{eq:clipped-step}
\begin{aligned}
    X_t &\leftarrow X_t + \Delta\tau_t(X_t)\,\nabla_{x_t}\log\pdps_t(X_t) + \sqrt{2\,\Delta\tau_t(X_t)}\,Z,\qquad Z\sim\mathcal N(0,I),\\
    \Delta\tau_t(x_t)&\coloneqq\Delta\tau\,v_t\,\min\Bigl\{1,\ \frac{\xi_t}{\|\nabla_{x_t}\log\pdps_t(x_t)\|}\Bigr\},
\end{aligned}
\end{equation}
with $\Delta\tau$ a base step. On the \emph{interior} $\{\|\nabla_{x_t}\log\pdps_t\|\le\xi_t\}$ the update is the plain Langevin step with step $\Delta\tau v_t$; on the \emph{tail} the drift has the fixed length $\Delta\tau v_t\xi_t$ in the direction of the score and the noise shrinks with it, so a stray particle is pulled back a fixed distance per step. The inverse-square rule of \citet{songICLR2021scorebasedSDE} has the opposite behaviour, a drift that diverges near mode centres and vanishes in the tails, and a fully normalised step never contracts near a mode (\Cref{fig:step-size} in \Cref{sec:app-clipped}).

\paragraph{Target of the bounded corrector.}
The update \eqref{eq:clipped-step} is the Euler scheme of the diffusion
\begin{equation}\label{eq:clipped-sde}
    \rmd X_\tau = \Delta\tau_t(X_\tau)\,\nabla_{x_t}\log\pdps_t(X_\tau)\,\rmd\tau+\sqrt{2\Delta\tau_t(X_\tau)}\,\rmd W_\tau ,
\end{equation}
Langevin dynamics for $\pdps_t$ run at the state-dependent step $\Delta\tau_t$, which does not leave $\pdps_t$ invariant but whose invariant law can be written down. The interior step condition uses the following local regularity.
\begin{assumption}[Interior score smoothness]\label[assumption]{ass:interior-smoothness}
For each level $t$, let
\[
    \mathcal I_t\coloneqq\bigl\{x_t:\|\nabla_{x_t}\log\pdps_t(x_t)\|\le\xi_t\bigr\}
\]
be the uncapped region and suppose
\begin{equation}\label{eq:stiffness}
    \stiff_t \coloneqq \operatorname*{ess\,sup}_{x_t\in\mathcal I_t}
    \bigl\|\nabla_{x_t}^2\log\pdps_t(x_t)\bigr\|_{\mathrm{op}}<\infty.
\end{equation}
Here the essential supremum is with respect to Lebesgue measure.
\end{assumption}
The quantity $\stiff_t$ is the \emph{stiffness} of the target on the interior, the largest curvature of $\log\pdps_t$ where the chain takes uncapped steps, so that a step no larger than $1/\stiff_t$ does not overshoot in locally concave directions.

\begin{theorem}[The bounded corrector]\label{thm:clipped}
Fix $t$ with $v_t>0$ and $0<\xi_t<\infty$, and suppose $\pdps_t$ satisfies the positivity, regularity and Euclidean tail conditions in \Cref{sec:app-clipped}.
\begin{enumerate}
\item[(i)] The bounded-drift diffusion \eqref{eq:clipped-sde} is ergodic with invariant law
\begin{equation}\label{eq:clipped-target}
    \tilde\pi_t\propto\pdps_t\,\rho_t,\qquad \rho_t(x_t)\coloneqq\max\Bigl\{1,\ \frac{\|\nabla_{x_t}\log\pdps_t(x_t)\|}{\xi_t}\Bigr\},
\end{equation}
the target reweighted on the tail, and $\mathrm{TV}(\tilde\pi_t,\pdps_t)\le\E_{\pdps_t}[\rho_t-1]$.
\item[(ii)] For every base step $\Delta\tau>0$ the chain \eqref{eq:clipped-step} is geometrically ergodic without an upper growth condition on the score. Under \Cref{ass:interior-smoothness}, on the interior its kernel is the unadjusted Langevin step for $\pdps_t$ with step $\Delta\tau v_t$, which does not overshoot in locally concave directions when $\Delta\tau v_t\stiff_t\le1$.
\end{enumerate}
\end{theorem}

The precise hypotheses and the Lyapunov proof are in \Cref{sec:app-clipped}. Part (i) says what the bounded-drift diffusion targets: $\pdps_t$ on the interior and $\pdps_t$ upweighted by $\rho_t$ on the tail; the calibration below puts mass at most $\alpha$ on the tail under a Gaussian model, so $\E_{\pdps_t}[\rho_t-1]$ is a $\chi_d$ tail moment under that model, and we do not correct for it. The weights $1/\rho_t$ are known at every sample, so expectations under $\pdps_t$ can instead be recovered by self-normalised importance weighting \citep[Chapter~9]{owen2013montecarlo}. Part (ii) separates stability from accuracy: the clipping makes the chain ergodic for every step, and the step condition makes the interior step a non-overshooting Langevin step. Ergodicity says nothing about the rate, which for a multimodal target is set by the barriers between modes and is what the annealing is for.

\subsection{Choosing the Langevin step}
\label{sec:calibration}

The step on the interior should satisfy $\Delta\tau v_t\le1/\stiff_t$, and $\stiff_t$ changes along the path. Differentiating the DPS score once more (\Cref{sec:app-clipped}), the Hessian of $\log\pdps_t$ is the prior Hessian $\nabla^2\log p_t$ plus a guidance term $g\,\Jdps^\top\nabla^2\ell_0(\xden)\Jdps$ plus a term in $\nabla\ell_0$ and the second derivative of the denoiser. At high noise $\Jdps\to0$ and $\nabla^2\log p_t\approx-\sigma_t^{-2}I$, so the admissible step is of order $\sigma_t^2$, the noise scale. At the clean end the target is the posterior, whose Hessian is $\nabla^2\log p_0+\nabla^2\ell_0$, so a stiff potential forces a small step whatever the path: stability constrains the step, not the guidance.

\paragraph{Calibration.}
We set $v_t$ and $\xi_t$ from a Gaussian model of the target. If $\sigma_0^2$ is an underestimate of the data variance (for several modes, that of the narrowest), the forward process gives $\operatorname{Cov}(X_t)\succeq \sbar_t^2I$ with the \emph{marginal scale} $\sbar_t^2\coloneqq a(t)\sigma_0^2+\sigma_t^2$, and under the model $\pdps_t\approx\mathcal N(\mu_t,\sbar_t^2I)$ the curvature is $\sbar_t^{-2}$ and the score norm at the edge of the ball carrying mass $1-\alpha$ is $\sqrt{\chi^2_{d,1-\alpha}}/\sbar_t$. We take
\begin{equation}\label{eq:calibration}
    v_t\coloneqq \sbar_t^2,
    \qquad
    \xi_t\coloneqq\frac{\sqrt{\chi^2_{d,1-\alpha}}}{\sbar_t} ,
\end{equation}
so that $\Delta\tau$ is a dimensionless fraction of the stable step under the model and the cap is active only on a tail of mass $\alpha$ under it. More generally, \eqref{eq:clipping-rate-bound} shows that the clipping probability under $\pdps_t$ is small when $\xi_t$ is large relative to the conditional root-mean-square score; the sufficient choice $\xi_t\ge C_{\mathrm{cond}}/\sqrt\alpha$ makes that probability at most $\alpha$. With $\sigma_0=0$ the step scale is the pure noise scale $\sigma_t^2$; with $\sigma_0>0$ it interpolates between the data scale at low noise and the noise scale at high noise. The model does not see the potential, which is what sets the stiffness at the clean end (\Cref{fig:clipped-2d} is the case in point: the same scale is fine on the soft target and three times too large on the stiff one), so the base step $\Delta\tau$ is chosen at the clean end against a free estimate of the stiffness. Along a chain at level $t$ the scores at consecutive iterates are already available, and
\begin{equation}\label{eq:stiffness-estimate}
    \widehat{\stiff}_t\coloneqq\max_{n}\frac{\bigl\|\nabla_{x_t}\log\pdps_t(\itr{n+1})-\nabla_{x_t}\log\pdps_t(\itr{n})\bigr\|}{\bigl\|\itr{n+1}-\itr{n}\bigr\|},
\end{equation}
over consecutive interior iterates $\itr{n}$ of the chain, estimates the Lipschitz constant of the score on the region the chain visits; $\Delta\tau$ is reduced until $\Delta\tau v_{t_0}\widehat{\stiff}_{t_0}\le1$. The Langevin time $\tau$ spent per level, that is the number $\lceil\tau/\Delta\tau\rceil$ of corrector steps, is the other user choice; its allocation against the number of levels is studied in \Cref{sec:experiments}.

\subsection{Choosing the annealing levels}
\label{sec:tuning-schedule}

It remains to choose the levels $t_M>\cdots>t_0$. At this point both the DPS path $\pdps_t$ and the Langevin step scale $v_t$, hence the interior step $\Delta\tau v_t$, have been fixed. All geometric quantities below are relative to this fixed $v=(v_t)$. Following \citet{williams2024scoreoptimal}, we choose only the parametrisation of the path: the levels are placed at equal arc-length in the ideal Langevin geometry associated with $v$. The bounded corrector uses this geometry to place its targets and then caps the within-level update as in \eqref{eq:clipped-step}.

Suppose a particle is at equilibrium for $\pdps_t$ and the corrector target is changed to $\pdps_{t'}$, with $t'<t$. Couple a corrector for the old target and one for the new target using the same noise and the receiving-level scale $v_{t'}$. Their initial deterministic velocities differ by $v_{t'}(\nabla_x\log\pdps_{t'}-\nabla_x\log\pdps_t)$, so the squared change in velocity is
\begin{equation}\label{eq:level-increment}
    D(t'\mid t)\coloneqq v_{t'}^2\,\E_{X\sim\pdps_t}
    \bigl\|\nabla_x\log\pdps_{t'}(X)-\nabla_x\log\pdps_t(X)\bigr\|^2 ,
\end{equation}
whenever the displayed score difference is square-integrable under $\pdps_t$. Thus $D(t'\mid t)$ is the squared target-induced change in initial deterministic Langevin velocity, or equivalently the corrective work caused by changing the target. For one synchronously coupled ideal Euler proposal, $\Delta\tau^2D(t'\mid t)$ is exactly the mean-square separation of the two proposals (\Cref{sec:app-levels}). Its local coefficient, obtained after division by $(t'-t)^2$, is the squared acceleration of that velocity in annealing time with the receiving-level scale held fixed. The global factor $\Delta\tau^2$ does not affect the optimal level placement.

The temporal regularity needed for schedule optimisation is stronger than the per-level score bound of \Cref{thm:dps-optimal-gap}. We assume that the proposed path is piecewise differentiable in $t$, allowing the single kink of $g_{\eta^\star}$, that its score difference quotients converge uniformly in $L^2(\pdps_t)$ and admit a common envelope with uniformly finite expectation on each smooth subinterval, and that the cost is locally quadratic across the kink, as made precise in \Cref{sec:app-levels}. We additionally assume that the resulting arc-length density is piecewise continuous, bounded, and bounded away from zero:
\begin{equation}\label{eq:energy-length}
    w(t)\coloneqq v_t\Bigl\{\E_{X\sim\pdps_t}
    \|\partial_t\nabla_x\log\pdps_t(X)\|^2\Bigr\}^{1/2},
    \qquad
    0<\operatorname*{ess\,inf}_{t\in[t_0,t_M]}w(t)
    \le\operatorname*{ess\,sup}_{t\in[t_0,t_M]}w(t)<\infty.
\end{equation}
This condition gives finite energy and finite $v$-weighted arc-length,
\begin{equation}\label{eq:arclength}
    \int_{t_0}^{t_M}w(r)^2\,\rmd r<\infty,
    \qquad
    \Lambda_v(t)\coloneqq\int_t^{t_M}w(r)\,\rmd r<\infty,
\end{equation}
where $\Lambda_v(t)$ is the arc-length from the noisy end. For a grid write $D_j\coloneqq D(t_{j-1}\mid t_j)$ and define its rescaled energy and length by
\begin{equation}\label{eq:discrete-energy-length}
    \En_{v,M}\coloneqq M\sum_{j=1}^{M}D_j,
    \qquad
    \Lambda_{v,M}\coloneqq\sum_{j=1}^{M}\sqrt{D_j} .
\end{equation}
The factor $M$ is the scaling under which the discrete energy has a nonzero continuum limit.

\begin{theorem}[Energy-optimal levels]
\label{thm:optimal-levels}
Under the preceding temporal regularity condition, the energy and length in \eqref{eq:arclength} are finite. For every piecewise continuously differentiable decreasing traversal $\zeta:[0,1]\to[t_0,t_M]$, with $\zeta(0)=t_M$ and $\zeta(1)=t_0$, define
\[
    \En_v(\zeta)\coloneqq\int_0^1w(\zeta(u))^2|\zeta'(u)|^2\,\rmd u .
\]
Then $\En_v(\zeta)\ge\Lambda_v(t_0)^2$, with equality if and only if $w(\zeta(u))|\zeta'(u)|=\Lambda_v(t_0)$ almost everywhere. Equivalently, the unique energy-minimising traversal has constant arc-length speed. For the dense regular refinement $t_j=\zeta(1-j/M)$, as $M\to\infty$,
\[
    \En_{v,M}\longrightarrow \En_v(\zeta),
    \qquad
    \Lambda_{v,M}\longrightarrow\Lambda_v(t_0).
\]
Moreover, for every finite grid with $D_j<\infty$, $\Lambda_{v,M}^2\le \En_{v,M}$, with equality if and only if $D_1=\cdots=D_M$. Consequently, the canonical discretisation of the continuum minimiser is
\begin{equation}\label{eq:optimal-grid}
    \Lambda_v(t_j^\star)=\Bigl(1-\frac{j}{M}\Bigr)\Lambda_v(t_0),\qquad j=0,\dots,M .
\end{equation}
This grid is asymptotically energy-optimal among dense regular refinements of the path.
\end{theorem}

\begin{algorithm}[t]
\caption{\texttt{Corrector DPS}}
\label{alg:corrector-dps}
\begin{algorithmic}[1]
\Require Prior score and samples $\mathcal D_0$, potential $\ell_0$, initial levels $\{t_j\}_{j=0}^{M}$, particles $\Np$, consistency samples $R$, calibrated $(v_t,\xi_t)$, base step $\Delta\tau$, Langevin time $\tau$, tolerance $\eta^\star$
\State $\Nloc\leftarrow\lceil\tau/\Delta\tau\rceil$
\Repeat
    \State $t_{\eta^\star}\leftarrow\texttt{EstimateDenoiserConsistency}(\mathcal D_0,\nabla\log p,\ell_0,\eta^\star,\{t_j\},R)$
    \If{$t_{\eta^\star}=\textsc{RefineGrid}$}
        \State $t_1\leftarrow(t_0+t_1)/2$
    \EndIf
\Until{$t_{\eta^\star}\ne\textsc{RefineGrid}$}
\State Set $\pdps_t\leftarrow\phat_{t,g_{\eta^\star}(t)}$ \Comment{\eqref{eq:proposed-path}}
\Repeat
    \State $\{X_{t_j}^{(k)}\}\leftarrow\texttt{AnnealedLangevinRound}\bigl(\nabla\log\pdps,\{t_j\},(v_t,\xi_t),\Delta\tau,\Nloc,\Np\bigr)$
    \State $\{t_j\}\leftarrow\texttt{OptimiseSchedule}\bigl(\{X_{t_j}^{(k)}\},\nabla\log\pdps,\{t_j\},v_t\bigr)$ \Comment{\Cref{alg:optimise-schedule}}
\Until{the levels converge}
\State \Return clean-end particles $\{X_{t_0}^{(k)}\}_{k=1}^{\Np}$
\end{algorithmic}
\end{algorithm}

\begin{algorithm}[t]
\caption{\texttt{AnnealedLangevinRound}}
\label{alg:langevin-round}
\begin{algorithmic}[1]
\Require Guided score $\nabla\log\pdps_t$, levels $\{t_j\}_{j=0}^{M}$, calibrated $(v_t,\xi_t)$, base step $\Delta\tau$, steps per level $\Nloc$, particles $\Np$
\State Draw $X^{(1)},\dots,X^{(\Np)}\stackrel{\mathrm{iid}}{\sim}\mathcal N(0,I)$
\State $X_{t_M}^{(k)}\leftarrow X^{(k)}$ for $k=1,\dots,\Np$
\For{$j=M-1,\dots,0$}
    \For{$n=1,\dots,\Nloc$}
        \State Update all particles independently by \eqref{eq:clipped-step} at $t=t_j$
    \EndFor
    \State $X_{t_j}^{(k)}\leftarrow X^{(k)}$ for $k=1,\dots,\Np$
\EndFor
\State \Return $\{X_{t_j}^{(k)}\}_{j=0,k=1}^{M,\Np}$
\end{algorithmic}
\end{algorithm}

The proof and the connection to the score-optimal schedule of \citet{williams2024scoreoptimal} are in \Cref{sec:app-levels}. The result is for the fixed pair $(\pdps_t,v_t)$: it optimises the level placement after the path and the Langevin step scale have been chosen. The energy integrates the squared target-induced rate of change $v_t\partial_t\nabla_x\log\pdps_t$ at fixed state and receiving-level scale, the component of annealing acceleration isolated by the coupled correctors, while the number of corrector steps per level controls how long the chain has to mix.

The bounded corrector keeps the exploration used to estimate this geometry controlled. If $X^+$ is one update from $X=x$, then \eqref{eq:clipped-step} gives
\begin{equation}\label{eq:bounded-proposal}
    \E\bigl[\|X^+-X\|^2\mid X=x\bigr]
    \le (\Delta\tau v_t\xi_t)^2+2d\,\Delta\tau v_t.
\end{equation}
Under \eqref{eq:calibration}, $v_t=\sbar_t^2$ and $v_t\xi_t=\sqrt{\chi^2_{d,1-\alpha}}\,\sbar_t$, so the right side is uniformly finite along the compact path. Thus corrector proposals have uniformly bounded drift and conditional second moment. The temporal regularity in \eqref{eq:energy-length} supplies finite path energy, while \eqref{eq:bounded-proposal} supplies stable within-level exploration. The unweighted estimator in \Cref{alg:optimise-schedule} is used when clipping is negligible, and the weights $1/\rho_t$ of \eqref{eq:clipped-target} are available otherwise.

\subsection{The Corrector DPS Sampling Algorithm}
\label{sec:algorithms}

The sampler starts from a prior score, prior samples and a decreasing grid. \Cref{alg:learn} can jointly refine an initial score model and seed grid; a pretrained score may instead be paired with any decreasing grid, but prior samples are still needed for the consistency estimate. \Cref{alg:corrector-dps} alternates one corrector round with equal-arc-length re-placement of the levels. The consistency and level-update routines are in \Cref{sec:app-algorithms}.

On convergence, the method returns the clean-end particles from the last round. The corrector round costs $M\Nloc\Np$ evaluations of the DPS score. The schedule update as written adds $2M\Np$ adjacent-score evaluations, or $M\Np$ if the last corrector score at each level is cached. Each score evaluation requires one network evaluation and one vector-Jacobian product.

%% file: 05_experiments.tex
\section{Experiments}
\label{sec:experiments}

Throughout this section, $\Nloc$ is the number of corrector updates per level in \Cref{alg:langevin-round} and $M$ is the number of annealing transitions. We write configurations as $\Nloc\times M$, for approximately $\Nloc M$ score evaluations; the one-step backward-SDE and probability-flow-ODE baselines are written $1\times M$.

\subsection{Low-dimensional test problems}
\label{sec:exp-low-dim}

\subsubsection{Robustness to the DPS branch-averaging counterexample}
\label{sec:exp-branch-averaging}
We first test whether the proposed sampler avoids the counterexample constructed in \Cref{ex:DPS-failure}, which exposes branch averaging in DPS \citep{chung2023dps}. 
Let $X_0=(X_{0,1},X_{0,2})\sim\mathcal N(0,I_2)$ and observe $Y=X_{0,1}^{2k}+\noiseobs$, where $\noiseobs\sim\mathcal N(0,\sigma_y^2)$. 
For $y=1$, the posterior satisfies $p_0(x_0\mid y)\propto \mathcal N(x_0;0,I_2)\varphi_{\sigma_y}(1-x_{0,1}^{2k})$ and, for small $\sigma_y$, concentrates on two symmetric branches near $x_{0,1}=\pm1$, while $x_{0,2}$ remains prior-like. 
As $k$ increases, the plug-in DPS guidance becomes increasingly flat near the branch average, providing a controlled test of whether our method preserves the two posterior branches rather than collapsing mass between them.

\begin{figure}[t]
    \centering
    \includegraphics[width=1\linewidth]{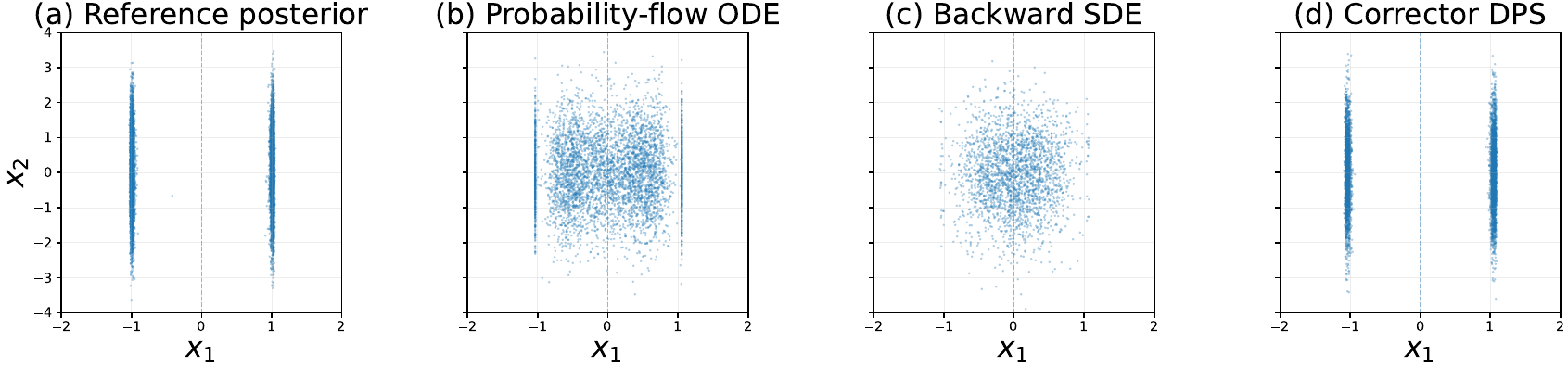}
    \caption{Posterior samples for $k=8$, $y=1$, and $\sigma_y=0.2$. 
    The reference posterior is concentrated on two symmetric branches near $x_{0,1}=\pm1$. 
    The probability-flow ODE and backward SDE place substantial mass between the branches, whereas Corrector DPS preserves the bimodal posterior structure.}
    \label{fig:branch-averaging-samples}
\end{figure}

\begin{table}[t]
\centering
\caption{
Branch-averaging benchmark for the inverse problem
$Y=X_{0,1}^{2k}+\noiseobs$ with observation $y=1$.
All methods use the optimised schedule.
We report the mean and median unnormalised log-posterior score
$\log p_{0,1}$, where higher values are better; the empirical central-collapse
mass $\widehat{\mathbb P}(|X_{0,1}|<0.5)$, which measures spurious averaging
between the two posterior branches; and the sliced Wasserstein-$2$ distance
$\mathrm{SW}_2$ to the target posterior, where lower values are better.
Bold entries indicate the best result for each value of $k$.
}
\label{tab:branch-averaging-results}
\begin{tabular}{llcccc}
\toprule
$k$
& Method
& Mean $\log p_{0,1}$
& Median $\log p_{0,1}$
& Centre mass
& $\mathrm{SW}_2$ \\
\midrule

\multirow{3}{*}{$1$}
& Probability-flow ODE
& $\mathbf{-2.35}$
& $\mathbf{-2.09}$
& $0.02\%$
& $0.06$ \\

& Backward SDE
& $-2.58$
& $-2.29$
& $\mathbf{0.00\%}$
& $0.05$ \\

& \underline{Corrector DPS}
& $-3.06$
& $-2.62$
& $0.02\%$
& $\mathbf{0.04}$ \\

\midrule

\multirow{3}{*}{$4$}
& Probability-flow ODE
& $-7.86$
& $-4.45$
& $33.43\%$
& $0.19$ \\

& Backward SDE
& $-9.28$
& $-13.04$
& $44.11\%$
& $0.24$ \\

& \underline{Corrector DPS}
& $\mathbf{-5.99}$
& $\mathbf{-4.29}$
& $\mathbf{0.02\%}$
& $\mathbf{0.04}$ \\

\midrule

\multirow{3}{*}{$8$}
& Probability-flow ODE
& $-9.23\times 10^{13}$
& $-13.89$
& $44.98\%$
& $6.91\times 10^{6}$ \\

& Backward SDE
& $-3.34\times 10^{18}$
& $-1.00\times 10^{12}$
& $36.04\%$
& $1.82\times 10^{9}$ \\

& \underline{Corrector DPS}
& $\mathbf{-17.97}$
& $\mathbf{-12.22}$
& $\mathbf{0.00\%}$
& $\mathbf{0.05}$ \\

\bottomrule
\end{tabular}
\end{table}

For $k=1$, all methods have negligible centre mass and similar $\mathrm{SW}_2$.
For $k=4$ and $k=8$, the probability-flow ODE and backward SDE increasingly fill the gap between the branches and eventually become numerically unstable, whereas Corrector DPS maintains centre mass at most $0.02\%$ and $\mathrm{SW}_2$ between $0.04$ and $0.05$ (\Cref{fig:branch-averaging-samples,tab:branch-averaging-results}).
The poor-initialisation results in \Cref{tab:branch-averaging-poor-init} show that schedule optimisation recovers an effective schedule from a poor starting point for $k=1$ and $k=4$. At $k=8$ Corrector DPS degrades, but it remains closer to the posterior than either predictor on every metric.

\subsubsection{Sampling of an underdetermined system}
\label{sec:exp-cubic}

We consider a two-dimensional bimodal cubic inverse problem with $x_0=(x_{0,1},x_{0,2})^\top$ and prior $p_0(x_0)=\tfrac12\mathcal{N}(x_0;(-4,-4)^\top,I_2)+\tfrac12\mathcal{N}(x_0;(4,4)^\top,I_2)$. 
The observation model is $y=h(x_0)+\noiseobs$, where $h(x_0)=x_{0,2}-x_{0,1}^3/16$, $\noiseobs\sim\mathcal{N}(0,\sigma_y^2)$, $\sigma_y=0.5$, and $y=0$. Hence $L_0(0\mid x_0)=(2\pi\sigma_y^2)^{-1/2}\exp\!\left[-(x_{0,2}-x_{0,1}^3/16)^2/(2\sigma_y^2)\right]$ and $p_0(x_0\mid y=0)\propto L_0(0\mid x_0)\,p_0(x_0)$. 
This is an underdetermined inverse problem in which the likelihood concentrates mass near the cubic manifold $x_{0,2}=x_{0,1}^3/16$, which passes through the two prior modes $(-4,-4)$ and $(4,4)$.

We learn the prior score with \Cref{alg:learn} and apply \Cref{alg:corrector-dps} with $\sigma_0=0.5$.
Against reference posterior samples, we vary the number of annealing transitions $M$ and local updates $\Nloc$, compare with the backward SDE and probability-flow ODE, and monitor the schedule diagnostics of \Cref{thm:optimal-levels}.

\begin{figure}[t]
    \centering
    \includegraphics[width=1\linewidth]{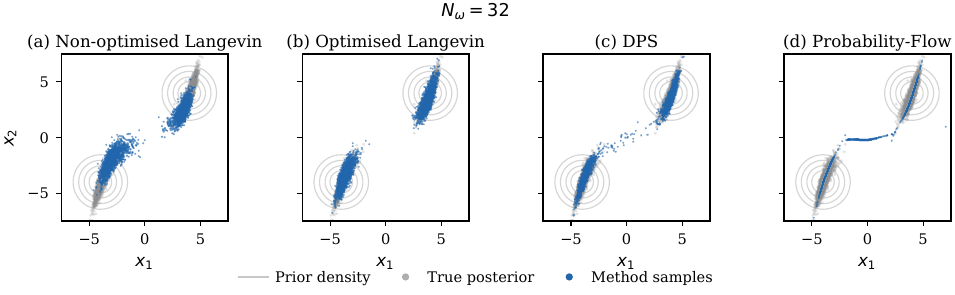}
    \caption{Posterior samples for the bimodal cubic inverse problem with $M=32$: Corrector DPS on (a) the initial and (b) the optimised schedule, (c) the backward SDE and (d) the probability-flow ODE. The panel title writes $M$ as $N_\omega$ and labels the backward SDE as DPS. Grey contours show the prior, grey points reference posterior samples and blue points method samples. For both predictors the \emph{dead zone} between the modes from \Cref{ex:DPS-failure} persists.}
    \label{fig:cubic-samples}
\end{figure}

\begin{table}[t]
\centering
\caption{Sample quality for the bimodal cubic posterior as $M$ varies, with $\Nloc=20$ corrector updates per transition. Higher mean and median log posterior values are better, whereas lower covariance error and sliced Wasserstein distance are better. Rows marked ``init schedule'' use the initial schedule and all other rows the optimised one. Bold indicates the best result in each column.}
\label{tab:bimodal-cubic-quality}
\small
\setlength{\tabcolsep}{5pt}
\begin{tabular}{lrrrrr}
\toprule
Method & $M$ & Mean $\log p_{0,1}$ & Median $\log p_{0,1}$ & Cov. error & $\mathrm{SW}_2$ \\
\midrule
Corrector DPS & 8   & $-5.22$  & $-4.74$ & $13.05$ & $1.013$ \\
Corrector DPS & 32  & $-4.25$  & $-3.86$ & $4.94$  & $0.827$ \\
Corrector DPS & 128 & $-4.17$  & $-3.77$ & ${1.51}$ & ${0.515}$ \\
Corrector DPS & 256 & $-4.26$  & $-3.81$ & $\mathbf{0.675}$ & $\mathbf{0.473}$ \\
\midrule
Corrector DPS (init schedule) & 8   & $-12$  & $-11.7$ & $26.62$ & $2.615 $ \\
Corrector DPS (init schedule) & 256   & $-4.22 $  & $-3.76$ & $0.718$ & $0.970$ \\
Backward SDE (init schedule) & - & $-37.00$ & $-18.60$ & $13.89$ & $1.650$ \\
Probability-flow ODE (init schedule) & - & $-16.00$ & $-15.60$ & $29.61$ & $3.369$ \\
\midrule
Backward SDE & - & $\mathbf{-3.56}$ & $-3.15$ & $3.58$ & $0.910$ \\
Probability-flow ODE & - & $-4.18$ & $\mathbf{-2.85}$ & $6.67$ & $1.531$ \\
\bottomrule
\end{tabular}
\end{table}

With $\Nloc=20$, increasing $M$ from $8$ to $256$ reduces the covariance error from $13.05$ to $0.675$ and $\mathrm{SW}_2$ from $1.013$ to $0.473$, while the pointwise posterior scores largely stabilise beyond $M=32$ (\Cref{tab:bimodal-cubic-quality}).
Although the baselines attain better mean or median log posterior values, Corrector DPS better recovers the posterior geometry, and the initial-schedule results confirm the importance of schedule optimisation.

\begin{figure}[t]
    \centering
    \includegraphics[width=1\linewidth]{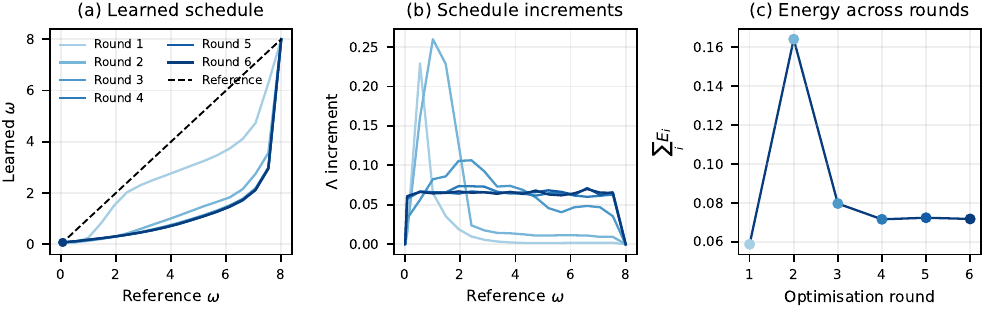}
    \caption{Convergence of the schedule optimisation for $M=256$. Panel (a) shows the learned schedules over successive optimisation rounds against the linear reference schedule, with darker curves corresponding to later rounds. The panels label the annealing coordinate $\omega$. Panel (b) shows the associated arc-length increments $\widehat\Lambda_{v,j}$, which stabilise as the optimisation proceeds. Panel (c) reports the unscaled accumulated cost $\sum_j\widehat D_j=\En_{v,M}/M$ across rounds, exhibiting a sharp initial increase followed by convergence to a lower plateau. Together, these diagnostics indicate that both the learned schedule and the optimisation objective have converged.}
    \label{fig:cubic-schedule-convergence}
\end{figure}

Once the particle estimate stabilises, the total length and accumulated cost plateau as the arc-length increments equalise, consistent with \Cref{thm:optimal-levels}; this convergence is relative to the fixed step-scale rule (\Cref{fig:cubic-schedule-convergence}).

Because the posterior is anisotropic while the local updates are isotropic, we next fix the score-evaluation budget and vary its allocation between local correction and annealing resolution.

\begin{table}[t]
\centering
\caption{Sampling performance as a function of computational allocation. 
A configuration $\Nloc\times M$ uses $\Nloc$ local updates after each of $M$ annealing transitions, giving approximately $\Nloc M$ score evaluations.
Higher mean and median log posterior values are better, whereas lower covariance error and $\mathrm{SW}_2$ are better. 
The excess dead-zone mass $\Delta p_{\mathrm{dead}}$ is reported in percentage points and should be close to zero. 
Bold denotes the best value in each column.}
\label{tab:compute-allocation}
\scriptsize
\setlength{\tabcolsep}{2.4pt}
\begin{tabular}{lrrrrrrrr}
\toprule
Method
& $\Nloc$
& $M$
& Score evals.
& Mean $\log p_{0,1}$
& Median $\log p_{0,1}$
& Cov. error
& $\mathrm{SW}_2$
& $\Delta p_{\mathrm{dead}}$ (\%) \\
\midrule
\multicolumn{9}{l}{\emph{Approximately matched computational budget}} \\
Corrector DPS
& 20 & 256  & 5120
& $-4.26$ & $-3.81$
& $\mathbf{0.675}$
& $0.473$
& $-0.035$ \\
Corrector DPS
& 5  & 1000 & 5000
& $-4.23$ & $-3.79$
& $1.419$
& $0.239$
& $\mathbf{-0.015}$ \\
Corrector DPS
& 1  & 5000 & 5000
& $-4.24$ & $-3.80$
& $1.528$
& $\mathbf{0.164}$
& $0.045$ \\
Backward SDE
& 1  & 5000 & 5000
& $\mathbf{-3.48}$ & $-3.09$
& $2.839$
& $0.996$
& $1.505$ \\
Probability-flow ODE
& 1  & 5000 & 5000
& $-4.13$ & $\mathbf{-2.79}$
& $5.385$
& $1.596$
& $4.605$ \\
\midrule
\multicolumn{9}{l}{\emph{Lower-resolution baselines}} \\
Backward SDE
& 1 & 1000 & 1000
& $\mathbf{-3.48}$ & $-3.09$
& $2.928$
& $1.079$
& $1.325$ \\
Backward SDE
& 1 & 256 & 256
& $-3.56$ & $-3.15$
& $3.585$
& $0.912$
& $1.565$ \\
Probability-flow ODE
& 1 & 1000 & 1000
& $-4.13$ & $\mathbf{-2.79}$
& $5.411$
& $1.593$
& $4.665$ \\
Probability-flow ODE
& 1 & 256 & 256
& $-4.18$ & $-2.85$
& $6.678$
& $1.531$
& $5.645$ \\
\bottomrule
\end{tabular}
\end{table}

At approximately $5{,}000$ score evaluations, shifting Corrector DPS from $20\times256$ to $1\times5000$ reduces $\mathrm{SW}_2$ from $0.473$ to $0.164$, while $20\times256$ gives the lowest covariance error (\Cref{tab:compute-allocation}).
Thus repeated local correction better recovers second-order structure, whereas a finer path better transports global mass; all three allocations reproduce the reference dead-zone mass within $0.045$ percentage points.
By contrast, increasing the baseline resolution from $256$ to $5{,}000$ transitions does not eliminate either the $\mathrm{SW}_2$ error or excess dead-zone mass, showing that their error is structural rather than a time-discretisation effect.
Their favourable pointwise log posterior values are therefore consistent with underdispersion, not accurate recovery of the full posterior.

\paragraph{Increased stiffness.}

We reduce the likelihood variance to narrow the cubic constraint and compare allocations favouring repeated correction with finer backward-SDE and probability-flow-ODE discretisations.

\begin{table}[t]
\centering
\caption{Posterior accuracy and central dead-zone mass for the stiff bimodal cubic inverse problem. The configuration is $\Nloc\times M$. Higher log-posterior values are better, whereas lower dead-zone mass is better. The dead zone is defined by $x_{0,1}\in[-1.8,1.8]$ and contains $0.03\%$ of the reference posterior mass. Bold denotes the best value within each resolution regime.}
\label{tab:stiff-posterior-dead-zone}
\small
\setlength{\tabcolsep}{5pt}
\renewcommand{\arraystretch}{1.08}
\begin{tabular}{llrrrr}
\toprule
&
&
\multicolumn{2}{c}{$\log p_{0,1}$}
&
\multicolumn{2}{c}{Central mass (\%)} \\
\cmidrule(lr){3-4}
\cmidrule(lr){5-6}
Method
& Configuration
& Mean
& Median
& Dead zone
& Excess \\
\midrule
\multicolumn{6}{l}{\emph{Under-resolved setting}} \\

Corrector DPS
& $10\times50$
& $\mathbf{-14.89}$
& $\mathbf{-9.41}$
& $1.26$
& $1.23$ \\

Corrector DPS
& $1\times500$
& $-15.31$
& $-9.78$
& $\mathbf{1.10}$
& $\mathbf{1.07}$ \\

Backward SDE
& $1\times500$
& $-53.62$
& $-29.51$
& $7.38$
& $7.35$ \\

Probability-flow ODE
& $1\times500$
& $-57.96$
& $-102.8$
& $6.40$
& $6.37$ \\

\midrule
\multicolumn{6}{l}{\emph{Resolved setting}} \\

Corrector DPS
& $100\times50$
& $-16.89$
& $-11.38$
& $\mathbf{0.12}$
& $\mathbf{0.09}$ \\

Corrector DPS
& $1\times5000$
& $-17.17$
& $-11.40$
& $0.16$
& $0.13$ \\

Backward SDE
& $1\times5000$
& $\mathbf{-13.34}$
& $\mathbf{-3.25}$
& $7.24$
& $7.21$ \\

Probability-flow ODE
& $1\times5000$
& $-56.23$
& $-102.7$
& $4.68$
& $4.65$ \\

\bottomrule
\end{tabular}
\end{table}

At approximately $500$ evaluations, Corrector DPS remains stable but under-resolved, whereas the backward SDE and probability-flow ODE jump away from the narrow posterior manifold (\Cref{tab:stiff-posterior-dead-zone}).

\begin{figure}[t]
    \centering
    \includegraphics[width=1\linewidth]{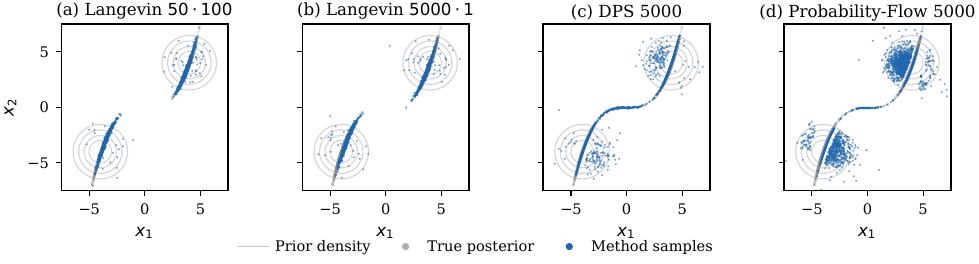}
   \caption{Samples for the stiff bimodal cubic inverse problem in the resolved setting: Corrector DPS with (a) $100\times50$ and (b) $1\times5000$, (c) the backward SDE and (d) the probability-flow ODE with $5{,}000$ steps. Panel titles write configurations as $M\cdot\Nloc$ and label the backward SDE as DPS. Colours are as in \Cref{fig:cubic-samples}. Corrector DPS stays concentrated near the posterior modes, while both predictors produce diffuse off-manifold samples near them.}
\label{fig:stiff-samples-resolved}
\end{figure}

At approximately $5{,}000$ evaluations, the two Corrector DPS allocations reduce dead-zone mass to $0.12\%$ and $0.16\%$, close to the reference value of $0.03\%$, while the backward SDE retains $7.24\%$ and the probability-flow ODE $4.68\%$ (\Cref{fig:stiff-samples-resolved,tab:stiff-posterior-dead-zone}).

The backward-SDE DPS baseline nevertheless attains favourable pointwise log posterior values despite combining concentrated on-manifold samples with the off-manifold outliers in \Cref{fig:stiff-samples-resolved}.
Its dead zone arises from denoiser averaging between modes, while high curvature drives overshoot near them; the tuned corrector instead remains stable when under-resolved and increasingly recovers the posterior geometry as computation grows.

\FloatBarrier
\subsection{EHT inference and black-hole imaging}
\label{sec:exp-eht}

Having established in low dimensions that approximate guided dynamics can create data-consistent but geometrically spurious sample populations, we next consider interferometric imaging of M87* with the Event Horizon Telescope (EHT). Very long baseline interferometry (VLBI) provides sparse Fourier measurements corrupted by atmospheric and instrumental effects, making the reconstruction severely ill posed and sensitive to the imaging prior \citep{eht2019imaging,2020ApJ...898....9B,sun2021deep,resolve,hibi}. Recent methods therefore use learned, simulation-informed priors to represent physically plausible image structure and its uncertainty \citep{feng2023score,wu2024principled,gendirect}.

This setting provides a demanding test of posterior geometry. In the comparison of \citet{wu2024principled}, PnP-DM produces a visually atypical secondary cluster, while DPS produces additional clusters containing severe morphological artefacts and, in some cases, little recognisable black-hole structure. Our low-dimensional experiments show that visual separation and data consistency alone do not establish that such clusters are genuine posterior modes. We therefore ask whether Corrector DPS can represent uncertainty in the EHT reconstruction while maintaining both agreement with the observations and a coherent family of ring-like images.

\subsubsection{EHT observations and closure likelihood}
\label{sec:exp-eht-data}

We analyse the April 2017 EHT observations of M87*, using the April 5, 6, 10 and 11 data at both observing bands, denoted HI and LO. For each date and band, Corrector DPS produces a posterior ensemble conditioned on processed EHT data.

Write $I(\mathbf r)$ for the on-sky image at angular position $\mathbf r$. As an interferometer, the EHT measures corrupted Fourier components of the image.
A perfect interferometer samples interferometric visibilities, which are related to the Fourier transform of the corresponding image \citep{TMS}
\begin{equation}
    \tilde{I}(\mathbf u) = \int I(\mathbf r)\,e^{2\pi i\,\mathbf u\cdot\mathbf r}\,\dd\mathbf r.
\end{equation}
The baseline between sites $a$ and $b$ measures the component $\tilde I_{ab}=\tilde I(\mathbf u_{ab})$, where $\mathbf u_{ab}$ is the projected separation of the sites in units of the observed wavelength $\sim 1.3\,\rm{mm}$. In practice, the observed complex visibility is corrupted by baseline-dependent thermal noise $n_{ab}$ and station-based complex gains $G_a$:
\begin{equation}
    \obs{V}_{ab} = G_{a}\tilde{I}_{ab}(x)G_{b}^* + n_{ab},
\end{equation}
where $n_{ab}$ is drawn from a complex Gaussian with real and imaginary standard deviation $\sigma_{ab}$, and $x$ is the pixelised image, the clean state of \Cref{sec:background}.
We parametrise each gain as
\begin{equation}\label{eq:gain}
    G_a = \exp(\gamma_a + i \theta_a),
\end{equation}
where $\gamma_a$ and $\theta_a$ are the log gain amplitude and gain phase. Because these gains are typically unknown at high observing frequencies, we use the gain-invariant closure phases and log-closure amplitudes. The closure phase on three sites is the argument of their visibility bispectrum,
\begin{equation}
    \obs{\psi}_{abc} = \arg \obs{V}_{ab}\obs{V}_{bc}\obs{V}_{ca}.
\end{equation}
The station-specific gains cancel in $\obs{\psi}_{abc}$, leaving the gain-invariant phase information. Four sites similarly define the log-closure amplitude
\begin{equation}
    \obs{\mathcal{A}}_{abcd} = \log\frac{|\obs{V}_{ab}||\obs{V}_{cd}|}{|\obs{V}_{ac}||\obs{V}_{bd}|}.
\end{equation}
We index a minimal set of $N_\psi$ closure phases and $N_{\mathcal A}$ log-closure amplitudes by $i$, and write $\psi_i(x)$ and $\mathcal A_i(x)$ for the same quantities computed from the model visibilities $\tilde I_{ab}(x)$.

For measurements with visibility signal-to-noise ratio $|\obs{V}_{ab}|/\sigma_{ab}\gtrsim 3$, the closure phase and log-closure amplitude likelihood is approximately a correlated Gaussian. Up to an additive constant, the closure-phase potential is
\begin{equation}
    \ell_\psi(x) =
            -\frac{1}{2}\Delta c(x)^\dagger\,\Sigma_{\psi}^{-1}\Delta c(x),
    \qquad
    \Delta c_i(x) = e^{i\obs{\psi}_i} - e^{i\psi_i(x)}.
\end{equation}
Because the covariance is computed from the observed visibilities and held fixed during inference, its normalisation is constant in $x$ and can be omitted. Similarly, for the log-closure amplitudes,
\begin{equation}
    \ell_{\mathcal A}(x) =
            -\frac{1}{2}\Delta\mathcal{A}(x)^\top\Sigma_{\mathcal{A}}^{-1}\Delta\mathcal{A}(x),
    \qquad
    \Delta\mathcal{A}_i(x) = \obs{\mathcal{A}}_i - \mathcal{A}_i(x).
\end{equation}

To construct the closure quantities, we follow \citet{closurestats}. Let $\Qd_{\mathcal{A}}$ and $\Qd_{\psi}$ denote the linear maps from log amplitudes and phases to log-closure amplitudes and closure phases, chosen to have full row rank. At high signal-to-noise, the visibility phases and log amplitudes have the fixed diagonal covariance
\begin{equation}
    \Sigma_{\mathrm{vis}}\coloneqq\operatorname{diag}\!\left(\frac{\sigma_{ab}^2}{|\obs{V}_{ab}|^2}\right),
\end{equation}
so the closure covariance matrices are $\Sigma_{\mathcal A}=\Qd_{\mathcal A}\Sigma_{\mathrm{vis}}\Qd_{\mathcal A}^\top$ and $\Sigma_\psi=\Qd_\psi\Sigma_{\mathrm{vis}}\Qd_\psi^\top$.
The potential used by Corrector DPS is the total closure log-likelihood
\begin{equation}\label{eq:closure_post}
    \ell_0(x) = \ell_\psi(x)+\ell_{\mathcal A}(x).
\end{equation}
Fitting these closure products is approximately equivalent to marginalising over the unknown instrumental gains under flat priors on their amplitudes and phases \citep{closurestats}. Equation~\eqref{eq:closure_post} therefore provides the potential without requiring the gains to be inferred explicitly.

\subsubsection{Computational configuration}
\label{sec:exp-eht-computation}

We reconstruct each date--band data set on a $128\times128$ field with $1.5625\,\mu\mathrm{as}$ pixels, corresponding to a $200\,\mu\mathrm{as}$ field of view. The observations are scan-averaged, augmented with $1\%$ fractional noise and restricted to baselines longer than $0.1\,\mathrm{G}\lambda$ before constructing minimal closure phases and log-closure amplitudes with their full covariance matrices. A pretrained DDPM supplies the simulation-informed prior score. Its signed image coordinate $x$ is mapped to the positive image $I=\max(x+1,10^{-15})$ before evaluating the interferometric likelihood.

Each production run uses $5{,}000$ annealing levels and propagates 200 particles through three schedule-learning rounds, with round seeds $4$, $5$ and $6$. At every level we apply three bounded Euler--Maruyama corrector steps. In the implementation coordinate $s$, in which $\sqrt{a}=1-s$ (\Cref{sec:app-eht-computation}), likelihood guidance follows
\begin{equation}\label{eq:eht-guidance-schedule}
    g(s)=\max\{0,\,1-s/\scut\},\qquad \scut=0.4,
\end{equation}
so it is active for $s<\scut$ and increases linearly towards the clean endpoint. Since $1-s/\scut\le1-s=\sqrt a$, this schedule has the form $g=\sqrt a\,q$ with $0\le q\le1$ required by \Cref{thm:conditioned-score-stability}, and it differs from \eqref{eq:proposed-path} only in the shape of the taper. The cutoff $\scut$ was fixed from pilot runs rather than estimated with \Cref{alg:estimate-consistency}. All eight runs are initialised from the converged April~5 HI pilot schedule; after optimisation, approximately $80$--$86\%$ of the levels remain below the guidance cutoff. The reported ensembles are the 200 particles from the final round. Code provenance, preprocessing, likelihood whitening, bounded step rule, pilot evolution and per-run schedule diagnostics are recorded in \Cref{sec:app-eht-computation}.

\subsubsection{Data consistency on M87*}

We first assess whether the posterior samples reproduce the measured closure quantities. Following the EHT, we define the total $\chi^2$ as
\begin{equation}
    \chi^2 = \frac{1}{N_T}\sum_{i=1}^{N_\psi}\frac{\bigl(\obs{\psi}_{i} - \psi_i(x)\bigr)^2}{\Sigma_{\psi,ii}} +
             \frac{1}{N_T}\sum_{i=1}^{N_{\mathcal A}}\frac{\bigl(\obs{\mathcal{A}}_i - \mathcal{A}_i(x) \bigr)^2}{\Sigma_{\mathcal{A},ii}},
\end{equation}
where $N_T=N_\psi+N_{\mathcal A}$ is the total number of closure phases and log-closure amplitudes. We ignore the off-diagonal elements of the covariance matrices to better compare the values reported in \citet{eht2019shadowmass}. For a well-fit model, we expect this value to be near unity.

\Cref{tab:eht-hilo} reports the median fit statistic and its median absolute deviation over the Corrector DPS samples for each date and observing band.

\begin{table}[t]
\centering
\caption{\m87 fit statistics by observing day and band. Corrector DPS values are the median (median absolute deviation) over posterior samples; EHT values are the joint closure-phase and log-closure-amplitude reduced $\chi^2$ of the maximum-likelihood geometric-model fit.}
\label{tab:eht-hilo}
\resizebox{\textwidth}{!}{%
\begin{tabular}{lcccccccc}
\toprule
Method and statistic & Apr.\ 5 HI & Apr.\ 5 LO & Apr.\ 6 HI & Apr.\ 6 LO & Apr.\ 10 HI & Apr.\ 10 LO & Apr.\ 11 HI & Apr.\ 11 LO \\
\midrule
Corrector DPS, $\chi^2$ fit & $0.94 (0.05)$ & $0.90 (0.06)$ & $1.03 (0.03)$ & $0.98 (0.03)$ & $0.70 (0.06)$ & $1.05 (0.08)$ & $0.97 (0.04)$ & $0.80 (0.04)$ \\
EHT \texttt{xs-ring}, joint reduced $\chi^2$ & $1.02$ & $1.10$ & $1.06$ & $1.29$ & $0.82$ & $1.28$ & $1.02$ & $0.89$ \\
\bottomrule
\end{tabular}%
}
\end{table}

Across the eight data sets, the median Corrector DPS fit statistic ranges from $0.70$ to $1.05$, with a mean of $0.92$. The closest published comparison is the closure-only \texttt{xs-ring} analysis in Table~2 of \citet{eht2019shadowmass}, which reports joint closure-phase and log-closure-amplitude reduced $\chi^2$ values between $0.82$ and $1.29$, with a mean of $1.06$, for the same date--band combinations.

Both sets of values lie in the near-unity regime, placing the Corrector DPS fits on the same numerical scale as the published EHT fits. Although the Corrector DPS values are lower for all eight data sets, this is not a direct ranking of the reconstruction methods: the EHT values in \citet{eht2019shadowmass} are evaluated at the maximum-likelihood fit of a geometric model where $N_T$ is replaced by $N_T - N_p$, where $N_p$ is the number of parameters of the geometric model. We compute our $\chi^2$ values as the posterior median and ignore the model's degrees of freedom, following \citet{eht2019imaging}.

\subsubsection{Posterior means across observations}
\label{sec:exp-eht-means}

\begin{figure}[t]
    \centering
    \includegraphics[width=\linewidth,trim=0 0 0 30,clip]{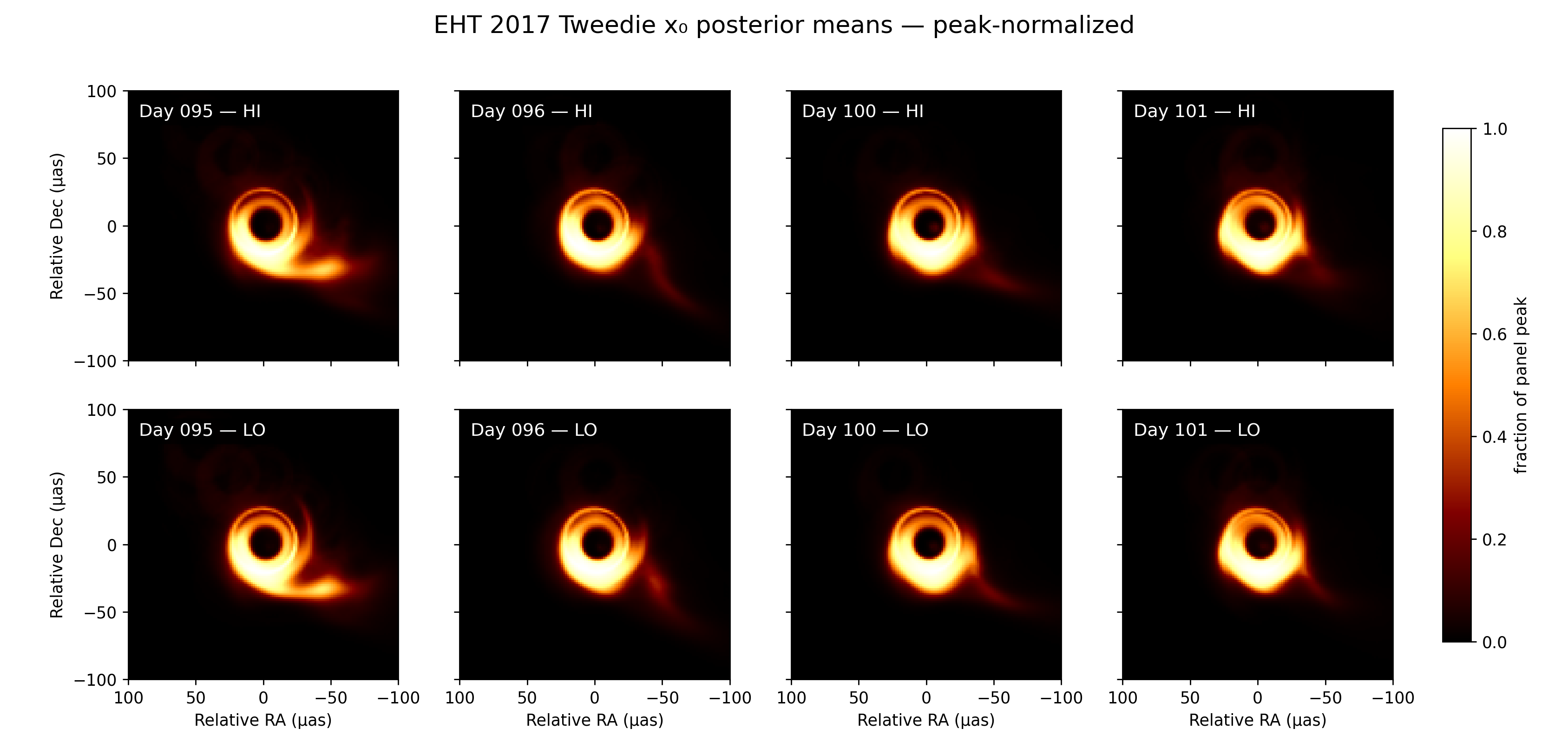}
    \caption{Peak-normalised Corrector DPS posterior means for the eight M87* date--band data sets, each computed from 200 final-round samples. All eight means show the expected ring, lower brightness asymmetry and one-sided extension.}
    \label{fig:m87-means}
\end{figure}

Near-unity fit statistics do not by themselves describe the morphology of the reconstruction. \Cref{fig:m87-means} shows the posterior mean for each date--band combination, with each panel averaging 200 final-round Corrector DPS samples. Across all eight data sets, the means retain a common ring with a bright lower crescent and a one-sided extension, similar to the results found in \citet{eht2019imaging, resolve, hibi}. This consistency across observing days and bands establishes the expected large-scale morphology, but averaging can conceal less frequent alternatives within the posterior ensembles.

\subsubsection{An unexpected data-consistent image mode}

\begin{figure}[p]
    \centering
    \begin{minipage}[t]{0.40\linewidth}
        \centering
        \includegraphics[width=\linewidth,trim=30 220 963 174,clip]{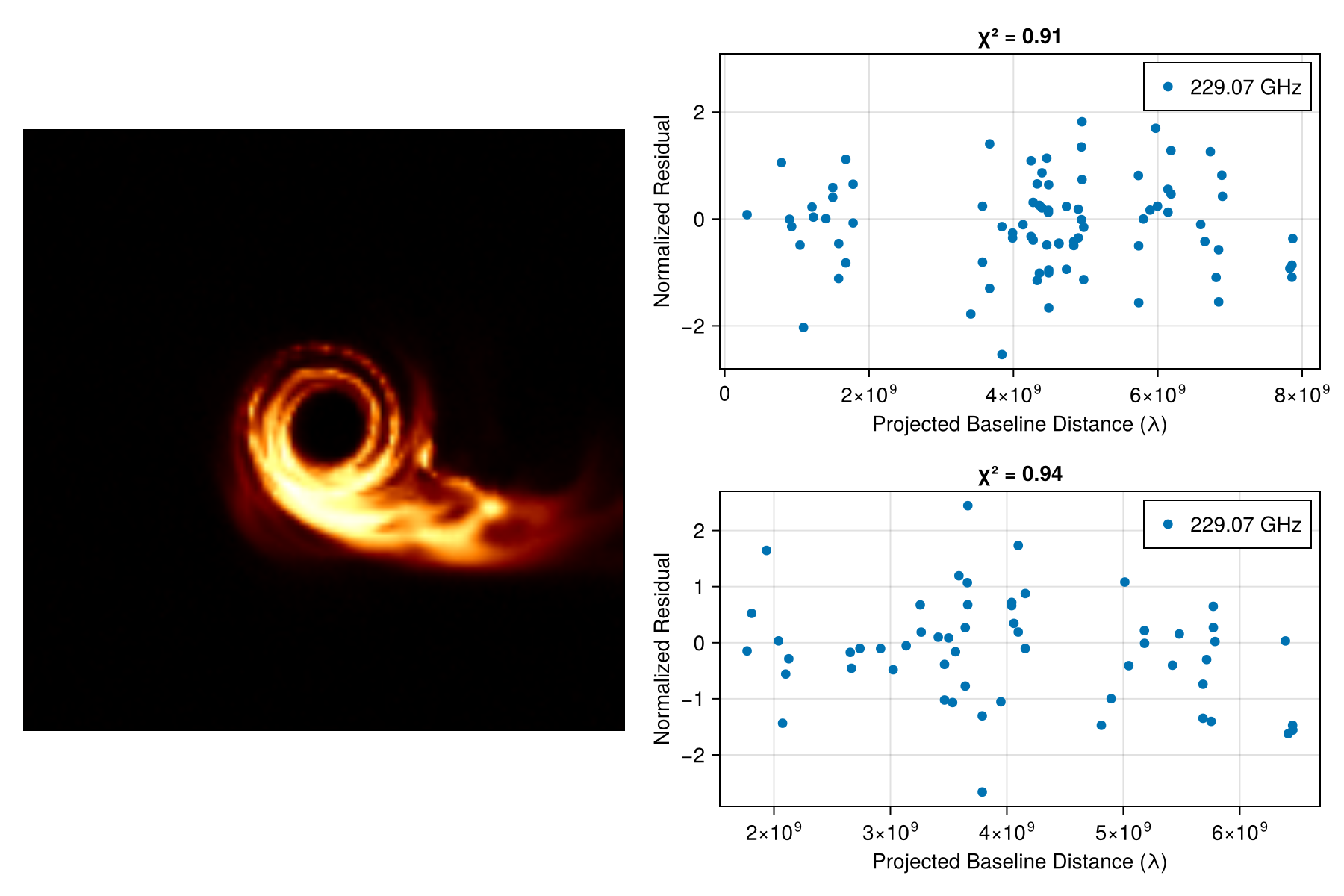}

        \small (a) Expected reconstruction
    \end{minipage}
    \hspace{0.06\linewidth}
    \begin{minipage}[t]{0.40\linewidth}
        \centering
        \includegraphics[width=\linewidth,trim=30 220 963 174,clip]{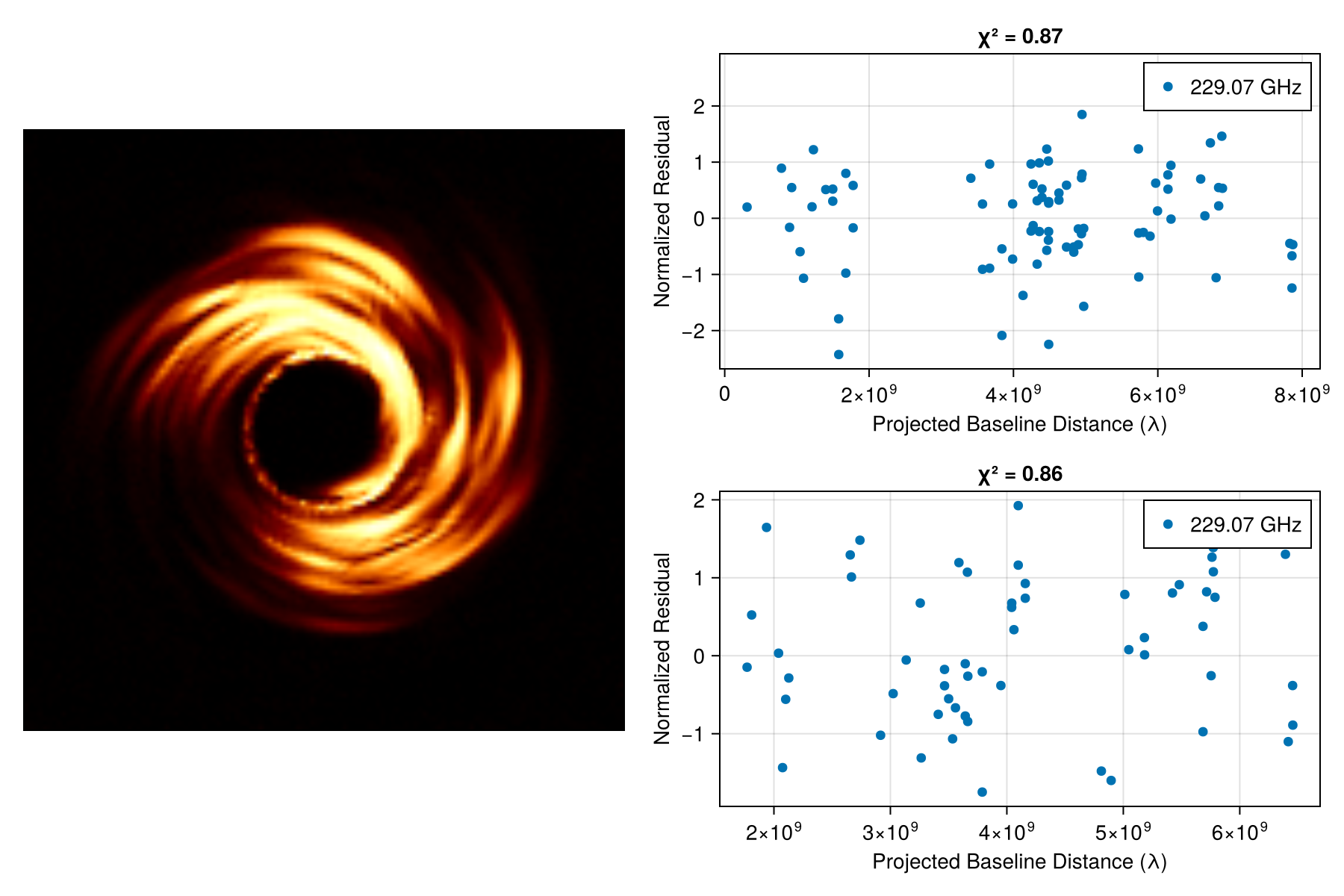}

        \small (b) Unexpected annular reconstruction
    \end{minipage}

    \vspace{0.5em}
    \begin{minipage}[t]{0.48\linewidth}
        \centering
        \includegraphics[width=\linewidth,trim=850 600 15 20,clip]{img/m87_expected_mode_fit.png}

        \small (c) Expected closure phases, $\chi^2=0.91$
    \end{minipage}
    \hfill
    \begin{minipage}[t]{0.48\linewidth}
        \centering
        \includegraphics[width=\linewidth,trim=850 600 15 20,clip]{img/m87_unexpected_mode_fit.png}

        \small (d) Unexpected closure phases, $\chi^2=0.87$
    \end{minipage}

    \vspace{0.5em}
    \begin{minipage}[t]{0.48\linewidth}
        \centering
        \includegraphics[width=\linewidth,trim=850 15 15 600,clip]{img/m87_expected_mode_fit.png}

        \small (e) Expected log-closure amplitudes, $\chi^2=0.94$
    \end{minipage}
    \hfill
    \begin{minipage}[t]{0.48\linewidth}
        \centering
        \includegraphics[width=\linewidth,trim=850 15 15 600,clip]{img/m87_unexpected_mode_fit.png}

        \small (f) Unexpected log-closure amplitudes, $\chi^2=0.86$
    \end{minipage}
    \caption{Expected and unexpected data-consistent Corrector DPS reconstructions of M87* with their associated normalised-residual diagnostics. The expected reconstruction has reported $\chi^2$ values of $0.91$ and $0.94$, whereas the unexpected multiply structured annular reconstruction retains comparable values of $0.87$ and $0.86$. In both cases, the residuals remain predominantly order one across projected baseline length. The comparable fit quality reveals an observational degeneracy between the two morphologies.}
    \label{fig:m87-unexpected-mode}
\end{figure}

\Cref{fig:m87-unexpected-mode} contrasts an expected reconstruction, in which the bright crescent extends into a pronounced one-sided feature, with an unexpected sample whose emission forms a broad, multiply structured annulus. Despite this qualitative difference, the two reconstructions attain comparable fits to the closure data. The two reported $\chi^2$ values are $0.91$ and $0.94$ for the expected reconstruction, and $0.87$ and $0.86$ for the unexpected reconstruction. Their normalised residuals are also of comparable scale and remain predominantly order one across projected baseline length. The closure data on April 5 therefore do not uniquely select the expected morphology and do not exclude the annular alternative. 

\begin{figure}[t]
    \centering
    \begin{minipage}[t]{0.42\linewidth}
        \centering
        \includegraphics[width=\linewidth]{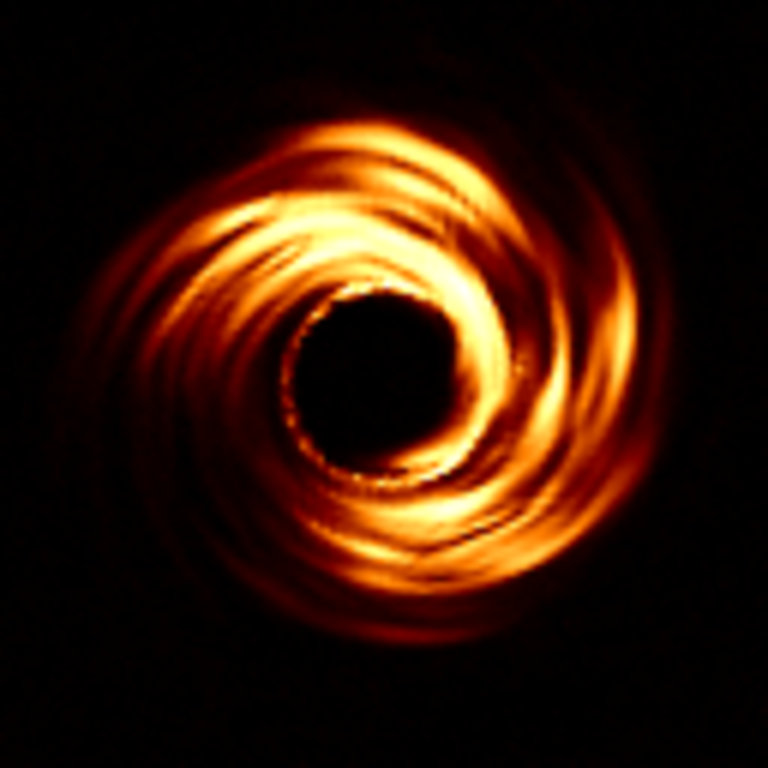}

        \small (a) April~5 HI sample~\#154, $\chi^2=(0.87,0.86)$
    \end{minipage}
    \hspace{0.06\linewidth}
    \begin{minipage}[t]{0.42\linewidth}
        \centering
        \includegraphics[width=\linewidth]{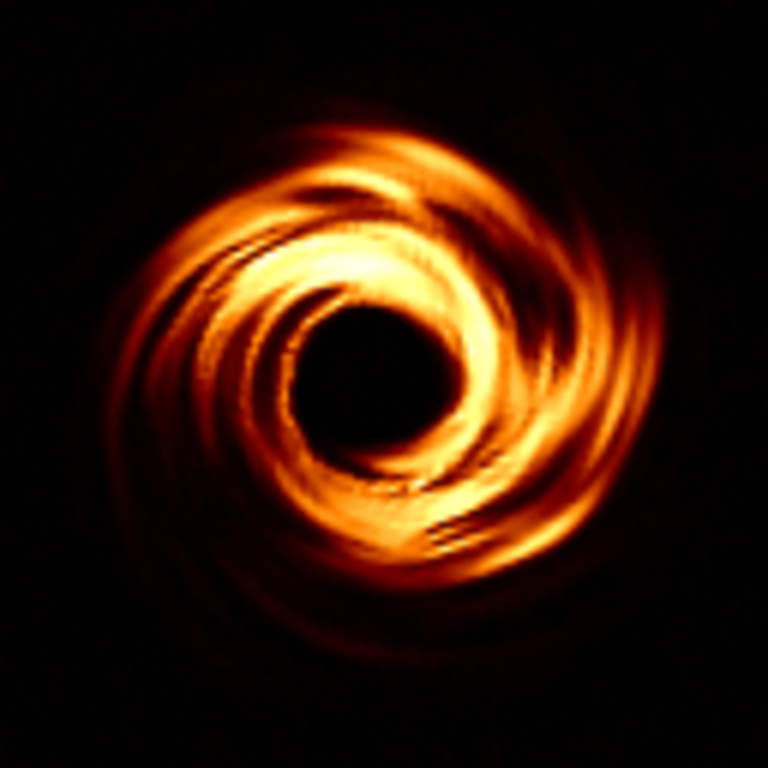}

        \small (b) April~5 HI sample~\#39, $\chi^2=(0.95,0.63)$
    \end{minipage}
    \caption{Two April~5 HI Corrector DPS samples exhibiting the unexpected annular morphology. Panel (a) is the sample of \Cref{fig:m87-unexpected-mode}(b). The reported pairs are the closure-phase and log-closure-amplitude $\chi^2$ values. Both samples remain consistent with the closure data despite their qualitative departure from the posterior mean.}
    \label{fig:m87-annular-recurrence}
\end{figure}

The annular morphology is not isolated. The unexpected reconstruction in \Cref{fig:m87-unexpected-mode} is April~5 HI sample~\#154, and \Cref{fig:m87-annular-recurrence} shows it beside a second April~5 HI sample, \#39, with the same broad, multiply structured appearance. Samples~\#154 and~\#39 have closure-phase and log-closure-amplitude $\chi^2$ values $(0.87,0.86)$ and $(0.95,0.63)$, respectively. Both retain near-unity closure-phase fits; the lower log-closure-amplitude value for sample~\#39 corresponds to smaller normalised residual energy rather than a large-misfit rejection. Across the 1,600 final-round samples, closely matching reconstructions recur three times in the April 5 ensembles, twice in HI and once in LO. Their appearance under separate conditioning on both observing bands supports treating the morphology as a candidate posterior mode rather than a plotting artifact, although its absence from the other dates limits the strength of that conclusion. This new candidate likely arises from the April 5 data itself, since a similar morphology does not appear in the April 6, 10, or 11 posterior samples.

This is the practical value of posterior sampling rather than reporting only a point reconstruction or posterior mean: the stable means in \Cref{fig:m87-means} average away a qualitatively different explanation of the same sparse interferometric data. We interpret the multiply structured annular reconstruction as a data-consistent candidate posterior mode, not as evidence that the morphology is necessarily astrophysical. Establishing the latter would require demonstrating its robustness across observing days, prior choices and calibration assumptions. The central result of the M87* experiment is therefore not merely that Corrector DPS recovers the expected morphology, but that it exposes a recurrent, well-fitting alternative that a single reconstruction or posterior mean would conceal.

%% file: appendix.tex
\section{Proofs}
\label{sec:app-proofs}

Throughout this appendix $(X_0,X_t)\sim p_0\otimes\fwdh{K}_{t\mid0}$ denotes the prior coupling, so that $X_t=\sqrt{a(t)}\,X_0+\sigma_t\varepsilon$ with $\varepsilon\sim\mathcal N(0,I)$ independent of $X_0$, and $\hat X_{0\mid t}\coloneqq\xden(X_t)=\E[X_0\mid X_t]$. For a function $f$ of the clean state we write
\begin{equation}\label{eq:cond-notation}
    \E_{x_t}[f(X_0)]\coloneqq\E\bigl[f(X_0)\,\big|\,X_t=x_t\bigr],
    \qquad
    \mathrm{Cov}_{x_t}\bigl(X_0,f(X_0)\bigr)\coloneqq\E_{x_t}\bigl[(X_0-\xden(x_t))\,f(X_0)\bigr].
\end{equation}
Throughout, $\|\cdot\|$ is the Euclidean norm, $\|\cdot\|_{\mathrm{op}}$ the operator norm, and $\|Z\|_m=(\E\|Z\|^m)^{1/m}$ the moment norm of \Cref{ass:likelihood}.

\subsection{Predictor transport}

We prove \Cref{prop:predictor-transport}.
\begin{proof}
Because $a(1)=0$, the differential identities below are understood on $[t_0,1)$; statements at $t=1$ follow by continuity.
We identify the predictor equation with the forward noising equation, invoke uniqueness, and then verify that the reverse dynamics obey the same condition.

Multiplying the predictor field $u_t^\pi$ of \eqref{eq:guided-pf-ode} by its density gives
\begin{align}
    \pi_t(x_t)u_t^\pi(x_t)
    &=\frac{\dot a(t)}{2a(t)}\bigl(x_t\pi_t(x_t)+\pi_t(x_t)\nabla_{x_t}\log\pi_t(x_t)\bigr)\notag\\
    &=\frac{\dot a(t)}{2a(t)}\bigl(x_t\pi_t(x_t)+\nabla_{x_t}\pi_t(x_t)\bigr).
\end{align}
Hence its continuity-equation residual is
\begin{equation}\label{eq:continuity-fp}
    \partial_t\pi_t+\nabla_{x_t}\!\cdot(\pi_tu_t^\pi)
    =\partial_t\pi_t+\frac{\dot a(t)}{2a(t)}
    \Bigl(\nabla_{x_t}\!\cdot(x_t\pi_t)+\Delta_{x_t}\pi_t\Bigr).
\end{equation}
The forward noising SDE \eqref{eq:forward} has Fokker--Planck equation
\begin{equation}
    \partial_t\mu_t
    =-\frac{\dot a(t)}{2a(t)}
    \Bigl(\nabla_{x_t}\!\cdot(x_t\mu_t)+\Delta_{x_t}\mu_t\Bigr).
\end{equation}
Thus \eqref{eq:continuity-fp} vanishes if and only if $\pi_t$ solves the forward noising Fokker--Planck equation.

Fix $T<1$. On $[t_0,T]$, the noising drift is linear in $x_t$, the diffusion coefficient is constant in $x_t$, and both are smooth in $t$. The Fokker--Planck Cauchy problem therefore has a unique solution among probability densities with finite second moments \citep[Chapter~9]{bogachev2015fokker}, namely the law of the noising SDE,
\[
    \pi_{t_0}\fwdh{K}_{t\mid t_0}.
\]
Consequently, the continuity equation holds on $[t_0,T]$ if and only if $\pi_t=\pi_{t_0}\fwdh{K}_{t\mid t_0}$ there. Since $T<1$ is arbitrary, this equivalence holds on $[t_0,1)$, and continuity in $t$ extends the identity to $t=1$.

In the increasing variable $r\coloneqq1-t$, the reverse SDE with score $\nabla\log\pi_t$ has Fokker--Planck equation
\begin{equation}
    \partial_r\mu_r
    =\nabla_{x_t}\!\cdot\left(
        \frac{\dot a(t)}{2a(t)}x_t\mu_r
        +
        \frac{\dot a(t)}{a(t)}\mu_r\nabla_{x_t}\log\pi_t
    \right)
    -\frac{\dot a(t)}{2a(t)}\Delta_{x_t}\mu_r,
    \qquad t=1-r.
\end{equation}
Substituting $\mu_r=\pi_t$, using $\partial_r=-\partial_t$ and $\pi_t\nabla\log\pi_t=\nabla\pi_t$, reduces this equation to
\begin{equation}
    -\partial_t\pi_t
    =\frac{\dot a(t)}{2a(t)}
    \Bigl(\nabla_{x_t}\!\cdot(x_t\pi_t)+\Delta_{x_t}\pi_t\Bigr),
\end{equation}
which is precisely \eqref{eq:continuity-fp} set to zero. Thus $\pi_t$ solves the reverse Fokker--Planck equation if and only if the predictor transports the family. Whenever the reverse Fokker--Planck Cauchy problem is well posed and unique, this solution is the marginal law of the reverse SDE, which proves the qualified reverse-SDE statement.
\end{proof}

\subsection{Denoiser consistency at low noise}

We prove \Cref{prop:consistency}.
\begin{proof}
We first control the denoising error in the Gaussian channel, then transfer those bounds to the first- and zeroth-order consistency errors.

For $0<t<1$, define
\begin{equation}
    R_t\coloneqq X_0-\frac{X_t}{\sqrt{a(t)}}
    =-\frac{\sigma_t}{\sqrt{a(t)}}\varepsilon.
\end{equation}
Since $X_t/\sqrt{a(t)}$ is measurable with respect to $X_t$,
\begin{equation}\label{eq:denoiser-error-decomposition}
    X_0-\hat X_{0\mid t}=R_t-\E[R_t\mid X_t].
\end{equation}
Conditional expectation is a contraction in $L^m$, so for every $m\ge1$,
\begin{equation}\label{eq:denoiser-moments}
    \delta_m(t)\coloneqq\bigl\|\Delta\hat X_{0\mid t}\bigr\|_m
    \le2\|R_t\|_m
    =2\|\varepsilon\|_m\,\mathrm{SNR}(t)^{-1/2}
    \eqqcolon C_m\,\mathrm{SNR}(t)^{-1/2}.
\end{equation}
For $m=2$, orthogonality of conditional expectation gives the sharper estimate
\begin{equation}
    \delta_2(t)^2
    =\E\bigl\|R_t-\E[R_t\mid X_t]\bigr\|^2
    \le\E\|R_t\|^2
    =d\,\mathrm{SNR}(t)^{-1}.
\end{equation}
Applying the contraction directly to $X_0-\E[X_0\mid X_t]$ also yields, whenever $\|X_0\|_m<\infty$,
\begin{equation}\label{eq:denoiser-moments-uniform}
    \delta_m(t)\le2\|X_0\|_m.
\end{equation}

By the $L_\ell$-Lipschitz property of $\nabla\ell_0$ and the second-moment estimate,
\begin{equation}\label{eq:eta-grad-bound}
    \eta_1(t)
    \le\frac{L_\ell}{\Cl}\,\delta_2(t)
    \le\frac{L_\ell\sqrt d}{\Cl}\,\mathrm{SNR}(t)^{-1/2}
    \eqqcolon C_{\eta_1}\,\mathrm{SNR}(t)^{-1/2}.
\end{equation}

Write $\Delta\hat X\coloneqq\hat X_{0\mid t}-X_0$. Taylor's theorem and the $L_\ell$-Lipschitz property of $\nabla\ell_0$ give
\begin{equation}
    \bigl|\ell_0(\hat X_{0\mid t})-\ell_0(X_0)\bigr|
    \le\|\nabla\ell_0(X_0)\|\,\|\Delta\hat X\|
    +\frac{L_\ell}{2}\|\Delta\hat X\|^2.
\end{equation}
Taking second-moment norms and applying Cauchy--Schwarz gives
\begin{equation}\label{eq:eta-val-bound}
    \eta_0(t)
    \le\|\nabla\ell_0(X_0)\|_4\,\delta_4(t)
    +\frac{L_\ell}{2}\delta_4(t)^2.
\end{equation}
Set $G_4\coloneqq\|\nabla\ell_0(X_0)\|_4$, which is finite under \Cref{ass:likelihood}. Combining \eqref{eq:denoiser-moments} and \eqref{eq:denoiser-moments-uniform} yields
\begin{align}
    \eta_0(t)&\le C_{\eta_0}\,\mathrm{SNR}(t)^{-1/2},
    &C_{\eta_0}&\coloneqq C_4\bigl(G_4+L_\ell\|X_0\|_4\bigr),\\
    \eta_0(t)&\le\overline C_{\eta_0},
    &\overline C_{\eta_0}&\coloneqq2G_4\|X_0\|_4
    +2L_\ell\|X_0\|_4^2.
\end{align}
The uniform estimate above and \eqref{eq:eta-grad-bound} now give
\begin{equation}
    \eta(t)=\eta_1(t)\bigl(1+\eta_0(t)\bigr)
    \le C_{\eta_1}(1+\overline C_{\eta_0})\,\mathrm{SNR}(t)^{-1/2}.
\end{equation}
At $t=0$, the noising kernel is degenerate and $\hat X_{0\mid0}=X_0$, so $\eta_0(0)=\eta_1(0)=\eta(0)=0$.
\end{proof}

Since $\mathrm{SNR}(t)^{-1/2}\to0$ as $t\downarrow0$, \Cref{prop:consistency} gives a nontrivial consistency window for every positive tolerance.

\paragraph{Leading-order value error.}
Taylor expansion about $\hat X_{0\mid t}$ gives
\[
    \ell_0(X_0)-\ell_0(\hat X_{0\mid t})
    =-\nabla\ell_0(\hat X_{0\mid t})\cdot\Delta\hat X_{0\mid t}+r_t,
    \qquad
    |r_t|\le\frac{L_\ell}{2}\|\Delta\hat X_{0\mid t}\|^2.
\]
Because $\E[\Delta\hat X_{0\mid t}\mid X_t]=0$ and its conditional covariance is $\Sig(X_t)$,
\[
    \bigl\|\nabla\ell_0(\hat X_{0\mid t})\cdot\Delta\hat X_{0\mid t}\bigr\|_2
    =\bigl\|\Sig(X_t)^{1/2}\nabla\ell_0(\hat X_{0\mid t})\bigr\|_2.
\]
The reverse triangle inequality therefore makes the leading-order statement precise:
\begin{equation}
\left|
    \eta_0(t)
    -\bigl\|\Sig(X_t)^{1/2}\nabla\ell_0(\hat X_{0\mid t})\bigr\|_2
\right|
\le\frac{L_\ell}{2}\delta_4(t)^2.
\end{equation}

\paragraph{Linear-Gaussian monotonicity.}
When $\nabla\ell_0$ is affine, as for a linear-Gaussian likelihood, the first-order error $\eta_1$ is non-decreasing in $t$. Indeed, let
\[
    \ell_0(x_0)=\log\mathcal N(y;Ax_0+b,\Sigma_y),
    \qquad
    H\coloneqq A^\top\Sigma_y^{-1}A.
\]
Then
\begin{equation}
    \bigl\|\nabla\ell_0(\hat X_{0\mid t})-\nabla\ell_0(X_0)\bigr\|_2^2
    =\operatorname{tr}(H\Gamma_tH),
    \qquad
    \Gamma_t\coloneqq\E\bigl[(X_0-\hat X_{0\mid t})(X_0-\hat X_{0\mid t})^\top\bigr].
\end{equation}
For $t<t'$, composition of the Gaussian noising kernels gives the Markov chain $X_0\to X_t\to X_{t'}$ and hence
\[
    \hat X_{0\mid t'}=\E[\hat X_{0\mid t}\mid X_{t'}].
\]
The corresponding orthogonal decomposition gives
\begin{equation}
    \Gamma_{t'}
    =\Gamma_t
    +\E\bigl[(\hat X_{0\mid t}-\hat X_{0\mid t'})(\hat X_{0\mid t}-\hat X_{0\mid t'})^\top\bigr]
    \succeq\Gamma_t.
\end{equation}
Thus the numerator of $\eta_1(t)^2$ is non-decreasing, while its denominator is independent of $t$. The value error $\eta_0$ need not be monotone.

\subsection{Stability and DPS--exact consistency}

Set
\begin{equation}\label{eq:stability-constants}
\begin{aligned}
    \hat G_4(t)&\coloneqq\bigl\|\nabla\ell_0(\hat X_{0\mid t})\bigr\|_4,\\
    C_{\ell,4}&\coloneqq\|\nabla\ell_0(0)\|
    +L_\ell\|X_0\|_4,\\
    C_{\mathrm{stab}}&\coloneqq4\|\varepsilon\|_8^2C_{\ell,4}.
\end{aligned}
\end{equation}
Here and below, moment norms are taken under the prior coupling from the beginning of this appendix, and $\hat G_4(t)$ is the predicted-state counterpart of $G_4=\|\nabla\ell_0(X_0)\|_4$.

\begin{lemma}[Guidance and change-of-measure estimates]\label[lemma]{lem:stability-estimates}
Under \Cref{ass:likelihood}, $\hat G_4(t)\le C_{\ell,4}$ for every $t$. For every schedule $g$ and $0<t<1$,
\begin{align}\label{eq:main-bound-explicit}
    \bigl\|\nabla_{x_t}\log\pdps_t(X_t)-\nabla_{x_t}\log p_t(X_t)\bigr\|_2
    &\le g(t)\,\bigl\|\|\Jdps(X_t)\|_{\mathrm{op}}\bigr\|_4\,\hat G_4(t),\notag\\
    \bigl\|\nabla_{x_t}\log\pdps_t(X_t)\bigr\|_2
    &\le\bigl\|\nabla_{x_t}\log p_t(X_t)\bigr\|_2
    +g(t)\,\bigl\|\|\Jdps(X_t)\|_{\mathrm{op}}\bigr\|_4\,\hat G_4(t),
\end{align}
and
\begin{equation}\label{eq:weighted-jacobian-bound}
    \sqrt{a(t)}\,\bigl\|\|\Jdps(X_t)\|_{\mathrm{op}}\bigr\|_4
    \le4\|\varepsilon\|_8^2.
\end{equation}
If \Cref{ass:prior-score} also holds, then for $t\in[t_0,1)$ the second right-hand side in \eqref{eq:main-bound-explicit} is at most $C_{\mathrm{prior}}$ plus the guidance term.

Under \Cref{ass:prior-likelihood-overlap}, every measurable vector field $F$ satisfies
\begin{equation}\label{eq:overlap-change-of-measure}
    \|F\|_{L^2(\pdps_t)}
    \le C_{\mathrm{match}}^{1/2}\|F\|_{L^2(p_t)}.
\end{equation}
\end{lemma}

\begin{proof}
We prove the prior-weighted guidance bound, the Jacobian estimate and the change of measure in turn.

Conditional Jensen and the Lipschitz property of $\nabla\ell_0$ give
\[
    \hat G_4(t)
    \le\|\nabla\ell_0(0)\|+L_\ell\|\hat X_{0\mid t}\|_4
    \le C_{\ell,4}.
\]
By the score decomposition \eqref{eq:dps-score}, H\"older's inequality then gives
\begin{align}\label{eq:drift-triangle}
    \bigl\|\nabla_{x_t}\log\pdps_t(X_t)-\nabla_{x_t}\log p_t(X_t)\bigr\|_2
    &\le g(t)\,\bigl\|\|\Jdps(X_t)\|_{\mathrm{op}}\bigr\|_4
    \bigl\|\nabla\ell_0(\hat X_{0\mid t})\bigr\|_4,\notag\\
    \bigl\|\nabla_{x_t}\log\pdps_t(X_t)\bigr\|_2
    &\le\bigl\|\nabla_{x_t}\log p_t(X_t)\bigr\|_2\notag\\
    &\quad+g(t)\,\bigl\|\|\Jdps(X_t)\|_{\mathrm{op}}\bigr\|_4
    \bigl\|\nabla\ell_0(\hat X_{0\mid t})\bigr\|_4,
\end{align}
which proves \eqref{eq:main-bound-explicit}.

Equation~\eqref{eq:tweedie-jacobian} and conditional Jensen yield
\[
    \Jdps(x_t)=\frac{\sqrt{a(t)}}{\sigma_t^2}\Sig(x_t),
    \qquad
    \bigl\|\|\Sig(X_t)\|_{\mathrm{op}}\bigr\|_4
    \le\bigl(\E\|X_0-\hat X_{0\mid t}\|^8\bigr)^{1/4}
    =\delta_8(t)^2.
\]
Using \eqref{eq:denoiser-moments} with $m=8$,
\[
    \sqrt{a(t)}\,\bigl\|\|\Jdps(X_t)\|_{\mathrm{op}}\bigr\|_4
    =\mathrm{SNR}(t)\,\bigl\|\|\Sig(X_t)\|_{\mathrm{op}}\bigr\|_4
    \le4\|\varepsilon\|_8^2,
\]
which is \eqref{eq:weighted-jacobian-bound}.

The density ratio of the DPS path with respect to the prior path is
\begin{equation}\label{eq:dps-density-ratio}
    \frac{\rmd\pdps_t}{\rmd p_t}(x_t)
    =\frac{\exp\{g(t)\ell_0(\xden(x_t))\}}
    {\E_{p_t}[\exp\{g(t)\ell_0(\xden(X_t))\}]}.
\end{equation}
The setwise inequality in \Cref{ass:prior-likelihood-overlap} is equivalent to
\begin{equation}\label{eq:density-ratio-bound}
    \frac{\rmd\pdps_t}{\rmd p_t}\le C_{\mathrm{match}}
    \qquad p_t\text{-almost everywhere}.
\end{equation}
One implication follows by integration. Conversely, a set of positive $p_t$-measure on which the ratio exceeds $C_{\mathrm{match}}$ would violate the setwise inequality. Therefore
\[
    \|F\|_{L^2(\pdps_t)}^2
    =\int\|F(x_t)\|^2\,\frac{\rmd\pdps_t}{\rmd p_t}(x_t)\,p_t(\rmd x_t)
    \le C_{\mathrm{match}}\|F\|_{L^2(p_t)}^2,
\]
which proves \eqref{eq:overlap-change-of-measure}.
\end{proof}

We next prove \Cref{thm:conditioned-score-stability}.
\begin{proof}
For $g(t)=\sqrt{a(t)}q(t)$, combine \eqref{eq:drift-triangle}, $\hat G_4(t)\le C_{\ell,4}$ and \eqref{eq:weighted-jacobian-bound} to obtain
\[
    \|\nabla\log\pdps_t-\nabla\log p_t\|_{L^2(p_t)}
    \le q(t)C_{\mathrm{stab}}.
\]
Applying \eqref{eq:overlap-change-of-measure} to the guidance field proves \eqref{eq:conditioned-guidance-bound}. Applying it also to the prior score and using the triangle inequality and \Cref{ass:prior-score} proves \eqref{eq:conditioned-score-bound}. At $t=1$, $\pdps_1=p_1$ by construction. If $t_0=0$, the clean endpoint follows from $\xden[0](x_0)=x_0$, $\hat J_{0\mid0}(x_0)=I$, $g(0)\le1$ and $\Cl\le C_{\ell,4}\le C_{\mathrm{stab}}$.
\end{proof}

\begin{lemma}[Conditional covariance identity]\label[lemma]{lem:conditional-covariance-identity}
For every clean-state function $f$ satisfying
$\E_{x_t}[(1+\|X_0\|)|f(X_0)|]<\infty$,
\begin{equation}\label{eq:cov-identity}
    \nabla_{x_t}\E_{x_t}[f(X_0)]
    =\frac{\sqrt{a(t)}}{\sigma_t^2}\,
    \mathrm{Cov}_{x_t}\bigl(X_0,f(X_0)\bigr).
\end{equation}
\end{lemma}

\begin{proof}
The Gaussian-kernel derivative is affine in the clean state, so differentiating the reversal identity immediately reduces to a covariance.
Indeed, the reversal identity \eqref{eq:denoising-kernel} gives
\[
    \E_{x_t}[f(X_0)]
    =\frac{1}{p_t(x_t)}\int f(x_0)p_0(x_0)
    \fwdh{K}_{t\mid0}(x_t\mid x_0)\,\rmd x_0.
\]
Differentiating under the integral and using
$\nabla_{x_t}\log\fwdh{K}_{t\mid0}(x_t\mid x_0)
=(\sqrt{a(t)}x_0-x_t)/\sigma_t^2$
expresses the derivative as a covariance; the two $x_t$ terms cancel, leaving \eqref{eq:cov-identity}. Gaussian smoothing and the stated integrability justify the differentiation.
\end{proof}

Set
\begin{equation}\label{eq:snr0-def}
    \mathrm{SNR}_0
    \coloneqq1+2C_{\mathrm{sc}}+(2+4\sqrt2\,d)L_\ell .
\end{equation}

\begin{lemma}[Quadratic tilt remainder]\label[lemma]{lem:quadratic-tilt-remainder}
Let \Cref{ass:likelihood,ass:semiconcavity} hold, fix $0<t<1$ with $\mathrm{SNR}(t)\ge\mathrm{SNR}_0$, and let $0\le g\le\sqrt{a(t)}$. Define the quadratic remainder
\begin{equation}\label{eq:K2-def}
    \mathcal R_{x_t}(g)\coloneqq
    \int_0^g(g-u)\,\mathrm{Var}^{(u)}_{x_t}\bigl(\ell_0(X_0)\bigr)\,\rmd u,
\end{equation}
where $\E^{(u)}_{x_t}$ denotes expectation under the conditional law tilted by $e^{u\ell_0}$, and $\mathrm{Var}^{(u)}_{x_t}$ and $\mathrm{Cov}^{(u)}_{x_t}$ denote its variance and covariance. Then
\begin{equation}\label{eq:optimal-guidance-expanded}
    \nabla_{x_t}\lex_{t,g}(x_t)
    =g\,\frac{\sqrt{a(t)}}{\sigma_t^2}
    \mathrm{Cov}_{x_t}\bigl(X_0,\ell_0(X_0)\bigr)
    +\nabla_{x_t}\mathcal R_{x_t}(g),
\end{equation}
and, for a constant $c_d$ depending only on $d$,
\begin{equation}\label{eq:R2-bound}
    \bigl\|\nabla_{x_t}\mathcal R_{X_t}(g)\bigr\|_{L^2(p_t)}
    \le\frac{c_d}{2}
    \bigl(\hat G_4(t)^2+L_\ell^2\mathrm{SNR}(t)^{-1}\bigr)
    \mathrm{SNR}(t)^{-1/2}.
\end{equation}
\end{lemma}

\begin{proof}
We expand the exact guidance, establish uniform moment bounds for the tilted kernels, and use them to control the quadratic remainder.

All differentiations below are for $u\in[0,g]$. The integrability in the definition of the exact extension, together with Gaussian smoothing, permits differentiation under the relevant integrals. Writing
\[
    \E^{(u)}_{x_t}[f(X_0)]
    \coloneqq
    \frac{\E_{x_t}[f(X_0)e^{u\ell_0(X_0)}]}
    {\E_{x_t}[e^{u\ell_0(X_0)}]},
\]
and recalling that $\lex_{t,u}(x_t)=\log\E_{x_t}[e^{u\ell_0(X_0)}]$, we have
\[
    \partial_u\lex_{t,u}(x_t)=\E^{(u)}_{x_t}[\ell_0(X_0)],
    \qquad
    \partial_u^2\lex_{t,u}(x_t)=\mathrm{Var}^{(u)}_{x_t}\bigl(\ell_0(X_0)\bigr).
\]
Since $\lex_{t,0}=0$, Taylor's formula with integral remainder therefore gives
\[
    \lex_{t,g}(x_t)=g\E_{x_t}[\ell_0(X_0)]+\mathcal R_{x_t}(g).
\]
Taking $\nabla_{x_t}$ and applying \Cref{lem:conditional-covariance-identity} proves \eqref{eq:optimal-guidance-expanded}. It also gives
\begin{equation}\label{eq:R2-def}
    \bigl\|\nabla_{x_t}\mathcal R_{x_t}(g)\bigr\|
    \le\frac{g^2}{2}
    \sup_{0\le u\le g}
    \bigl\|\nabla_{x_t}\mathrm{Var}^{(u)}_{x_t}(\ell_0(X_0))\bigr\|.
\end{equation}
The tilted conditional law is the denoising kernel of the noised power posterior $\pex_{t,u}$, so the same covariance identity yields
\begin{equation}\label{eq:grad-tilted-var}
    \nabla_{x_t}\mathrm{Var}^{(u)}_{x_t}\bigl(\ell_0(X_0)\bigr)
    =\frac{\sqrt{a(t)}}{\sigma_t^2}
    \mathrm{Cov}^{(u)}_{x_t}\Bigl(
    X_0,\bigl(\ell_0(X_0)-m_u(x_t)\bigr)^2\Bigr),
    \qquad
    m_u(x_t)\coloneqq\E^{(u)}_{x_t}[\ell_0(X_0)].
\end{equation}

Fix $x_t$, write $\hat x\coloneqq\xden(x_t)$ and
$G\coloneqq\|\nabla\ell_0(\hat x)\|$. Up to a normalising constant, the tilted conditional log-density is
\[
    x_0\longmapsto
    \log p_0(x_0)+u\ell_0(x_0)
    -\frac{\|x_t-\sqrt{a(t)}x_0\|^2}{2\sigma_t^2}.
\]
Since $\nabla^2\log p_0\preceq C_{\mathrm{sc}}I$ and
$\nabla^2\ell_0\preceq L_\ell I$ distributionally, this law is $\kappa$-strongly log-concave, uniformly in $u\in[0,g]$, with
\begin{equation}\label{eq:kappa-def}
    \kappa\coloneqq\mathrm{SNR}(t)-C_{\mathrm{sc}}-L_\ell
    \ge\max\bigl\{\tfrac12\mathrm{SNR}(t),\,2\sqrt2\,dL_\ell\bigr\}.
\end{equation}
The inequality follows from the definition of $\mathrm{SNR}_0$. The Brascamp--Lieb inequality and the Bakry--\'Emery criterion, extended to the present distributional Hessian bounds by smooth approximation, imply that for a $\kappa$-strongly log-concave law $\mu$ with mean $\bar x$,
\begin{equation}\label{eq:slc-moments}
    \E_\mu\|X-\bar x\|^m
    \le c_m\Bigl(\frac d\kappa\Bigr)^{m/2},
    \qquad m\ge1,
\end{equation}
where $c_m$ is absolute and $c_2=1$
\citep{brascamp1976extensions,bakry2014analysis}.

Let $x_u^*\coloneqq\E^{(u)}_{x_t}[X_0]$,
$\Delta_u\coloneqq X_0-x_u^*$,
$G_u\coloneqq\|\nabla\ell_0(x_u^*)\|$ and
$\varrho_u\coloneqq\|x_u^*-\hat x\|$. Taylor's inequality and \eqref{eq:slc-moments} give
\begin{equation}\label{eq:tilted-var}
    \mathrm{Var}^{(u)}_{x_t}\bigl(\ell_0(X_0)\bigr)
    \le2G_u^2\frac d\kappa
    +\frac{c_4L_\ell^2}{2}\frac{d^2}{\kappa^2}.
\end{equation}
Moreover,
$\partial_u x_u^*=\mathrm{Cov}^{(u)}_{x_t}(X_0,\ell_0(X_0))$.
Thus Cauchy--Schwarz and \eqref{eq:tilted-var} imply, with
$\bar G_u\coloneqq\sup_{u'\le u}G_{u'}$,
\[
    \varrho_u
    \le u\left(
    \frac{\sqrt2\,d}{\kappa}\bar G_u
    +\sqrt{\frac{c_4}{2}}\frac{L_\ell d^{3/2}}{\kappa^{3/2}}
    \right).
\]
Since $G_{u'}\le G+L_\ell\varrho_{u'}$ and
$\sqrt2\,dL_\ell/\kappa\le1/2$,
\begin{equation}\label{eq:Gamma-bound}
    \bar G_g
    \le2G+\sqrt{2c_4}\frac{L_\ell^2d^{3/2}}{\kappa^{3/2}}
    \le2G+\frac{\sqrt{c_4}}{2}\frac{L_\ell\sqrt d}{\sqrt\kappa}.
\end{equation}

By \eqref{eq:grad-tilted-var}, Cauchy--Schwarz and \eqref{eq:slc-moments},
\[
    \bigl\|\nabla_{x_t}\mathrm{Var}^{(u)}_{x_t}(\ell_0)\bigr\|
    \le\frac{\sqrt{a(t)}}{\sigma_t^2}\sqrt{\frac d\kappa}
    \Bigl(\E^{(u)}_{x_t}
    \bigl(\ell_0(X_0)-m_u\bigr)^4\Bigr)^{1/2}.
\]
The fourth central moment is at most $16$ times the fourth moment about $\ell_0(x_u^*)$. Using
\[
    |\ell_0(X_0)-\ell_0(x_u^*)|^4
    \le8\left(G_u^4\|\Delta_u\|^4
    +\tfrac1{16}L_\ell^4\|\Delta_u\|^8\right),
\]
together with \eqref{eq:slc-moments} and \eqref{eq:Gamma-bound}, gives, after enlarging a constant depending only on $d$,
\[
    \sup_{u\le g}
    \bigl\|\nabla_{x_t}\mathrm{Var}^{(u)}_{x_t}(\ell_0)\bigr\|
    \le\frac{c_d}{\sqrt{a(t)}}\left(
    G^2\mathrm{SNR}(t)^{-1/2}
    +L_\ell^2\mathrm{SNR}(t)^{-3/2}\right).
\]
Insert this into \eqref{eq:R2-def}, take $L^2(p_t)$ norms, and use
$\|G^2\|_{L^2(p_t)}=\hat G_4(t)^2$ and
$g^2/\sqrt{a(t)}\le\sqrt{a(t)}\le1$ to obtain \eqref{eq:R2-bound}.
\end{proof}

\begin{theorem}[\Cref{thm:dps-optimal-gap} with explicit constants]\label[theorem]{thm:main-explicit}
Let \Cref{ass:likelihood,ass:prior-likelihood-overlap} hold, and let $\pdps_t$ and $\piex_t$ use the schedule \eqref{eq:proposed-path}.
\begin{enumerate}
\item[(a)] \emph{Conditional score stability.} For every $0<t\le1$,
\begin{align}\label{eq:path-bound-explicit}
    \bigl\|\nabla_{x_t}\log\pdps_t-\nabla_{x_t}\log p_t\bigr\|_{L^2(\pdps_t)}
    &\le C_{\mathrm{match}}^{1/2}C_{\mathrm{stab}},\notag\\
    \sup_{t\in[t_0,1]}
    \bigl\|\nabla_{x_t}\log\pdps_t\bigr\|_{L^2(\pdps_t)}
    &\le C_{\mathrm{match}}^{1/2}
    \bigl(C_{\mathrm{prior}}+C_{\mathrm{stab}}\bigr),
\end{align}
where the second inequality requires \Cref{ass:prior-score}.

\item[(b)] \emph{DPS--exact consistency.} Suppose additionally that \Cref{ass:semiconcavity} holds. For $0<t<t_{\eta^\star}$ with $\mathrm{SNR}(t)\ge\mathrm{SNR}_0$,
\begin{align}\label{eq:consistency-bound-explicit}
    &\bigl\|\nabla_{x_t}\log\pdps_t-
    \nabla_{x_t}\log\piex_t\bigr\|_{L^2(\pdps_t)}\notag\\
    &\quad\le C_{\mathrm{match}}^{1/2}\mathrm{SNR}(t)^{-1/2}
    \left(
    \tfrac12C_6^3L_\ell
    +c_d\hat G_4(t)^2
    +c_dL_\ell^2\mathrm{SNR}(t)^{-1}
    \right),
\end{align}
where $c_d$ depends only on $d$. For $t\ge t_{\eta^\star}$,
$\pdps_t=\piex_t=p_t$. At $t=0$, both paths equal $p_{0,1}$, so their endpoint scores coincide whenever the posterior score exists.
\end{enumerate}
\end{theorem}

\begin{proof}
The two clauses follow respectively from the reusable stability estimates and from the tangent and quadratic remainders of the exact guidance.

Write the proposed schedule as
$g_{\eta^\star}(t)=\sqrt{a(t)}q(t)$ with $0\le q(t)\le1$ and apply
\Cref{thm:conditioned-score-stability}. This proves \eqref{eq:path-bound-explicit}; the endpoint statements follow under the hypotheses stated there.

The claim above the consistency window is immediate from $g_{\eta^\star}(t)=0$. Fix $0<t<t_{\eta^\star}$, abbreviate $g\coloneqq g_{\eta^\star}(t)$ and $\hat x\coloneqq\xden(x_t)$. The prior scores cancel, so
\begin{equation}\label{eq:mismatch-reduction}
    \nabla_{x_t}\log\pdps_t(x_t)-\nabla_{x_t}\log\piex_t(x_t)
    =\nabla_{x_t}\ldps_{t,g}(x_t)
    -\nabla_{x_t}\lex_{t,g}(x_t).
\end{equation}

Taylor's theorem gives
\[
    \ell_0(X_0)=\ell_0(\hat x)
    +\nabla\ell_0(\hat x)\cdot(X_0-\hat x)+r(X_0),
    \qquad
    |r(X_0)|\le\tfrac12L_\ell\|X_0-\hat x\|^2.
\]
Since $\E_{x_t}[X_0-\hat x]=0$,
\begin{align}\label{eq:cov-taylor}
    \mathrm{Cov}_{x_t}\bigl(X_0,\ell_0(X_0)\bigr)
    &=\Sig(x_t)\nabla\ell_0(\hat x)
    +\E_{x_t}\bigl[(X_0-\hat x)r(X_0)\bigr],\notag\\
    \bigl\|\E_{x_t}\bigl[(X_0-\hat x)r(X_0)\bigr]\bigr\|
    &\le\tfrac12L_\ell\E_{x_t}\|X_0-\hat x\|^3.
\end{align}
On the other hand, \eqref{eq:tweedie-jacobian} gives
\[
    \nabla_{x_t}\ldps_{t,g}(x_t)
    =g\frac{\sqrt{a(t)}}{\sigma_t^2}
    \Sig(x_t)\nabla\ell_0(\hat x).
\]
Subtracting \eqref{eq:optimal-guidance-expanded} and using \eqref{eq:cov-taylor},
\begin{align*}
    \bigl\|\nabla_{x_t}\ldps_{t,g}(x_t)
    -\nabla_{x_t}\lex_{t,g}(x_t)\bigr\|
    &\le
    g\frac{\sqrt{a(t)}}{\sigma_t^2}
    \frac{L_\ell}{2}
    \E_{x_t}\|X_0-\hat x\|^3
    +\bigl\|\nabla_{x_t}\mathcal R_{x_t}(g)\bigr\|.
\end{align*}

For the first term, conditional Jensen and \eqref{eq:denoiser-moments} with $m=6$ give
\[
    \left\|\E_{X_t}\|X_0-\hat X_{0\mid t}\|^3\right\|_{L^2(p_t)}
    \le\delta_6(t)^3
    \le C_6^3\mathrm{SNR}(t)^{-3/2}.
\]
Because $g\le\sqrt{a(t)}$ and
$\sqrt{a(t)}/\sigma_t^2=\mathrm{SNR}(t)/\sqrt{a(t)}$, the tangent remainder is therefore at most
\[
    \frac{C_6^3L_\ell}{2}\mathrm{SNR}(t)^{-1/2}
\]
in $L^2(p_t)$. Add the quadratic remainder \eqref{eq:R2-bound}, use \eqref{eq:mismatch-reduction}, and then apply \eqref{eq:overlap-change-of-measure} to obtain \eqref{eq:consistency-bound-explicit}. Finally, $\hat G_4(t)\le C_{\ell,4}$ gives \eqref{eq:consistency-bound} with
\[
    C=\tfrac12C_6^3L_\ell+c_dC_{\ell,4}^2
    +c_dL_\ell^2/\mathrm{SNR}_0.
\]
The endpoint claim follows from $\phat_{0,1}=\pex_{0,1}=p_{0,1}$.
\end{proof}

\subsection{The bounded corrector}
\label{sec:app-clipped}

We prove \Cref{thm:clipped} under the following sufficient Euclidean tail conditions.
Fix a level $t$ with $v_t>0$ and $0<\xi_t<\infty$. Throughout this subsection $x\in\R^d$ is a state at level $t$ and gradients are taken in $x$.
We assume that $\pdps_t$ has a strictly positive $C^2$ density and that there are $c_1>0$, $c_2\ge0$, $r_0<\infty$ and $\vartheta\in(0,1]$ such that
\begin{equation}\label{eq:confining}
\begin{aligned}
    \langle\nabla\log\pdps_t(x),x\rangle&\le-c_1\|x\|^2+c_2
    &&\text{for all }x,\\
    \langle\nabla\log\pdps_t(x),x\rangle
    &\le-\vartheta\,\|\nabla\log\pdps_t(x)\|\,\|x\|
    &&\text{when }\|x\|\ge r_0 .
\end{aligned}
\end{equation}
The first condition confines the target, while the second keeps a fixed-length step in the score direction pointed inward in the tails. These are sufficient Euclidean tail conditions. They apply directly to radial polynomial tails; targets concentrated around curved constraint manifolds may instead require a Lyapunov function adapted to their geometry.

With the convention $\xi_t/0=\infty$, one step of \eqref{eq:clipped-step} is
\begin{equation}\label{eq:one-step}
\begin{aligned}
    X'&=x+\Delta\tau_t(x)\nabla\log\pdps_t(x)+\sqrt{2\Delta\tau_t(x)}\,Z,
    \qquad Z\sim\mathcal N(0,I),\\
    \Delta\tau_t(x)&=\Delta\tau v_t\min\bigl\{1,\xi_t/\|\nabla\log\pdps_t(x)\|\bigr\}.
\end{aligned}
\end{equation}
Let $\Kbd_t$ denote the Markov kernel of \eqref{eq:one-step}. On the interior $\mathcal I_t=\{\|\nabla\log\pdps_t\|\le\xi_t\}$, the step is $\Delta\tau v_t$. On its complement, the drift has length $\Delta\tau v_t\xi_t$ in the direction of the score and the noise variance is $2\Delta\tau v_t\xi_t/\|\nabla\log\pdps_t\|$.

\begin{proof}
We first identify the invariant law of the bounded diffusion, then prove a Foster--Lyapunov condition for the discrete chain, and finally verify its uncapped interior update.

\paragraph{Invariant law of the bounded diffusion.}
The generator of \eqref{eq:clipped-sde} and its formal adjoint are
\[
    \mathcal Gf=\Delta\tau_t\,\nabla\log\pdps_t\cdot\nabla f+\Delta\tau_t\,\Delta f,
    \qquad
    \mathcal G^*\mu=-\nabla\!\cdot(\Delta\tau_t\,\mu\,\nabla\log\pdps_t)+\Delta(\Delta\tau_t\,\mu).
\]
For $\mu=c\,\pdps_t/\Delta\tau_t$ with $c>0$, the identities $\pdps_t\nabla\log\pdps_t=\nabla\pdps_t$ and $\Delta\tau_t\,\mu=c\,\pdps_t$ give $\mathcal G^*\mu=0$.

It remains to check that this density is integrable. The first inequality in \eqref{eq:confining} implies Gaussian radial decay: for $x=re$ with $\|e\|=1$ and all sufficiently large $r$,
\[
    \partial_r\log\pdps_t(re)
    =\langle\nabla\log\pdps_t(re),e\rangle
    \le-\tfrac{c_1}{2}r .
\]
Moreover, the angle condition gives
\[
    \pdps_t(re)\,\|\nabla\log\pdps_t(re)\|
    \le-\vartheta^{-1}\partial_r\pdps_t(re),
    \qquad r\ge r_0 .
\]
Integration in polar coordinates therefore yields
$\int\pdps_t(x)\|\nabla\log\pdps_t(x)\|\,\rmd x<\infty$; local finiteness follows from continuity of the score. Hence
\[
    \frac{\pdps_t}{\Delta\tau_t}
    =\frac{\pdps_t}{\Delta\tau v_t}\max\bigl\{1,\|\nabla\log\pdps_t\|/\xi_t\bigr\}
\]
is integrable. The stationary Fokker--Planck criterion therefore makes its normalisation invariant for \eqref{eq:clipped-sde}. The coefficients are bounded, locally Lipschitz and locally uniformly elliptic, so the diffusion is non-explosive, irreducible and strong Feller. Irreducibility together with an invariant probability law gives positive Harris recurrence, hence ergodicity, and the invariant law is unique \citep[Sections~5.4--5.6]{bogachev2015fokker}. It is
\[
    \tilde\pi_t=\frac{\pdps_t\,\rho_t}{\bar\rho_t},
    \qquad
    \rho_t\coloneqq\max\bigl\{1,\|\nabla\log\pdps_t\|/\xi_t\bigr\},
    \qquad
    \bar\rho_t\coloneqq\E_{\pdps_t}[\rho_t].
\]
Since $\rho_t\ge1$,
\begin{align}
    \mathrm{TV}(\tilde\pi_t,\pdps_t)
    &=\frac{1}{2\bar\rho_t}\E_{\pdps_t}|\rho_t-\bar\rho_t|\notag\\
    &\le\frac{\E_{\pdps_t}|\rho_t-1|+|\bar\rho_t-1|}{2\bar\rho_t}\notag\\
    &=\frac{\bar\rho_t-1}{\bar\rho_t}\notag\\
    &\le\E_{\pdps_t}[\rho_t-1],
\end{align}
which proves part~(i).

\paragraph{Foster--Lyapunov condition for the chain.}
The uncapped region is compact. Indeed, it is closed by continuity of the score, and if $x\in\mathcal I_t$, then Cauchy--Schwarz and \eqref{eq:confining} give
\[
    -\xi_t\|x\|
    \le\langle\nabla\log\pdps_t(x),x\rangle
    \le-c_1\|x\|^2+c_2,
\]
and therefore
\begin{equation}\label{eq:interior-radius}
    \mathcal I_t\subseteq \overline B(0,r_{\mathcal I}),
    \qquad
    r_{\mathcal I}\coloneqq\frac{\xi_t+\sqrt{\xi_t^2+4c_1c_2}}{2c_1}.
\end{equation}
Thus only the capped update occurs outside a sufficiently large ball. Write $b_t\coloneqq\Delta\tau v_t\xi_t$ for the length of the capped drift and, for such an $x$, $e(x)\coloneqq\nabla\log\pdps_t(x)/\|\nabla\log\pdps_t(x)\|$ for its direction. The angle condition gives $\langle e(x),x\rangle\le-\vartheta\|x\|$, so
\[
    \|x+b_te(x)\|^2
    \le\|x\|^2-2b_t\vartheta\|x\|+b_t^2.
\]
Consequently, for $\|x\|\ge\max\{r_0,r_{\mathcal I},2b_t/\vartheta\}$,
\[
    \|x+b_te(x)\|\le\|x\|-\frac{b_t\vartheta}{2}.
\]
The first confinement inequality also implies
\[
    \|\nabla\log\pdps_t(x)\|\ge c_1\|x\|-c_2/\|x\|,
\]
so the tail variance $2\Delta\tau_t(x)=2b_t/\|\nabla\log\pdps_t(x)\|$ tends to zero. Let $U(x)=e^{c\|x\|}$ with $c>0$ and $\phi(s)=\E e^{s\|Z\|}$. The triangle inequality yields
\begin{equation}\label{eq:tail-drift}
    \Kbd_tU(x)
    \le U(x)\,e^{-cb_t\vartheta/2}\,
    \phi\!\left(c\sqrt{2\Delta\tau_t(x)}\right).
\end{equation}
Because $\phi$ is continuous at zero and $\phi(0)=1$, there is $r_1<\infty$ such that
\[
    \Kbd_tU(x)\le e^{-cb_t\vartheta/4}\,U(x),
    \qquad \|x\|\ge r_1.
\]
On $B(0,r_1)$, the proposal mean is bounded and the variance is bounded above and away from zero, so $\Kbd_tU$ is bounded and the transition densities admit a common minorisation on a ball. The chain is also Lebesgue-irreducible and aperiodic because each proposal has an everywhere positive Gaussian density. Hence
\[
    \Kbd_tU\le\lambda U+C,
    \qquad \lambda<1,\quad C<\infty,
\]
and Harris' theorem gives a unique invariant law and geometric convergence in the $U$-norm \citep[Theorem~15.0.1]{meyn2009markov}. This proves the ergodicity claim in part~(ii) for every $\Delta\tau>0$, without an upper growth condition on the score.

\paragraph{Interior update.}
On $\mathcal I_t$, \eqref{eq:one-step} reduces to
\[
    X'=x+\Delta\tau v_t\,\nabla\log\pdps_t(x)+\sqrt{2\Delta\tau v_t}\,Z,
\]
the unadjusted Langevin step for $\pdps_t$. Under \Cref{ass:interior-smoothness}, $\Delta\tau v_t\stiff_t\le1$ prevents reversal in every locally concave eigendirection at interior states where the essential Hessian bound holds, hence almost everywhere. This proves the remaining statement in part~(ii).
\end{proof}

\paragraph{Bounded proposal moment.}
For one update, the Gaussian increment is centred and $\E\|Z\|^2=d$, whence
\begin{align}
    \E\bigl[\|X'-x\|^2\mid X=x\bigr]
    &=\Delta\tau_t(x)^2\|\nabla\log\pdps_t(x)\|^2+2d\,\Delta\tau_t(x)\notag\\
    &\le(\Delta\tau v_t\xi_t)^2+2d\,\Delta\tau v_t.
\end{align}
This proves \eqref{eq:bounded-proposal}. Under \eqref{eq:calibration}, $v_t\xi_t=\sqrt{\chi^2_{d,1-\alpha}}\,\sbar_t$ and $v_t=\sbar_t^2$; continuity of $\sbar_t$ on the compact sampled interval makes the bound uniform along the path.

\paragraph{Stiffness decomposition.}
Differentiating the DPS score \eqref{eq:dps-score} once more gives
\begin{equation}\label{eq:dps-hessian}
\begin{aligned}
    \nabla_{x_t}^2\log\phat_{t,g}(x_t)
    &= \nabla_{x_t}^2\log p_t(x_t)
    +g\,\Jdps(x_t)^{\!\top}\nabla^2\ell_0\bigl(\xden(x_t)\bigr)\Jdps(x_t)\\
    &\quad+g\sum_{i=1}^d\partial_i\ell_0\bigl(\xden(x_t)\bigr)
    \nabla_{x_t}^2(\xden)_i(x_t),
\end{aligned}
\end{equation}
where
$\nabla_{x_t}^2(\xden)_i=a(t)^{-1/2}\sigma_t^2\nabla_{x_t}^2\partial_{x_{t,i}}\log p_t$.
Suppose on $\mathcal I_t$ that
\[
    H^{(2)}_t\coloneqq\operatorname*{ess\,sup}_{x_t\in\mathcal I_t}
    \|\nabla_{x_t}^2\log p_t(x_t)\|_{\mathrm{op}}<\infty,
    \qquad
    H^{(3)}_t\coloneqq\operatorname*{ess\,sup}_{x_t\in\mathcal I_t}
    \|\nabla_{x_t}^3\log p_t(x_t)\|<\infty,
\]
and that $\|\nabla\ell_0(\xden)\|\le G_t$ there; $\|\nabla^2\ell_0\|_{\mathrm{op}}\le L_\ell$ everywhere by \Cref{ass:likelihood}. Then
\begin{equation}\label{eq:stiffness-bound}
    \stiff_t\le H^{(2)}_t
    +g(t)\operatorname*{ess\,sup}_{x_t\in\mathcal I_t}
        \|\Jdps(x_t)\|_{\mathrm{op}}^2L_\ell
    +g(t)G_t\frac{\sigma_t^2}{\sqrt{a(t)}}H^{(3)}_t.
\end{equation}
At high noise, $\Jdps\to0$ and $\nabla^2\log p_t\approx-\sigma_t^{-2}I$, so the admissible step is of order $\sigma_t^2$; at low noise it is controlled by the local prior and likelihood curvatures in \eqref{eq:stiffness-bound}.

\begin{figure}[p]
    \centering
    \includegraphics[width=\linewidth]{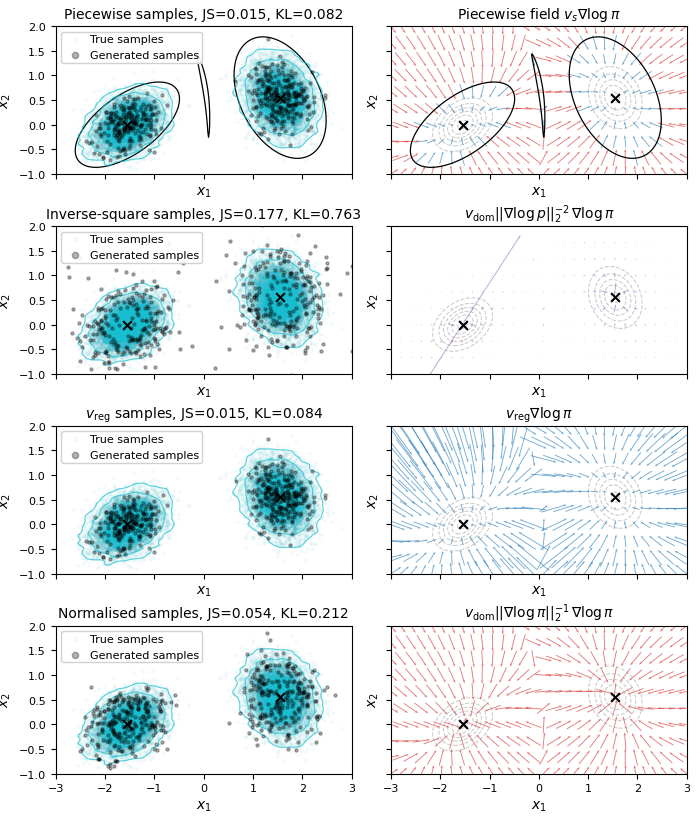}
    \caption{
    Comparison of Langevin proposal schemes for a bimodal target density. The left column shows final samples overlaid with reference samples and true-target contours. Lower JS/KL indicates better agreement. The right column shows the corresponding proposal fields. The bounded step \eqref{eq:clipped-step} preserves local score information while controlling large tail moves. The inverse-square field is unstable near score critical points, the unnormalised field makes large outlier moves, and the normalised field never contracts near a mode, which biases its stationary law.
    }
    \label{fig:step-size}
\end{figure}

\paragraph{Comparison with other step-scale rules.}
\Cref{fig:step-size} compares the bounded step with the inverse-square rule of \citet{songICLR2021scorebasedSDE} and a fully normalised step on a bimodal target.

\subsection{Optimal annealing levels}
\label{sec:app-levels}

\paragraph{Temporal regularity.}
We make precise the regularity invoked in \Cref{sec:tuning-schedule}. Let
$t_0=\bar t_0<\cdots<\bar t_P=t_M$ be a finite partition containing every kink of the path. On each open interval $(\bar t_{p-1},\bar t_p)$, the score is differentiable in $t$. For sufficiently close $t,t'\in[\bar t_{p-1},\bar t_p]$, assume there is a measurable envelope $F_p$ such that
\begin{equation}\label{eq:schedule-envelope}
    v_{t'}^2\left\|
    \frac{\nabla_x\log\pdps_{t'}(x)-\nabla_x\log\pdps_t(x)}{t'-t}
    \right\|^2\le F_p(x),
    \qquad
    \sup_{r\in[\bar t_{p-1},\bar t_p]}
    \E_{X\sim\pdps_r}[F_p(X)]<\infty.
\end{equation}
On every compact $J\subset(\bar t_{p-1},\bar t_p)$, assume also the uniform $L^2$ limit
\begin{equation}\label{eq:uniform-score-difference}
    \sup_{\substack{t,t+h\in J\\0<|h|\le\delta}}
    \left\|
    v_{t+h}\frac{\nabla_x\log\pdps_{t+h}-\nabla_x\log\pdps_t}{h}
    -v_t\partial_t\nabla_x\log\pdps_t
    \right\|_{L^2(\pdps_t)}
    \longrightarrow0
    \qquad\text{as }\delta\downarrow0.
\end{equation}
Across each interior partition point, assume the local bound
\begin{equation}\label{eq:kink-cost}
    D(t'\mid t)\le C_p|t'-t|^2
\end{equation}
whenever $t'\le \bar t_p\le t$ are sufficiently close, including the cases in which one endpoint equals $\bar t_p$. Together with the piecewise continuity and the positive upper and lower bounds on $w$ in \eqref{eq:energy-length}, these are the temporal regularity conditions used below.

We now prove \Cref{thm:optimal-levels}.
\begin{proof}
We first identify the local coupled cost, then prove the finite-grid inequality and dense-grid limit, and finally minimise the continuum energy.

Fix $t'<t$ and let $X\sim\pdps_t$. Couple the old- and new-target Euler proposals $X^+_{t}$ and $X^+_{t'}$ with the same Gaussian increment and the receiving-level scale $v_{t'}$:
\begin{equation}\label{eq:langevin-v}
\begin{aligned}
    X^+_{t}&=X+v_{t'}\nabla_x\log\pdps_t(X)\,\Delta\tau
        +\sqrt{2v_{t'}\Delta\tau}\,Z,\\
    X^+_{t'}&=X+v_{t'}\nabla_x\log\pdps_{t'}(X)\,\Delta\tau
        +\sqrt{2v_{t'}\Delta\tau}\,Z,
\end{aligned}
\qquad Z\sim\mathcal N(0,I).
\end{equation}
Subtracting gives
\begin{equation}\label{eq:langevin-taylor}
    X^+_{t'}-X^+_{t}
    =v_{t'}\bigl(\nabla_x\log\pdps_{t'}(X)
    -\nabla_x\log\pdps_t(X)\bigr)\Delta\tau,
\end{equation}
and therefore the exact identity
\begin{equation}\label{eq:perturbation-limit}
    \Delta\tau^{-2}\,\E\|X^+_{t'}-X^+_{t}\|^2
    =v_{t'}^2\,\E_{X\sim\pdps_t}
    \|\nabla_x\log\pdps_{t'}(X)-\nabla_x\log\pdps_t(X)\|^2
    =D(t'\mid t).
\end{equation}
Thus $D$ measures the change in the initial deterministic Langevin velocity caused by switching targets. At every differentiability point, \eqref{eq:uniform-score-difference} implies
\begin{equation}\label{eq:local-path-cost}
    \lim_{t'\to t}\frac{D(t'\mid t)}{(t'-t)^2}
    =v_t^2\E_{X\sim\pdps_t}
    \|\partial_t\nabla_x\log\pdps_t(X)\|^2
    =w(t)^2.
\end{equation}
This is the score-optimal local cost of \citet{williams2024scoreoptimal} specialised to the DPS path. The state-dependent bounded proposal is controlled separately by \eqref{eq:bounded-proposal}.

For any grid with finite increments, Cauchy--Schwarz in $\mathbb R^M$ gives
\begin{equation}
    \Lambda_{v,M}^2
    =\left(\sum_{j=1}^M\sqrt{D_j}\right)^2
    \le M\sum_{j=1}^MD_j
    =\En_{v,M}.
\end{equation}
Equality holds exactly when $D_1=\cdots=D_M$.

Let $t_j=\zeta(1-j/M)$ for a piecewise continuously differentiable decreasing traversal $\zeta$, and set $\delta_{j,M}=t_j-t_{j-1}$. Since $\zeta'$ is bounded, $\max_j\delta_{j,M}=O(M^{-1})$. On every compact subset of a smooth interval, \eqref{eq:uniform-score-difference} gives the uniform expansion
\[
    \sqrt{D_j}=w(t_j)\delta_{j,M}+r_{j,M}\delta_{j,M},
    \qquad
    \sup_j|r_{j,M}|\longrightarrow0,
\]
where the supremum is over grid intervals contained in that compact set; for a zero increment, both $D_j$ and the right-hand side vanish and we set $r_{j,M}=0$. The envelope \eqref{eq:schedule-envelope} gives $D_j\le C\delta_{j,M}^2$ on the remaining shrinking boundary strips. At most finitely many grid intervals cross partition points, and \eqref{eq:kink-cost} makes each of their costs $O(M^{-2})$. The boundary-strip contribution can therefore be made arbitrarily small, while the crossing intervals contribute $O(M^{-1})$ to both the rescaled energy and the length. The remaining terms are Riemann sums, so
\begin{equation}
    \Lambda_{v,M}\longrightarrow
    \int_0^1w(\zeta(u))|\zeta'(u)|\,\rmd u
    =\Lambda_v(t_0),
    \qquad
    \En_{v,M}\longrightarrow
    \int_0^1w(\zeta(u))^2|\zeta'(u)|^2\,\rmd u
    =\En_v(\zeta).
\end{equation}

The upper bound on $w$ over the finite interval $[t_0,t_M]$ makes both the energy and length finite. Since $\zeta$ is decreasing,
\[
    \int_0^1w(\zeta(u))|\zeta'(u)|\,\rmd u=\Lambda_v(t_0).
\]
Cauchy--Schwarz on $[0,1]$ now yields
\[
    \Lambda_v(t_0)^2\le \En_v(\zeta),
\]
with equality exactly when $w(\zeta(u))|\zeta'(u)|=\Lambda_v(t_0)$ almost everywhere. Equivalently,
\[
    \Lambda_v(\zeta(u))=u\Lambda_v(t_0).
\]
Because $w$ is bounded away from zero, $\Lambda_v$ is strictly monotone, so this traversal is unique up to equality almost everywhere. Sampling it at $u=1-j/M$ gives \eqref{eq:optimal-grid}, and the dense-grid limit proves its asymptotic optimality.
\end{proof}

\paragraph{Relation to Fisher--Rao length.}
For a smooth path of densities $\pi_t$, Fisher--Rao length is
$\int\|\partial_t\log\pi_t\|_{L^2(\pi_t)}\,\rmd t$. The schedule geometry measures the same derivative through its spatial gradient. If
$\mathcal G_t=\Delta+\nabla\log\pi_t\cdot\nabla$ is the Langevin generator, integration by parts gives
\begin{equation}\label{eq:dirichlet-speed}
    \|\nabla_x\partial_t\log\pi_t\|_{L^2(\pi_t)}^2
    =\bigl\langle\partial_t\log\pi_t,
    (-\mathcal G_t)\partial_t\log\pi_t\bigr\rangle_{\pi_t}.
\end{equation}
Since $\partial_t\log\pi_t$ has $\pi_t$-mean zero, the Poincar\'e inequality gives
\begin{equation}\label{eq:poincare-length}
    \|\partial_t\log\pi_t\|_{L^2(\pi_t)}
    \le\sqrt{C_P(t)}\,
    \|\nabla_x\partial_t\log\pi_t\|_{L^2(\pi_t)}.
\end{equation}
Thus Fisher--Rao length is bounded by the score-path length obtained from \eqref{eq:arclength} after replacing $v_t$ by $\sqrt{C_P(t)}$. When the optimal Poincar\'e constant is attained, equality in \eqref{eq:poincare-length} holds precisely when $\partial_t\log\pi_t$ lies in the corresponding spectral-gap eigenspace.

\section{Branch-averaging example}
\label{sec:app-branch-averaging}

\begin{figure}[t]
    \centering
    \includegraphics[width=\linewidth]{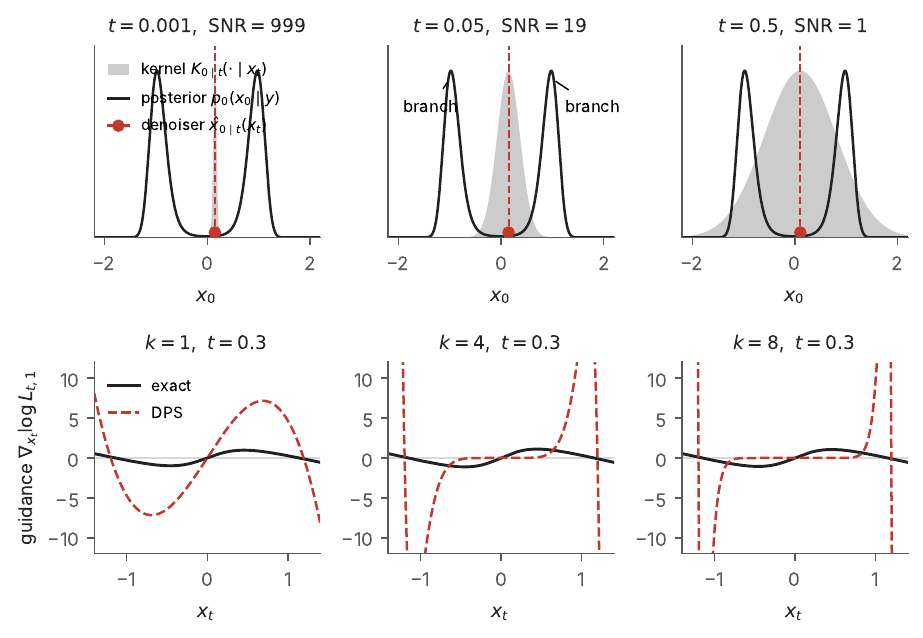}
    \caption{Branch averaging. \emph{Top:} for $k=1$, the posterior, the denoising kernel at $x_t=0.15$ and the denoiser, at three noise levels; at intermediate noise the kernel covers both branches while the denoiser sits at the branch average. \emph{Bottom:} the exact and DPS guidance at $t=0.3$ for $k=1,4,8$; the DPS guidance flattens to $O(m^{2k-1})$ at the symmetry point and grows without bound beyond the branches.}
    \label{fig:example-branch}
\end{figure}

\begin{figure}[t]
    \centering
    \includegraphics[width=1\linewidth]{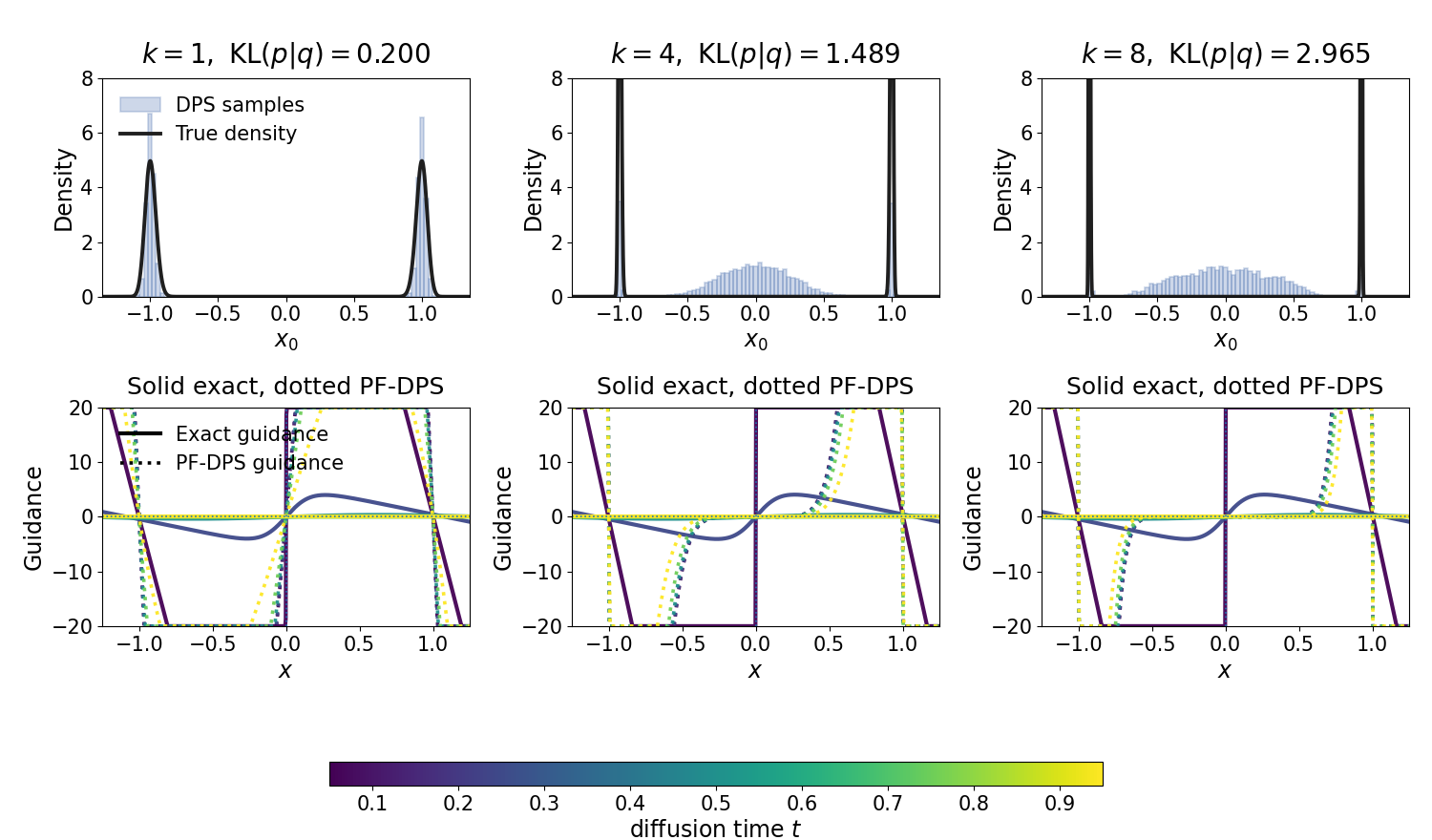}
    \caption{
    DPS with a probability-flow ODE $x_0$-predictor still fails under the many-to-one observation map $h_k(x)=x^{2k}$.
    Although the plug-in predictor changes, the likelihood is still evaluated at a single representative point rather than averaged over posterior branches.
    As $k$ increases, the samples deviate from the true bimodal posterior and the probability-flow plug-in guidance remains much flatter than the exact branch-aware guidance near the branch-average region.
    }
    \label{fig:pf-ode-failure}
\end{figure}

\begin{example}[Many-to-one observation map]
\label{ex:DPS-failure}
\normalfont
We compare the exact extension, the DPS extension and a probability-flow plug-in on a Gaussian prior with the observation map $h_k(u)=u^{2k}$, for which every quantity is explicit. Throughout this example we write the extensions as likelihoods, $\Lex_{t,g}=e^{\lex_{t,g}}$ and $\Ldps_{t,g}=e^{\ldps_{t,g}}$, since the ratios below are cleaner in that form.

\paragraph{Setting.}
Let $p_0=\mathcal N(0,1)$. Then $p_t=\mathcal N(0,1)$ for every $t$, the score is $\nabla\log p_t(x)=-x$, and Tweedie's formula gives
\[
    \xden(x)=\sqrt{a(t)}\,x,
    \qquad
    X_0\mid X_t=x\ \sim\ \mathcal N\bigl(\xden(x),\sigma_t^2\bigr),
    \qquad
    \sigma_t^2=1-a(t).
\]
Fix $k\ge1$ and observe $Y=h_k(X_0)+\noiseobs$ with $\noiseobs\sim\mathcal N(0,\sigma_y^2)$. For $y=1$ the clean likelihood is
\[
    L_0(1\mid u)=\varphi_{\sigma_y}(1-u^{2k}),
    \qquad
    \varphi_\sigma(z)\coloneqq\frac{1}{\sqrt{2\pi}\,\sigma}\exp\Bigl(-\frac{z^2}{2\sigma^2}\Bigr),
\]
and the potential is $\ell_0=\log L_0(1\mid\cdot)$. We write
\[
    m\coloneqq\xden(x)=\sqrt{a(t)}\,x,
    \qquad
    U\sim\mathcal N(m,\sigma_t^2),
\]
so that $U$ has the law of $X_0$ given $X_t=x$.

\paragraph{Three extensions.}
The exact extension averages the tempered likelihood over the denoising kernel, and DPS evaluates it at the kernel mean $m$. A third option evaluates it at the endpoint $T^{\rm PF}_t(x)$ of the unconditional probability-flow ODE started at $x$. Here the probability-flow drift \eqref{eq:pf-ode} vanishes, because $x+\nabla\log p_t(x)=0$, so $T^{\rm PF}_t(x)=x$. For guidance strength $g\in(0,1]$ the three extensions are therefore
\begin{align*}
    \Lex_{t,g}(1\mid x)&=\E\bigl[\varphi_{\sigma_y}(1-U^{2k})^g\bigr],\\
    \Ldps_{t,g}(1\mid x)&=\varphi_{\sigma_y}(1-m^{2k})^g,\\
    L^{\rm PF}_{t,g}(1\mid x)&=\varphi_{\sigma_y}(1-x^{2k})^g .
\end{align*}
The two plug-ins replace the average over $U$ by a single point, $m$ or $x$. Their errors relative to the exact extension are the differences of these expressions, in which the exact term is the one-dimensional integral
\[
    \E\bigl[\varphi_{\sigma_y}(1-U^{2k})^g\bigr]
    =\int_{\mathbb R}\varphi_{\sigma_y}(1-u^{2k})^g\,\varphi_{\sigma_t}(u-m)\,\rmd u .
\]

\paragraph{Guidance.}
Differentiating the logarithms in $x$, with $\partial_xm=\sqrt{a(t)}$, gives the three guidance terms
\begin{align*}
    \nabla_x\log\Lex_{t,g}(1\mid x)
    &=\sqrt{a(t)}\;
    \frac{\E\bigl[(U-m)\,\varphi_{\sigma_y}(1-U^{2k})^g\bigr]}
    {\sigma_t^2\,\E\bigl[\varphi_{\sigma_y}(1-U^{2k})^g\bigr]},\\
    \nabla_x\log\Ldps_{t,g}(1\mid x)
    &=\sqrt{a(t)}\;
    \frac{2kg\,m^{2k-1}(1-m^{2k})}{\sigma_y^2},\\
    \nabla_x\log L^{\rm PF}_{t,g}(1\mid x)
    &=\frac{2kg\,x^{2k-1}(1-x^{2k})}{\sigma_y^2}.
\end{align*}
The guidance error of each plug-in is its difference from the first line.

\paragraph{Small observation noise.}
As $\sigma_y\to0$ the tempered likelihood concentrates on the two branches $u=\pm1$,
\[
    \varphi_{\sigma_y}(1-u^{2k})^g\;\rightharpoonup\;
    \frac{c_{g,\sigma_y}}{2k}\bigl(\delta_1(u)+\delta_{-1}(u)\bigr),
\]
where
\[
    c_{g,\sigma_y}\coloneqq\int_{\mathbb R}\varphi_{\sigma_y}(z)^g\,\rmd z=(2\pi)^{(1-g)/2}g^{-1/2}\sigma_y^{1-g}.
\]
The exact extension therefore keeps both branches,
\[
    \Lex_{t,g}(1\mid x)
    =\frac{c_{g,\sigma_y}}{2k}\bigl\{\varphi_{\sigma_t}(1-m)+\varphi_{\sigma_t}(-1-m)\bigr\}+o(c_{g,\sigma_y}),
\]
and its guidance has the explicit limit
\[
    \nabla_x\log\Lex_{t,g}(1\mid x)
    =\sqrt{a(t)}\;\frac{\tanh(m/\sigma_t^2)-m}{\sigma_t^2}+o(1).
\]

\paragraph{Failure at the branch average.}
At $m=0$ the kernel mean sits midway between the branches. The exact extension still sees them,
\[
    \Lex_{t,g}(1\mid x)
    =\frac{c_{g,\sigma_y}}{k\sqrt{2\pi}\,\sigma_t}\exp\Bigl(-\frac{1}{2\sigma_t^2}\Bigr)+o(c_{g,\sigma_y}),
\]
whereas DPS reads the likelihood at $u=0$,
\[
    \Ldps_{t,g}(1\mid x)=\bigl(\sqrt{2\pi}\,\sigma_y\bigr)^{-g}\exp\Bigl(-\frac{g}{2\sigma_y^2}\Bigr).
\]
Their ratio is
\[
    \frac{\Ldps_{t,g}(1\mid x)}{\Lex_{t,g}(1\mid x)}
    =\frac{k\,\sigma_t\sqrt g}{\sigma_y}
    \exp\Bigl(-\frac{g}{2\sigma_y^2}+\frac{1}{2\sigma_t^2}\Bigr)\bigl(1+o(1)\bigr),
\]
which tends to zero exponentially fast as $\sigma_y\to0$. The guidance shows the same loss. Expanding the limit above near $m=0$,
\[
    \nabla_x\log\Lex_{t,g}(1\mid x)
    =\sqrt{a(t)}\,\Bigl\{\frac{1-\sigma_t^2}{\sigma_t^4}\,m+O(m^3)\Bigr\}+o(1),
\]
so the exact guidance is linear in $m$ for every $k$. The DPS guidance is $O(m^{2k-1})$, and since $m=\sqrt{a(t)}\,x$ the probability-flow plug-in guidance is $O(x^{2k-1})=O(m^{2k-1})$ as well. For $k>1$ both single-point plug-ins therefore miss the leading $O(m)$ term that pushes mass towards the branches.

\paragraph{Summary.}
Moving the plug-in point from $\xden(x)=\sqrt{a(t)}\,x$ to $T^{\rm PF}_t(x)=x$ does not restore the missing average over the two inverse branches. \Cref{fig:example-branch} shows the mechanism and the guidance fields, and \Cref{fig:pf-ode-failure} shows the resulting samples for the probability-flow plug-in.
\end{example}

\begin{table}[t]
\centering
\caption{\textbf{Robustness to poor schedule initialisation.} Branch-averaging benchmark for $Y=X_{0,1}^{2k}+\noiseobs$ with $y=1$. Schedule optimisation is deliberately initialised from a poor parameter setting to test whether the optimisation procedure can recover an effective schedule from an unfavourable starting point. All reported results use the schedules obtained after optimisation. Higher mean and median log-posterior scores are better, while lower centre mass $\widehat{\mathbb P}(|X_{0,1}|<0.5)$ and $\mathrm{SW}_2$ are better.}
\label{tab:branch-averaging-poor-init}
\begin{tabular}{llccccc}
\toprule
$k$
& Method
& Mean $\log p_{0,1}$
& Median $\log p_{0,1}$
& Centre mass
& $\mathrm{SW}_2$ \\
\midrule
\multirow{3}{*}{$1$} & Probability-flow ODE & $-27.58$ & $-10.11$ & 37.06\% & $0.24$ \\
 & Backward SDE & $-1.43\times 10^{5}$ & $-13.67$ & 18.88\% & $1.98$ \\
 & Corrector DPS & $-3.10$ & $-2.66$ & 0.04\% & $0.09$ \\
\midrule
\multirow{3}{*}{$4$} & Probability-flow ODE & $-3.80\times 10^{7}$ & $-13.93$ & 37.06\% & $0.26$ \\
 & Backward SDE & $-1.41\times 10^{12}$ & $-35.62$ & 24.90\% & $8.04\times 10^{5}$ \\
 & Corrector DPS & $-6.53$ & $-4.95$ & 5.02\% & $0.07$ \\
\midrule
\multirow{3}{*}{$8$} & Probability-flow ODE & $-3.37\times 10^{10}$ & $-14.17$ & 37.06\% & $0.26$ \\
 & Backward SDE & $-1.07\times 10^{20}$ & $-16.18$ & 27.46\% & $7.43\times 10^{9}$ \\
 & Corrector DPS & $-2.50\times 10^{10}$ & $-13.94$ & 11.84\% & $0.21$ \\
\bottomrule
\end{tabular}
\end{table}

\section{Auxiliary algorithms}
\label{sec:app-algorithms}

The first two routines below estimate the consistency threshold and update the guided levels in \Cref{alg:corrector-dps}. The remaining routines jointly learn a prior score and an initial grid when a pretrained score is unavailable. The corrector round itself is \Cref{alg:langevin-round}. All routines use the time $t\in[t_0,t_M]$ of \Cref{sec:bg-prior}; inverse interpolation means the generalised monotone inverse after repeated cumulative-length knots have been merged.

\subsection{Consistency threshold}

\Cref{alg:estimate-consistency} replaces the moment norms in \eqref{eq:plugin-errors} by empirical averages and scans the grid from the clean end. It returns the last level before the tolerance is first exceeded, the discrete analogue of \eqref{eq:t-eta}. If the first positive level $t_1$ fails, it instead asks \Cref{alg:corrector-dps} to refine the clean-end interval and repeat the scan. At the full-noise endpoint, where Tweedie's formula is singular, the predicted clean state is the prior mean. Each pair at an interior tested level requires one prior-score evaluation and evaluations of $\ell_0$ and $\nabla\ell_0$ at the predicted and actual clean states.

\begin{algorithm}[t]
\caption{\texttt{EstimateDenoiserConsistency}}
\label{alg:estimate-consistency}
\begin{algorithmic}[1]
\Require Prior samples $\mathcal D_0$, prior score $(\nabla_{x_t}\log p_t)_{t\in[t_0,t_M]}$, potential $\ell_0$, tolerance $\eta^\star$, grid $\{t_j\}_{j=0}^{M}$, samples $R$
\For{$j=1,\dots,M$}
    \State Draw $X_0^{(r)}$ from $\mathcal D_0$ and $X_{t_j}^{(r)}\sim \fwdh{K}_{t_j\mid0}(\cdot\mid X_0^{(r)})$ for $r=1,\dots,R$
    \If{$t_j=1$}
        \State $\widehat X_{0\mid t_j}^{(r)}\leftarrow R^{-1}\sum_{q=1}^{R}X_0^{(q)}$ for $r=1,\dots,R$
    \Else
        \State $\widehat X_{0\mid t_j}^{(r)}\leftarrow \xden[t_j](X_{t_j}^{(r)})$ for $r=1,\dots,R$ \Comment{\Cref{eq:tweedie-bg}}
    \EndIf
    \State $\widehat\eta_{0,j}^2\leftarrow R^{-1}\sum_{r=1}^{R}\bigl(\ell_0(\widehat X_{0\mid t_j}^{(r)})-\ell_0(X_0^{(r)})\bigr)^2$
    \State $\widehat\eta_{1,j}^2\leftarrow\dfrac{\sum_{r=1}^{R}\|\nabla\ell_0(\widehat X_{0\mid t_j}^{(r)})-\nabla\ell_0(X_0^{(r)})\|^2}{\sum_{r=1}^{R}\|\nabla\ell_0(X_0^{(r)})\|^2}$
    \State $\widehat\eta_j\leftarrow\widehat\eta_{1,j}(1+\widehat\eta_{0,j})$
    \If{$\widehat\eta_j>\eta^\star$}
        \If{$j=1$}
            \State \Return \textsc{RefineGrid}
        \EndIf
        \State \Return $t_{j-1}$
    \EndIf
\EndFor
\State \Return $t_M$
\end{algorithmic}
\end{algorithm}

\subsection{Conditional schedule optimisation}

\Cref{alg:optimise-schedule} estimates \eqref{eq:level-increment} from the particles at the noisier level, accumulates the resulting arc-length from the noisy end, and interpolates its equally spaced quantiles, as prescribed by \Cref{thm:optimal-levels}. It uses the unweighted estimate appropriate when clipping is negligible; \Cref{sec:tuning-schedule} describes the continuous-diffusion importance correction available when clipping is appreciable.

\begin{algorithm}[t]
\caption{\texttt{OptimiseSchedule}}
\label{alg:optimise-schedule}
\begin{algorithmic}[1]
\Require Particles $\{X_{t_j}^{(k)}\}_{j=0,k=1}^{M,\Np}$, guided score $\nabla_x\log\pdps_t$, levels $\{t_j\}_{j=0}^{M}$, step scale $v=(v_t)$
\State $\widehat\Lambda_v(t_M)\leftarrow0$
\For{$j=M,\dots,1$}
    \State $\delta_j^{(k)}\leftarrow\nabla_x\log\pdps_{t_{j-1}}(X_{t_j}^{(k)})-\nabla_x\log\pdps_{t_j}(X_{t_j}^{(k)})$ for $k=1,\dots,\Np$
    \State $\widehat{D}_j\leftarrow v_{t_{j-1}}^2\Np^{-1}\sum_{k=1}^{\Np}\|\delta_j^{(k)}\|^2$ \Comment{estimates \eqref{eq:level-increment}}
    \State $\widehat\Lambda_{v,j}\leftarrow\sqrt{\widehat D_j}$ and $\widehat\Lambda_v(t_{j-1})\leftarrow\widehat\Lambda_v(t_j)+\widehat\Lambda_{v,j}$
\EndFor
\If{$\widehat\Lambda_v(t_0)=0$}
    \State \Return $\{t_j\}_{j=0}^{M}$
\EndIf
\State $\widehat t\leftarrow\operatorname{Interpolate}\bigl(\{(\widehat\Lambda_v(t_i),t_i)\}_{i=0}^{M}\bigr)$ \Comment{generalised monotone inverse}
\State $t_j^\star\leftarrow\widehat t\bigl((1-j/M)\widehat\Lambda_v(t_0)\bigr)$ for $j=0,\dots,M$
\State \Return $\{t_j^\star\}_{j=0}^{M}$
\end{algorithmic}
\end{algorithm}

\subsection{Prior score and schedule learning}
\label{sec:app-prior-score-learning}

When a prior score must be trained, we use the simultaneous score and schedule learning of \citet{williams2024scoreoptimal}, restated in our parametrisation. Starting from any grid $\{t_j\}_{j=0}^M$, denoising score matching is combined with running estimates of the adjacent score increments,
\begin{align}
    \mathbf c(j)
    \approx
    \mathbf{n}(j)\cdot\E_{X\sim p_{t_j}}
    \bigl\|\nabla_x\log p_{t_{j-1}}(X)-\nabla_x\log p_{t_j}(X)\bigr\|^2,
\end{align}
where $\mathbf n(j)$ counts the observations assigned to interval $j$. This is the unit-step-scale version of \eqref{eq:level-increment}. Once every interval has $n_{\mathrm{schedule}}$ observations, \Cref{alg:optimise-schedule-prior} places the grid at equal estimated arc-length, \Cref{alg:regularise-schedule} regularises the proposed spacings before restoring the endpoints, and an exponential moving average damps the update. Only the adjacent-level score evaluation is additional to ordinary score training.

\begin{algorithm}[t]
\caption{\texttt{OptimiseSchedulePrior}}\label{alg:optimise-schedule-prior}
\begin{algorithmic}[1]
\Require Grid $\{t_j\}_{j=0}^{M}$, accumulated costs $\mathbf c$, counts $\mathbf n$
\State $\widehat\Lambda_{1,j} \leftarrow \sqrt{\mathbf c(j)/\mathbf{n}(j)}$ for $j=1,\dots,M$ \Comment{unit step scale}
\State $\widehat\Lambda_1(t_M)\leftarrow 0$ and $\widehat\Lambda_1(t_{j-1})\leftarrow\widehat\Lambda_1(t_j)+\widehat\Lambda_{1,j}$ for $j=M,\dots,1$
\If{$\widehat\Lambda_1(t_0)=0$}
    \State \Return $\{t_j\}_{j=0}^{M}$
\EndIf
\State $\widehat t\leftarrow\operatorname{Interpolate}\bigl(\{(\widehat\Lambda_1(t_i), t_i)\}_{i=0}^{M}\bigr)$ \Comment{generalised monotone inverse}
\State $t^\star_{j}\leftarrow \widehat t\bigl((1-j/M)\,\widehat\Lambda_1(t_0)\bigr)$ for $j=0,\dots,M$
\State \Return $\{ t_j^\star \}_{j=0}^M$
\end{algorithmic}
\end{algorithm}

\begin{algorithm}[t]
\caption{\texttt{RegulariseSchedule}}
\label{alg:regularise-schedule}
\begin{algorithmic}[1]
\Require Proposed schedule $\{t_j^\star\}_{j=0}^{M}$, spacing-regularisation bounds $0<\Delta_{\min}<\Delta_{\max}$, endpoints $t_0,t_M$
\State $\tilde t_0\leftarrow t_0$
\For{$j=1,\dots,M$}
    \State $\Delta_j \leftarrow \min\{\Delta_{\max},\max\{\Delta_{\min},t_j^\star-t_{j-1}^\star\}\}$
    \State $\tilde{t}_j \leftarrow \tilde{t}_{j-1}+\Delta_j$
\EndFor
\State $c\leftarrow(t_M-t_0)/(\tilde t_M-t_0)$ and $\tilde t_j\leftarrow t_0+c(\tilde t_j-t_0)$ for $j=0,\dots,M$
\State \Return regularised schedule $\{\tilde{t}_j\}_{j=0}^{M}$
\end{algorithmic}
\end{algorithm}

\begin{algorithm}[t]
\caption{\texttt{LearnPriorScoreAndSchedule}}
\label{alg:learn}
\begin{algorithmic}[1]
\Require Data $\{x_i\}_{i=1}^{n}$, initial score model $(\nabla_x\log p_t^{(\theta)})_{t\in[t_0,t_M]}$, initial grid $\{t_j\}_{j=0}^{M}$, noising schedule $a(t)$, spacing-regularisation bounds $0<\Delta_{\min}<\Delta_{\max}$, smoothing weight $\lambda_{\mathrm{ema}}\in(0,1)$, batch size $n_{\mathrm{batch}}$, per-level sample threshold $n_{\mathrm{schedule}}$
\State Initialise $\bm c=(0,\dots,0)\in\mathbb R^{M}$ and $\bm n=(0,\dots,0)\in\mathbb N_0^{M}$
\While{training continues}
    \State Draw $X_0^{(l)}$ from the data, $j^{(l)}\sim U(\{0,\dots,M\})$, and $\varepsilon^{(l)}\sim\mathcal N(0,I)$ for $l=1,\dots,n_{\mathrm{batch}}$
    \State $X_{t_{j^{(l)}}}^{(l)}\leftarrow\sqrt{a(t_{j^{(l)}})}X_0^{(l)}+\sqrt{1-a(t_{j^{(l)}})}\varepsilon^{(l)}$ for $l=1,\dots,n_{\mathrm{batch}}$
    \State Evaluate the denoising-score-matching loss and cache $U^{(l)}\leftarrow\nabla_x\log p_{t_{j^{(l)}}}^{(\theta)}(X_{t_{j^{(l)}}}^{(l)})$ with gradient tracking
    \For{$l$ such that $j^{(l)}>0$}
        \State $U_-^{(l)}\leftarrow\nabla_x\log p_{t_{j^{(l)}-1}}^{(\theta)}(X_{t_{j^{(l)}}}^{(l)})$ without gradient tracking
        \State $\bm c(j^{(l)})\leftarrow\bm c(j^{(l)})+\|\operatorname{detach}(U^{(l)})-U_-^{(l)}\|^2$
        \State $\bm n(j^{(l)})\leftarrow \bm n(j^{(l)})+1$
    \EndFor
    \State Update $\theta$ with the denoising-score-matching loss
    \If{$\bm n(j)\ge n_{\mathrm{schedule}}$ for all $j\in\{1,\dots,M\}$}
        \State $\{t_j^\star\}_{j=0}^{M} \leftarrow$
        \texttt{OptimiseSchedulePrior}$\bigl(\{t_j\}_{j=0}^{M}, \bm c, \bm n\bigr)$
        \State $\{t_j^\star\}_{j=0}^{M} \leftarrow$
        \texttt{RegulariseSchedule}$\bigl(\{t_j^\star\}_{j=0}^{M}, \Delta_{\min}, \Delta_{\max}, t_0, t_M\bigr)$
        \State $\{t_j\}_{j=0}^{M} \leftarrow (1-\lambda_{\mathrm{ema}})\{t_j\}_{j=0}^{M}+\lambda_{\mathrm{ema}}\{t_j^\star\}_{j=0}^{M}$
        \State Reset $\bm c=(0,\dots,0)$ and $\bm n=(0,\dots,0)$
    \EndIf
\EndWhile
\State \Return learned prior score $(\nabla_x\log p_t^{(\theta)})_{t\in[t_0,t_M]}$ and grid $\{t_j\}_{j=0}^{M}$
\end{algorithmic}
\end{algorithm}

\section{\m87 implementation and computational details}
\label{sec:app-eht-computation}

This section records the implementation used for the real-data \m87 experiment in \Cref{sec:exp-eht}.

\subsection{Implemented closure likelihood}

Let $V(x)$ be the predicted complex visibilities after mapping signed model coordinates elementwise to the positive image $\max(x+1,10^{-15})$, then rotating the image clockwise by $90^\circ$ and flipping its final spatial axis before the NUFFT. With the minimal-closure design matrices $\Qd_\psi$ and $\Qd_{\mathcal A}$ of \Cref{sec:exp-eht-data}, the implementation predicts the vectors of closure phases and log-closure amplitudes
\begin{equation}
    \psi(x)=\Qd_\psi\arg V(x),
    \qquad
    \mathcal A(x)=\Qd_{\mathcal A}\log\!\left(\max\{|V(x)|,10^{-6}\}\right).
\end{equation}
The circular closure-phase residual and the log-closure-amplitude residual are, as in \Cref{sec:exp-eht-data},
\begin{equation}
    \Delta c(x)=e^{i\obs{\psi}}-e^{i\psi(x)},
    \qquad
    \Delta\mathcal A(x)=\obs{\mathcal A}-\mathcal A(x).
\end{equation}
The full covariance matrices $\Sigma_\psi$ and $\Sigma_{\mathcal A}$ stored by the forward operator are Cholesky-factorised inside the likelihood and the residuals are whitened. Writing $\Sigma^{-1/2}$ for the inverse Cholesky factor, the implemented potential is
\begin{equation}\label{eq:eht-implemented-likelihood}
    \ell_0(x)
    =-\frac12\bigl\|\Sigma_\psi^{-1/2}\Delta c(x)\bigr\|^2
     -\frac12\bigl\|\Sigma_{\mathcal A}^{-1/2}\Delta\mathcal A(x)\bigr\|^2 ,
\end{equation}
which is \eqref{eq:closure_post}. The omitted normalisation is constant in the image, and higher values of \eqref{eq:eht-implemented-likelihood} indicate a better fit.

\subsection{Production sampler and bounded local step}

All eight production runs used the common configuration in \Cref{tab:eht-production-config}. Each round propagates 200 particles, and the reported posterior ensemble is the final round.

\begin{table}[t]
\centering
\caption{Common configuration of the eight production M87* runs.}
\label{tab:eht-production-config}
\small
\begin{tabular}{ll@{\qquad}ll}
\toprule
Parameter & Value & Parameter & Value \\
\midrule
Schedule points & $5{,}000$ & Particles per round & $200$ \\
Schedule-learning rounds & $3$ & Corrector steps per level & $3$ \\
Guidance cutoff $\scut$ & $0.4$ & Initial scale $\sigma_0$ & $0$ \\
Tail probability $\alpha$ & $0.05$ & Base step $\Delta\tau$ & $0.1$ \\
Increment clip multiple, \eqref{eq:eht-length-clipping} & $10$ & Visibility floor & $10^{-6}$ \\
Round seeds & $4,5,6$ & & \\
\bottomrule
\end{tabular}
\end{table}

In the code coordinate $s$, the guidance weight is \eqref{eq:eht-guidance-schedule}. The implementation's noising schedule is $a=(1-s)^2$ in this coordinate, so that $\sqrt a=1-s$ and $\sigma^2=1-(1-s)^2$, and the code coordinate differs from the time $t\in[0,1]$ of the paper only by a reparametrisation of the noising schedule. The corrector is the bounded step \eqref{eq:clipped-step} with the calibration \eqref{eq:calibration}, $\sigma_0=0$, $\Delta\tau=0.1$ and $\alpha=0.05$. For $d=128^2$ the interior step is therefore $\Delta\tau v_t=0.1\,\sigma_t^2$ and the cap is $\xi_t=\sqrt{\chi^2_{d,0.95}}/\sigma_t$, with $\chi^2_{d,0.95}$ the $0.95$ quantile of a chi-squared variable with $d$ degrees of freedom. Three such updates are applied at every schedule point.

For schedule interval $j$, the implementation computes the increment $\widehat D_j$ as in \Cref{alg:optimise-schedule}, except that the deterministic receiving-level scale $v_{t_{j-1}}$ is replaced by the largest step realised by a particle on that interval, and sets $\widehat\Lambda^{\mathrm{raw}}_{j}=\sqrt{\widehat D_j}$. Exceptional increments are limited by
\begin{equation}\label{eq:eht-length-clipping}
    \widehat\Lambda_{j}
    =\min\!\left\{
        \widehat\Lambda^{\mathrm{raw}}_{j},\
        10\,\operatorname{median}_i\widehat\Lambda^{\mathrm{raw}}_{i}
    \right\}.
\end{equation}
The raw length is $\Lambda_{\mathrm{raw}}=\sum_j\widehat\Lambda^{\mathrm{raw}}_{j}$, the length used for schedule comparison is $\Lambda_{\mathrm{used}}=\sum_j\widehat\Lambda_{j}$, and the used energy is $\sum_j\widehat\Lambda_{j}^2$. The next schedule uniformly redistributes its nodes in normalised cumulative clipped length.

\subsection{Pilot initialisation and production diagnostics}

Two April~5 HI pilots produced the initial production schedule. The first used 1,000 output points, four rounds, 200 particles, three corrector steps, guidance cutoff $0.8$ and seed $0$. The second used the first pilot's final schedule, 6,000 points and cutoff $0.4$, with the other settings unchanged. Their round diagnostics are in \Cref{tab:eht-pilot-schedules}.

\begin{table}[t]
\centering
\caption{Pilot schedule evolution. ``Raw'' and ``used'' are $\Lambda_{\mathrm{raw}}$ and the median-clipped $\Lambda_{\mathrm{used}}$; ``clipped'' counts intervals affected by \eqref{eq:eht-length-clipping}.}
\label{tab:eht-pilot-schedules}
\small
\begin{tabular}{llrrrr}
\toprule
Pilot & Round & Raw & Used & Clipped & RMS schedule change \\
\midrule
1 & 1 & 130.272 & 45.186 & 69 & 0.10049 \\
        & 2 &  90.602 & 71.169 & 21 & 0.16722 \\
        & 3 & 107.025 & 82.935 & 13 & 0.06245 \\
        & 4 & 102.262 & 82.645 &  7 & 0.01432 \\
\midrule
2 & 1 & 71.263 & 41.873 & 98 & 0.22947 \\
        & 2 & 49.396 & 49.204 &  4 & 0.04778 \\
        & 3 & 51.887 & 50.846 &  8 & 0.00743 \\
        & 4 & 52.156 & 51.695 &  4 & 0.00332 \\
\bottomrule
\end{tabular}
\end{table}

The large cumulative changes in these pilots (RMS $0.270$ and $0.254$, respectively) primarily reflect the changes of guidance cutoff, to $0.8$ for the first pilot and back to $0.4$ for the second. The last two rounds of the second pilot are close. Its final 6,000-point schedule was interpolated to 5,000 points while retaining
\begin{equation}
    s_{\min}\approx4.99\times10^{-3},
    \qquad
    s_{\max}\approx0.977,
\end{equation}
and this schedule initialised every production run.

\Cref{tab:eht-production-schedules} gives the raw/used lengths and cumulative final-versus-initial schedule changes for the production runs.

\begin{table}[t]
\centering
\caption{Production schedule diagnostics. Each round entry is $\Lambda_{\mathrm{raw}}/\Lambda_{\mathrm{used}}$. RMS and maximum changes compare the final and initial 5,000-point schedules.}
\label{tab:eht-production-schedules}
\resizebox{\linewidth}{!}{%
\begin{tabular}{lccccc}
\toprule
Data set & Round 1 & Round 2 & Round 3 & RMS change & Maximum change \\
\midrule
Apr. 5 HI  & $51.533/49.828$ & $52.012/49.353$ & $49.633/49.301$ & 0.0054 & 0.0173 \\
Apr. 5 LO  & $54.727/51.448$ & $51.910/51.092$ & $50.630/50.552$ & 0.0046 & 0.0089 \\
Apr. 6 HI  & $47.585/46.812$ & $47.512/46.260$ & $47.868/45.727$ & 0.0159 & 0.0456 \\
Apr. 6 LO  & $48.106/47.511$ & $46.619/46.619$ & $46.796/46.608$ & 0.0143 & 0.0385 \\
Apr. 10 HI & $56.483/41.455$ & $45.127/41.810$ & $52.618/41.825$ & 0.0255 & 0.0783 \\
Apr. 10 LO & $53.236/41.141$ & $63.849/41.465$ & $71.392/41.824$ & 0.0286 & 0.0783 \\
Apr. 11 HI & $70.159/57.267$ & $80.022/58.294$ & $59.356/56.213$ & 0.0142 & 0.0330 \\
Apr. 11 LO & $69.652/58.431$ & $83.166/58.176$ & $91.806/58.860$ & 0.0154 & 0.0500 \\
\bottomrule
\end{tabular}%
}
\end{table}

The production-stage changes are much smaller than the pilot changes. April~5 changes least because the initial schedule was learned on April~5 HI; April~10 undergoes the largest redistribution. The clipped final lengths are shortest on April~10 and longest on April~11. The larger raw lengths for April~10 LO and April~11 LO arise from a small number of exceptional increments suppressed by \eqref{eq:eht-length-clipping}. Across the final schedules, approximately $80$--$86\%$ of the nodes lie below the guidance cutoff $\scut=0.4$.

\paragraph{Recorded diagnostics.}
At every round we retained the initial and updated schedules, raw and clipped length and energy histories, per-interval increments and particle summaries. These are the quantities summarised in \Cref{tab:eht-pilot-schedules,tab:eht-production-schedules} and permit the schedule evolution to be reconstructed independently of scheduler logs. Samples are represented in signed model coordinates and mapped elementwise to the positive image $\max(x+1,10^{-15})$ for likelihood evaluation and physical summaries.